\documentclass[11pt]{article}
\usepackage[letterpaper,margin=1in]{geometry}
\usepackage[OT1]{fontenc}

\usepackage{microtype}
\usepackage{amsmath}

\usepackage{amsthm}

\usepackage{amssymb}
\usepackage{graphicx}
\usepackage{tikz}
\usetikzlibrary{arrows.meta,positioning}
\usepackage{booktabs,array,multirow,longtable,tabularx}
\usepackage{placeins}
\usepackage{needspace}
\usepackage{xcolor}
\usepackage{colortbl}
\usepackage[font=small,labelfont=bf,labelsep=period]{caption}
\usepackage{subcaption}
\usepackage{enumitem}
\usepackage[numbers,sort&compress]{natbib}
\usepackage[hidelinks,colorlinks=true,linkcolor=linkc,citecolor=citec,urlcolor=citec,hypertexnames=false]{hyperref}
\usepackage{xurl}

\definecolor{ink}{HTML}{111111}
\definecolor{linkc}{HTML}{1F3B52}
\definecolor{citec}{HTML}{243F59}
\definecolor{soft}{HTML}{5A6B7B}
\definecolor{tablehead}{HTML}{E9EFF5}
\definecolor{tablegroup}{HTML}{F4F6F8}
\definecolor{panel}{HTML}{F5F3EE}
\definecolor{paneledge}{HTML}{D9D3C6}
\hypersetup{pdftitle={Qure-VL: Long-Tail Automated Radiology Report Generation},
pdfauthor={Sahil Sahil; Janhavi Prabhu; Manoj Tadepalli},pdfsubject={Long-tail chest X-ray report generation with full-ontology supervision, a fused decision head, and token-weighted training}}

\usepackage[most]{tcolorbox}
\usepackage{multicol}
\usepackage{listings}
\definecolor{codebg}{HTML}{F7F6F2}
\lstdefinestyle{code}{basicstyle=\ttfamily\scriptsize,breaklines=true,backgroundcolor=\color{codebg},frame=single,rulecolor=\color{paneledge},framesep=5pt,xleftmargin=5pt,columns=fullflexible,keepspaces=true,showstringspaces=false}
\newtcolorbox{keyresult}{colback=panel,colframe=citec,boxrule=0.6pt,arc=1.5pt,left=6pt,right=6pt,top=4pt,bottom=4pt}

\renewcommand{\arraystretch}{1.18}
\setlist{leftmargin=1.4em,itemsep=1pt,topsep=3pt}

\title{Qure-VL: Long-Tail Automated\\Radiology Report Generation}
\newcommand{\QureAuthorBlock}{%
  \begin{tabular}[t]{@{}c@{\hspace{1.5em}}c@{\hspace{1.5em}}c@{}}
    Sahil Sahil & Janhavi Prabhu & Manoj Tadepalli\\[2pt]
    {\footnotesize\href{mailto:sahil@qure.ai}{\nolinkurl{sahil@qure.ai}}} &
    {\footnotesize\href{mailto:Janhavi.Prabhu@qure.ai}{\nolinkurl{Janhavi.Prabhu@qure.ai}}} &
    {\footnotesize\href{mailto:manoj.tadepalli@qure.ai}{\nolinkurl{manoj.tadepalli@qure.ai}}}
  \end{tabular}\\[1ex]
  Research \& Development, Qure.ai}
\author{\QureAuthorBlock}
\date{}
\renewcommand{\topfraction}{0.85}
\renewcommand{\textfraction}{0.12}
\renewcommand{\floatpagefraction}{0.75}

\makeatletter
\let\QureSavedMakeTitle\maketitle
\let\QureSavedInnerTitle\@maketitle
\let\QureSavedTitle\title
\let\QureSavedAuthor\author
\let\QureSavedDate\date
\makeatother
\begin{document}
\maketitle
\thispagestyle{plain}
\begin{abstract}\noindent
Automated chest radiograph reporting could reduce documentation burden, but its clinical usefulness
depends on broad finding coverage and control over missed and unsupported abnormalities. These
requirements are difficult to address when finding decisions remain implicit in autoregressive text
generation. We present Qure-VL, a compact vision--language model built on Qwen3.5-2B, for reporting
across more than 100 finding concepts with explicit access to finding decisions. A three-stage
curriculum beginning with 10.62 million training conversations integrates full-ontology JSON,
RadThought long-form reasoning records, hierarchical knowledge graphs, spatial grounding, and
report synthesis. RadThought and graph supervision connect report-derived evidence and anatomical
relations to diagnostic hypotheses and synthesis. A fused 132-label ML-Decoder head shares the
visual representation with the language decoder, enabling per-finding thresholds, post-hoc
calibration, and optional prediction context for reporting. Positive presence-token weighting
complements this interface by adjusting the decoder's decision objective. On a retrospective
31,000-film cohort enriched for rare findings, the final head achieved macro AUROC 0.887 over
32 findings. Across the Stage-2 to intermediate Stage-3 curriculum transition, decoder sensitivity
increased from 0.233 to 0.533 and Youden's $J$ from 0.220 to 0.447 over 45 ontology keys.
Classification-first reporting achieved CheXbert micro-F1 0.539 [95\% CI 0.536, 0.543], exceeding
five open medical VLMs and four closed-source models under the evaluated protocols, and returned
a report for every film. The paired gain over the strongest closed-source model was 0.011
[0.007, 0.014]. Ablations distinguished the benefit of explicit classification from head-derived
context, which provided no detectable gain in report agreement once that classification turn was
present. Qure-VL unifies broad finding supervision, structured reasoning, grounding, and adjustable
finding decisions within one compact reporting model. With 2.73 billion parameters, Qure-VL combines long-tail automated reporting across more than
100 tags with explicit finding-level decision control, offering a compact foundation for
potential deployment in resource-constrained environments.

\end{abstract}
\vspace{4pt}\noindent\textbf{Keywords:} vision--language model; operating point; structured supervision; token weighting;
multi-label classification; radiology report generation; chest radiography.

\section{Introduction}
\label{sec:intro}

A chest radiograph report must turn diverse visual observations into a concise, clinically useful
account of what is present, where it is, and why it matters. Omitting a pneumothorax, asserting an unsupported diagnosis, or misdescribing a device
position can each misdirect care despite fluent prose. Automated reporting has shown clinical
promise: AI-generated drafts shortened reporting time in a reader study \citep{hongreader}. A multicohort clinical evaluation also found that higher sensitivity for
referable abnormalities came with lower specificity \citep{hwangclinical}. These findings make both the preservation of visual evidence and control over finding
decisions central to the development of clinically useful report generators.

Medical vision--language models (VLMs) provide a common framework for recognising findings,
describing image regions, and generating reports \citep{chexagent,maira2,medgemma}. Extending these
capabilities across the breadth of chest radiography poses a supervision problem. Reports
selectively describe salient observations, vary in their treatment of normal anatomy, and provide
uneven coverage of uncommon findings. Learning from report text alone leaves many finding-level
decisions implicit. Broad-ontology supervision must give each finding a consistent place while
preserving the attributes and relationships needed for interpretation: a pleural effusion, its
side, and its associated observations must remain connected in the final report. Relational and
spatial supervision offer ways to make these connections explicit \citep{kgreport,rgrg,maira2}.

Broad coverage also requires control over when a finding is asserted. The balance between missed
and unsupported findings depends on the finding and the intended use of the output. In a
classifier, this balance is exposed through a decision threshold, with discrimination, threshold
selection, and probability calibration evaluated separately \citep{youden,guo}. In an
autoregressive VLM, the corresponding decision is embedded in a token distribution conditioned on
the image, prompt, and preceding text. This distribution does not directly provide standalone image-level class scores or a
per-finding threshold. Making finding decisions accessible within the reporting model is
therefore a distinct requirement from learning to generate clinically plausible text.

We present Qure-VL, a compact chest X-ray VLM built on Qwen3.5-2B that couples reporting across
more than 100 finding concepts with explicit access to finding decisions (Figure~\ref{fig:framework}). A
132-label ML-Decoder head \citep{mldecoder} reads the same visual representation used by the
language decoder and produces a score for each finding. These scores support per-finding
threshold selection and post-hoc calibration; selected predictions can also be supplied as
optional context that the decoder is trained to revise when composing a report. In parallel,
full-ontology JSON generation requires an explicit presence decision for every finding and
records the attributes of positive findings. The two outputs expose complementary views of the model's finding decisions, through
visual classification and through language.

We support this design with aligned supervision for finding recognition, structured reasoning,
grounding, and report synthesis. The curriculum begins with 10.62 million training conversations
constructed from complementary views of image-aligned reports and spatial annotations.
RadThought provides long-form reasoning supervision that progresses from report-derived evidence
and explicit absences through explanations and diagnostic hypotheses to a final synthesis.
Hierarchical knowledge graphs make anatomical and finding-to-finding relations explicit, while
localisation and inverse-grounding targets connect findings to image regions. Together, these
representations supervise the transition from individual observations to a coherent interpretation,
linking finding-level evidence, anatomical structure, diagnostic hypotheses, and report prose.

A three-stage curriculum aligns these capabilities, jointly trains the head and decoder, and
teaches composition with predicted context and intermediate outputs. Positive presence-token
weighting provides a training mechanism for adjusting the decoder's tendency to assert findings,
complementing the head's explicit thresholds. We evaluate report agreement against open- and
closed-source models and examine discrimination, calibration, and localisation separately.
Paired composition analyses then test whether explicit classification, head-derived context, and
longer tool-formatted reasoning chains provide distinct benefits for reporting.

\begin{samepage}
The principal contributions are threefold:
\begin{enumerate}[leftmargin=1.6em,itemsep=3pt]
\item \textbf{Full-ontology supervision and structured long-form reasoning.} A data-preparation
pipeline converts each radiologist report into aligned targets for the same image: full-ontology
JSON, RadThought reasoning records, hierarchical knowledge graphs, localisation boxes, and reports.
The fixed JSON schema gives rare findings explicit positive and negative supervision. RadThought
and knowledge graphs support Qure-VL's long-form reasoning capability by teaching it to connect
finding-level evidence and anatomical relations to multi-level diagnostic hypotheses and a final
synthesis. These complementary targets are integrated into a curriculum beginning with 10.62 million
training conversations (Section~\ref{sec:data}).
\item \textbf{An architecture and training strategy that expose the operating point.} A fused 132-label
ML-Decoder head on the shared vision encoder supplies one thresholdable score per finding and separates
ranking, threshold selection, and calibration from text generation. A three-stage curriculum trains it
jointly with the decoder, and a 6:1 weight on positive presence tokens, with a closed-form binary
interpretation, moves the decoder's own operating point, raising Youden $J$ from 0.220 to 0.447 on the
test cohort (Section~\ref{sec:arch}).
\item \textbf{A long-tail benchmark evaluation with paired ablations.} On a 31,000-film test cohort in
which every finding label has at least 100 positive references, the model is compared with four
closed-source and five open medical VLMs under one scoring protocol, with the same reference reports,
report normaliser, and CheXbert labeller (Tables~\ref{tab:opensource} and~\ref{tab:closedsource}); paired ablations separate the value
of the decision head, an explicit classification turn, routed prediction context, and longer
composition chains.
\end{enumerate}
\end{samepage}

The experiments show that these components solve different problems. The head creates a stable
operating interface; token weighting moves the decoder out of an almost-never-positive regime; an
explicit classification turn structures subsequent generation; and serialised head context had no
detectable effect on report agreement once that turn was present. Treating them as separate
mechanisms is essential for interpreting the ablations. Among our final-model report paths and the
nine comparison models, concise reporting after a classification turn has the highest CheXbert
agreement. Qure-VL supports reporting across more than 100 tags; complementary analyses measure
head and decoder discrimination over the specified evaluation finding sets. Because the
evaluation is retrospective and automated, it characterises
technical behaviour; effects on reporting time, clinically important errors, and patient care
require reader and workflow studies.

\section{Related Work}
\label{sec:related}

\subsection{Medical vision--language representation learning}

Large chest-radiograph collections such as MIMIC-CXR and CheXpert Plus enabled learning from paired images
and radiology text \citep{mimiccxr,chexpertplus}. Contrastive approaches including ConVIRT, GLoRIA, and
BioViL showed that report supervision can produce transferable visual representations and improve
data efficiency \citep{convirt,gloria,biovil}; BioViL-T added temporal structure \citep{biovilt}.
General visual instruction tuning subsequently established a common conversational interface for
perception and generation \citep{llava}, with biomedical systems such as LLaVA-Med, CheXagent, RadFM,
Med-PaLM~M, and MedGemma adapting this interface to medical images
\citep{llavamed,chexagent,radfm,medpalmm,medgemma,medgemma15}. More recent chest radiograph models add
reinforcement learning (UniRG) or reasoning-oriented training (CheXOne) \citep{unirg,chexone}. Our work
differs in treating thresholdable classification as a first-class interface of the same VLM rather
than as an incidental property of generated text.

\subsection{Radiology report generation}

Earlier report generators modelled long-range textual structure with memory-driven transformers and
cross-modal memory networks \citep{r2gen,r2gencmn}. Knowledge-graph and region-guided methods made
relations and spatial evidence more explicit \citep{kgreport,rgrg}. Factual-consistency objectives,
semantic rewards, and retrieval-based generation improved factual consistency or data efficiency
\citep{miura,delbrouck,cxrrepair}. Recent systems expand the task to grounded and conversational
reporting, including MAIRA-2 and lightweight radiology assistants \citep{maira2,llavarad}. These
approaches motivate our use of localisation and relational supervision, but our main focus is the
connection between an auditable decision layer and the report it conditions.

\subsection{Multi-label classification and calibration}

Chest-radiograph classification over fixed disease vocabularies is commonly evaluated with the area under the receiver operating characteristic curve (AUROC),
sensitivity, and specificity \citep{chestxray14,chexpert,chexnet}, but report generators rarely expose
a stable per-class operating point. ML-Decoder provides a scalable query-based head for multi-label
prediction, and asymmetric loss reduces the influence of abundant easy negatives
\citep{mldecoder,asl}. We attach this head directly to the VLM's visual tokens. Threshold selection
follows Youden's index \citep{youden}; probability scale is treated separately, following the
calibration literature \citep{guo}. This distinction matters because a model may rank images well
while producing severely miscalibrated probabilities or using a poor default decision threshold.

\subsection{Evaluation of generated radiology reports}

ROUGE and BERTScore quantify lexical and contextual similarity \citep{rouge,bertscore}. CheXbert
converts text into CheXpert-style labels, providing a standardised measure of finding agreement
\citep{chexbert}. RadGraph measures entities and relations, RadCliQ combines several automatic signals
to predict radiologist error counts, and GREEN uses a language model to annotate clinically significant
discrepancies \citep{radgraph,radcliq,green}; RaTEScore and CRIMSON add entity-level and clinically
weighted assessments, and ReXrank compares systems across reporting benchmarks
\citep{ratescore,crimson,rexrank}. No one metric simultaneously captures broad-ontology finding
accuracy, completeness, negation, and unsupported content. We use CheXbert for a reproducible
finding-agreement measure that can be computed identically for every system. We do not use similarity
scores, because close wording does not ensure that every clinically relevant finding is present, or
language-model judges, whose scores depend on the judge model, its prompt, and its serving
implementation. We complement report-level agreement with analyses of head and decoder discrimination over
explicitly defined finding sets.

\section{Methodology}
\label{sec:approach}

\begin{figure}[t]
\centering
\includegraphics[width=\textwidth]{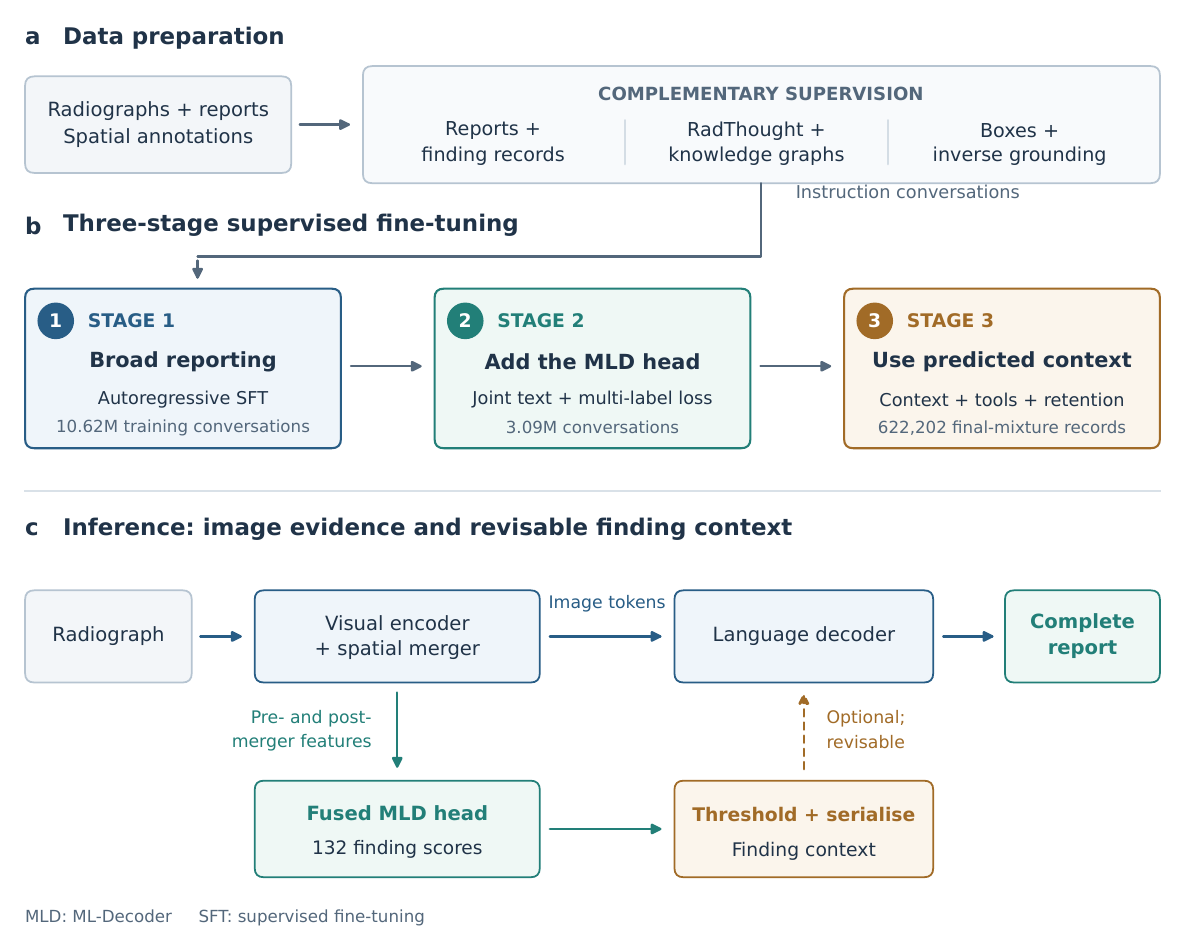}
\caption{\textbf{From complementary supervision to context-conditioned reporting.}
(a) Image-aligned reports and spatial annotations are converted into complementary
supervision families, including RadThought reasoning records and hierarchical knowledge graphs. (b) Three supervised fine-tuning stages learn broad reporting, add the
132-label ML-Decoder (MLD) head, and train composition with predicted context and tools.
Counts are conversations; Stage~3 shows its 622,202-record final mixture. (c) The decoder
and head share visual features. Thresholded head findings may be serialised as optional,
revisable context; at inference, head scoring and report generation are computed in separate
forward passes.}
\label{fig:framework}
\end{figure}

Qure-VL has two coupled outputs: an autoregressive report and a thresholdable vector of
finding scores computed from the same visual representation. Section~\ref{sec:data}
describes how radiologist reports are converted into aligned supervision targets that give
every finding of the ontology, rare ones included, an explicit decision.
Section~\ref{sec:arch} describes the architecture, the objectives that control both
operating points, and the three-stage training strategy. Figure~\ref{fig:framework}
summarises data preparation, training, and inference.

\subsection{Data preparation}
\label{sec:data}\label{sec:supervision}

\subsubsection{Source data and vocabularies}
Training images came from MIMIC-CXR \citep{mimiccxr}, CheXpert Plus \citep{chexpertplus}, and
de-identified radiographs purchased from data providers in the USA and India. The data
include portable studies, support devices, and postoperative appearances. Radiologist reports supply the textual
evidence for every non-spatial target. Teacher language models reorganised the report content
into the target formats and were instructed not to add diagnoses absent from the report, so the
targets are restructurings of the report rather than new observations. Spatial targets come
from in-house segmentation outputs and device and landmark annotations.
Table~\ref{tab:supervision} reports conversations or derived records rather than independent
examinations, because one study can supply several targets. Appendix~\ref{app:data} gives a
full description of the training and test data, and Appendix~\ref{app:tables} lists the head
vocabulary.

Two vocabularies are used. The generative ontology contains more than 100 report-facing
finding concepts, grouped under general findings, lung cancer, chronic obstructive pulmonary
disease, interstitial lung disease, pulmonary hypertension, edema, and other findings. The head
vocabulary contains 132 canonical tags covering findings, devices, and study states. The two
differ in granularity and aliases, so comparing them requires an explicit mapping.

\subsubsection{Full-ontology classification targets}
The decoder target was a JSON object over approximately 120 report-facing findings. Every
finding key maps to four fields---\texttt{presence}, \texttt{size}, \texttt{location}, and
\texttt{characteristics}---for example:
\begin{lstlisting}[basicstyle=\ttfamily\small,frame=none,backgroundcolor=\color{white},xleftmargin=2.5em,aboveskip=4pt,belowskip=4pt]
"pleural_effusion": {
  "presence": true, "size": "small",
  "location": "left", "characteristics": [...]}
\end{lstlisting}
An absent finding uses \texttt{"presence": false} and null attributes. The fixed schema asks
the same visual question at a known token position and retains attributes for report
generation. Our initial classification corpus was positive-only: it listed only present
findings, so every presence token was \texttt{true} and the decoder could learn the syntax
without inspecting the image. Enumerating the full ontology converted every slot into a
true/false decision, which matters most for long-tail findings that a positive-only record
rarely contains. After canonicalisation, the corpus contained 3,089,726 conversations.

The discriminative target was a 132-element binary vector, matched to the image identifier for
639,134 studies (2,479,866 positive assignments, 3.88 per study). Images without a label vector
are masked from the head loss rather than treated as all-negative. Both targets are derived
from the report, so a finding that the report does not mention may still be present in the
image.

\subsubsection{RadThought and complementary supervision}
RadThought is a report-derived supervision format for long-form, structured radiological reasoning.
Each record begins with evidence predicates encoding findings, explicit absences, anatomy, severity,
and other attributes. It then develops section-wise explanations and multi-level diagnostic
hypotheses before a final synthesis. This organisation separates what the source report states from
interpretations supported by those statements and trains the decoder to retain evidence across an
extended reasoning sequence. The records are generated training text; no symbolic solver is run and
formal entailment is not checked.

Hierarchical knowledge graphs complement RadThought by organising positive findings through
anatomical and typed relations, such as a finding's site, morphology, and associations. RadThought
provides the progression from evidence to interpretation, while the graph makes the relationships
used in that progression explicit. Composed conversations link these representations to full-ontology
classification and report generation. Their supervision supports structured long-form output;
their separate effects on reporting accuracy are not isolated by the present experiments.

The remaining targets connect these representations to spatial evidence and clinical prose.
Boxes connect labels to image regions in a normalised 0--1000 frame, inverse grounding names the
finding in a given region, and two-image targets describe change between studies. Report and section
targets teach conversion into anatomical JSON reports, ontology reports, and concise Findings,
Impression, and Recommendations (FIR) reports. Head-guided conversations serialise predictions of
the trained head as context while retaining the report-derived target, and tool-formatted
conversations express the same operations as requests and responses. Table~\ref{tab:supervision}
gives the record counts and intended role of each family.

\begin{table}[t]
\centering\small
\caption{\textbf{Aligned supervision targets.}}
\label{tab:supervision}
\begin{tabularx}{\textwidth}{@{}l r X@{}}
\toprule\rowcolor{tablehead} \textbf{Supervision target} & \textbf{Records} & \textbf{Primary role} \\
\midrule
132-label binary vector & 639,134 studies & Discriminative head supervision\\
Full-ontology classification JSON & 3,089,726 & Explicit positive and negative decisions\\
RadThought reasoning records & 710,866 & Evidence, diagnostic hypotheses, and synthesis\\
Hierarchical knowledge graph & 1,451,706 & Anatomy and typed relations\\
Reports and section tasks & 1,055,549 & Comprehensive and concise generation\\
Two-image comparison & 490,796 pairs & Longitudinal change\\
Localisation boxes & 2,280,105 & Pathology, device, landmark grounding\\
Composed / head-guided / final mixture & 403,820 / 71,074 / 622,202 & Composition and context use\\
\bottomrule
\end{tabularx}
\par\vspace{5pt}
\begin{minipage}{\textwidth}\footnotesize\raggedright
Counts are generated records, not additive
study counts; one study can contribute to several rows.
\end{minipage}

\end{table}

\subsubsection{Assembly and quality control}
Targets derived from the same image are linked by a unique image identifier. Each conversation
is checked for valid JSON, well-formed roles, readable images, and agreement between the image
list and image-placeholder tokens; corrupt images are excluded, and 1,534 unparseable
classification records were removed. Later-stage conversations are additionally cleaned of
malformed box records and of identification and prior-comparison headings in single-image
reports, and box-bearing examples receive only photometric augmentation so that coordinates
remain valid. Validation conversations are held out at the conversation level, which does not
guarantee patient-level separation; separation of the test cohort from training is audited
separately (Section~\ref{sec:cohorts}).

\subsection{Architecture and training strategy}
\label{sec:arch}

\begin{figure}[t]\centering
\includegraphics[width=\textwidth]{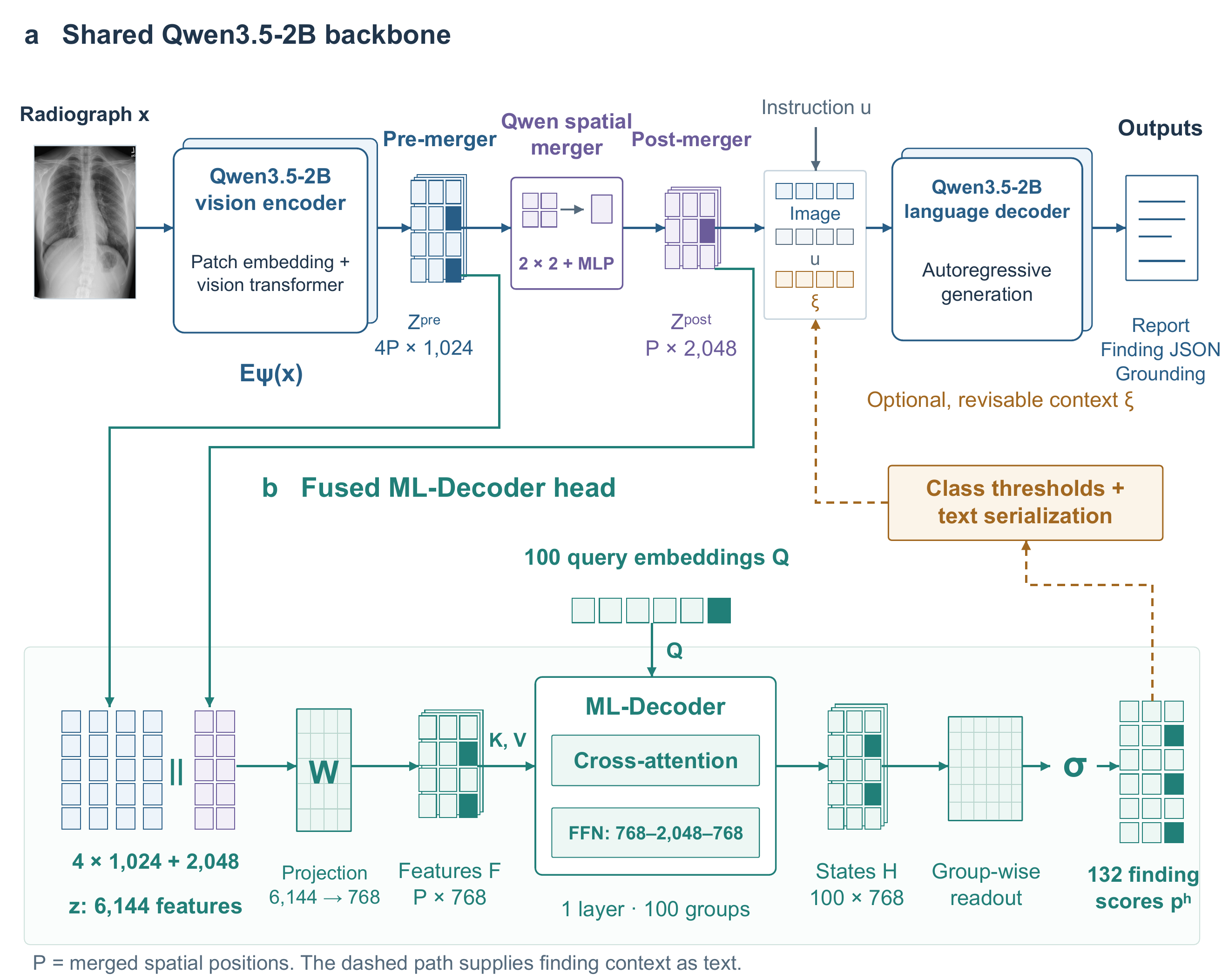}
\caption{\textbf{Qwen3.5-2B backbone with a fused discriminative interface.}
(a) The Qwen vision encoder, spatial merger, and language decoder provide the
shared backbone; their internal layers are summarised. (b) The added MLD head
concatenates four pre-merger features and one post-merger feature at each spatial
position, projects the resulting 6,144-dimensional vector to width 768, and uses
100 query embeddings and group-wise readout to produce 132 finding scores.
Class-specific thresholds select findings for optional, revisable text context
(dashed path); the head-only route is shown. At inference, head scoring and generation
are separate forward passes. Tensor dimensions match the trained model; decoder internals
are schematic.}
\label{fig:arch}
\end{figure}

\subsubsection{Backbone and output interfaces}
\label{sec:interfaces}

Qure-VL is initialised from Qwen3.5-2B \citep{qwen35} (Figure~\ref{fig:arch}a). Its 306M-parameter
vision transformer has 24 blocks of width 1,024 and tokenises images into $16\times16$ patches
under a 2,500-image-token cap; a $2\times2$ spatial merger concatenates neighbouring visual
tokens and projects them to width 2,048. The 2.40B-parameter language decoder has 24 blocks,
18 with linear attention and six with full attention. The tokenizer adds the 132 head tags and
two boundary tokens for structured reasoning records. All tasks share one chat format.

Let $\Theta=(\psi,\eta,\theta)$ denote the visual encoder, spatial merger, and
autoregressive decoder. For image $x$, instruction $u$, optional screening context $\xi$,
and output sequence $r=(r_1,\ldots,r_T)$,
\begin{equation}
p_\Theta(r\mid x,u,\xi)=\prod_{t=1}^{T}p_\Theta(r_t\mid r_{<t},x,u,\xi).
\label{eq:ar}
\end{equation}
The instruction selects the representation: a finding record, labelled boxes in the
normalised 0--1000 coordinate frame, or a report. The same next-token interface is used for
all three.

The head returns the 132-dimensional score vector
$\mathbf p^{\mathrm h}=(p^{\mathrm h}_1,\ldots,p^{\mathrm h}_{132})$. Given class-specific
thresholds $\mathbf t$, the deterministic operator $\kappa_{\mathbf t}$ selects scores above
their thresholds and serialises the corresponding finding names and positive verdicts as
screening text, $\xi=\kappa_{\mathbf t}(\mathbf p^{\mathrm h})$. This text is optional
context, not a second image or an independently verified result.

Two report-generation protocols use these interfaces differently. \emph{Direct FIR} generates
a concise report with Findings, Impression, and Recommendations in one decoder turn from the
image and optional thresholded head context:
\begin{equation}
r\sim p_\Theta\bigl(\cdot\mid x,u_{\mathrm{FIR}},\kappa_{\mathbf t}(\mathbf p^{\mathrm h})\bigr).
\label{eq:fir}
\end{equation}
In \emph{classification$\to$FIR}, the decoder first emits the complete classification JSON
$a$ and then conditions the FIR turn on that explicit record,
\begin{equation}
a\sim p_\Theta(\cdot\mid x,u_{\mathrm{cls}},\xi),\qquad
r\sim p_\Theta(\cdot\mid x,u_{\mathrm{FIR}},\xi,a).
\label{eq:clsfir}
\end{equation}
A third, the \emph{ontology-report} protocol, requests the broader report format directly.
A no-prior variant of each protocol sets $\xi=\varnothing$. These definitions distinguish an
intermediate record generated by the decoder from predictions supplied by the discriminative
head.

\subsubsection{Fused decision head}
\label{sec:head}

The encoder produces pre-merger features
$Z^{\mathrm{pre}}=E_\psi(x)\in\mathbb R^{4P\times1024}$, and the merger produces
$Z^{\mathrm{post}}=M_\eta(Z^{\mathrm{pre}})\in\mathbb R^{P\times2048}$ for $P$ merged
positions. For merged position $j$, the fused head retains the four corresponding fine tokens
and the merged token (Figure~\ref{fig:arch}b):
\begin{equation}
z_j=\operatorname{concat}\!\left(Z^{\mathrm{pre}}_{n_{j1}},\ldots,Z^{\mathrm{pre}}_{n_{j4}},
Z^{\mathrm{post}}_j\right)\in\mathbb R^{6144},
\qquad f_j=Wz_j\in\mathbb R^{768}.
\label{eq:fused}
\end{equation}
This preserves local detail while using the same post-merger representation supplied to the
decoder.

The ML-Decoder (MLD) head \citep{mldecoder} attends from $G=100$ fixed group queries
$Q\in\mathbb R^{G\times768}$ to $F=(f_1,\ldots,f_P)$. With $H=\mathrm{Dec}_\phi(Q,F)$, label
$c$ receives
\begin{equation}
s_c=\mathbf w_c^{\top}H_{g(c)}+b_c,\qquad
p^{\mathrm h}_c=\sigma(s_c)=\frac{1}{1+e^{-s_c}},\qquad c\in\mathcal C_{\mathrm h},
\label{eq:mld}
\end{equation}
where $g(c)$ assigns label $c$ to a query group. The 12.8M-parameter head returns 132 scores;
with it, the model stores approximately 2.73B parameters. Unlike token probabilities, this
vector is not conditioned on the wording or order of a generated report. It is therefore
directly thresholdable, although its raw sigmoid values are not automatically calibrated
probabilities.

\subsubsection{Supervised objectives and operating-point control}
\label{sec:objectives}

For batch $\mathcal B$, let $\mathcal T_i$ index supervised assistant tokens and $h_{it}$
denote their causal history. The normalised weighted language loss is
\begin{equation}
\mathcal L_{\mathrm{AR}}(\mathcal B)=-\frac{1}{Z_{\mathcal B}}\sum_{i\in\mathcal B}
\sum_{t\in\mathcal T_i}\omega_{it}\log p_\Theta(r_{it}\mid h_{it}),\qquad
Z_{\mathcal B}=\sum_{i,t}\omega_{it}.
\label{eq:lar}
\end{equation}
Prompts and injected observations are masked; assistant-generated outputs, including
tool-shaped responses, remain prediction targets.

For head-labelled examples $\mathcal B_{\mathrm h}$, let $\mathbf y_i\in\{0,1\}^{132}$ and
$\bar p_{ic}=\max(p^{\mathrm h}_{ic}-\tau,0)$. The asymmetric loss \citep{asl} is
\begin{equation}
\begin{split}
\ell^{(i)}_{\mathrm{ASL}}=-\sum_{c=1}^{132}\Bigl[
&\alpha_c^{+}\,y_{ic}\,(1-p^{\mathrm h}_{ic})^{\gamma_+}\log p^{\mathrm h}_{ic}\\
&+\alpha_c^{-}\,(1-y_{ic})\,\bar p_{ic}^{\,\gamma_-}\log(1-\bar p_{ic})\Bigr],
\end{split}
\label{eq:asl}
\end{equation}
with $\gamma_+=1$, $\gamma_-=8$, $\tau=0.05$, $\alpha_c^{+}=e^{1-\pi_c}$, and
$\alpha_c^{-}=e^{\pi_c}$ for training prevalence $\pi_c$, so the positive weight is larger for
rarer labels. The joint objective is
\begin{equation}
\mathcal L(\mathcal B)=\lambda_{\mathrm{AR}}\mathcal L_{\mathrm{AR}}(\mathcal B)
+\lambda_{\mathrm{ASL}}\frac{1}{|\mathcal B_{\mathrm h}|}\sum_{i\in\mathcal B_{\mathrm h}}
\ell^{(i)}_{\mathrm{ASL}},
\label{eq:joint}
\end{equation}
where examples without a matched 132-label vector are masked rather than treated as
all-negative.

\begin{table}[t]
\centering\small
\caption{\textbf{Three-stage SFT recipe.}}
\label{tab:recipe}
\begin{tabularx}{\textwidth}{@{}l>{\raggedright\arraybackslash}X>{\raggedright\arraybackslash}X>{\raggedright\arraybackslash}X@{}}
\toprule\rowcolor{tablehead}  & \textbf{Stage 1: full data} & \textbf{Stage 2: MLD head} & \textbf{Stage 3: context + tools} \\
\midrule
Purpose & Broad reporting representations & Thresholdable finding scores
 & Use predicted context and compose tasks\\
Supervision & Heterogeneous full corpus & Full ontology + 132-label vector
 & Compositions, head priors, tools, retention\\
Data scale & 10.62M conversations & 3.09M before split & Successive mixtures; final 622,202\\
Objective & Autoregressive & Autoregressive + asymmetric & Weighted AR; head loss when enabled\\
Trainable & E + M + D & E + M + D + H & M + D initially; then all\\
Global batch & 256 packed & 1,120 unpacked & 1,024 unpacked\\
Selected model & After 5,191 steps & After 1,800 steps & Final (after tool continuations)\\
\bottomrule
\end{tabularx}
\par\vspace{5pt}
\begin{minipage}{\textwidth}\footnotesize\raggedright
E: visual encoder; M: merger; D: language
decoder; H: ML-Decoder head. Appendix~\ref{app:training} gives the full configuration.
\end{minipage}

\end{table}

Stage~3 sets token weights to 6 for \texttt{true}, 1 for \texttt{false}, and 0.5 for JSON
scaffolding. For an idealised binary presence slot with true conditional probability
$\pi^{*}$, weight $w$ changes the optimum to
\begin{equation}
\widetilde\pi=\frac{w\pi^{*}}{w\pi^{*}+1-\pi^{*}},\qquad
\operatorname{logit}\widetilde\pi=\operatorname{logit}\pi^{*}+\log w.
\label{eq:weight}
\end{equation}
Greedy decoding therefore switches at $\pi^{*}>1/(1+w)$ in the binary idealisation: $1/7$
rather than $1/2$ for $w=6$. This makes token weighting an explicit intervention on the
decoder's operating point. The relation is directional in the full model because entries
overlap and outputs are multi-token.

The head exposes a separate operating point after training. A validation policy may select
the threshold that maximises Youden's index \citep{youden},
\begin{equation}
t^{*}_c=\arg\max_{t}\,\bigl[\mathrm{sens}_c(t)+\mathrm{spec}_c(t)-1\bigr],\qquad
\widehat y^{\,\mathrm h}_c=\mathbf 1\bigl[p^{\mathrm h}_c\ge t^{*}_c\bigr].
\label{eq:youden}
\end{equation}
Ranking, threshold choice, and probability calibration are distinct. We assess the last
with the expected calibration error (ECE) \citep{guo} and the Brier score,
\begin{equation}
\mathrm{ECE}_c=\sum_{m=1}^{M}\frac{|B_m|}{N}\,\bigl|\bar y_{c,B_m}-\bar p_{c,B_m}\bigr|,
\qquad
\mathrm{Brier}_c=\frac{1}{N}\sum_{i}\bigl(p^{\mathrm h}_{ic}-y_{ic}\bigr)^2,
\label{eq:ece}
\end{equation}
where $B_m$ is the $m$-th of $M$ score bins over $N$ images, and $\bar y_{c,B_m}$ and
$\bar p_{c,B_m}$ are the observed prevalence and mean score in that bin. Platt or isotonic
maps may repair the probability scale; they do not choose the desired
sensitivity--specificity trade-off.

\subsubsection{Three-stage training strategy}
\label{sec:curriculum}

The three supervised fine-tuning (SFT) stages separate representation learning, addition of
the decision interface, and learning to use that interface. Table~\ref{tab:recipe}
summarises the principal SFT recipe.

Stage~1 aligns nine task families under uniform autoregressive loss. Stage~2 attaches the
head and jointly trains all modules with $\lambda_{\mathrm{AR}}=1$ and
$\lambda_{\mathrm{ASL}}=0.03$; packing is disabled to keep each image aligned with its
132-label vector. Stage~3 first freezes the encoder and head while the merger and decoder
learn weighted presence decisions, compositions, and 71,074 predicted-context records. Later
tool continuations unfreeze all modules; the final mixture contains 502,000 tool and 120,202
retention records. Unless stated otherwise, results use the final model. The decoder
operating-point analysis (Section~\ref{sec:res-operating}) and the paired comparison of decoder
and head scores (Section~\ref{sec:res-scores}) use the intermediate Stage-3 checkpoint, taken
at the end of the first (composition) continuation and before the head-guided and tool
continuations.

For head-guided record $i$, $\mathbf p^{\mathrm h}_i$ is its 132-dimensional score vector and
$\xi_i=\kappa_{\mathbf t}(\mathbf p^{\mathrm h}_i)$ is the thresholded screening text defined
above. Whole-context dropout and independent confident-entry dropout are each applied with
probability 0.15. With $q$ denoting this corruption process,
\begin{equation}
\mathcal L_{\mathrm{ctx}}(\mathcal B)=\mathbb E_{\widetilde{\mathcal B}\sim q(\cdot\mid\mathcal B)}
\bigl[\mathcal L_{\mathrm{AR}}(\widetilde{\mathcal B})\bigr].
\label{eq:ctx}
\end{equation}
Only the context changes; the image and report-derived target remain fixed. This trains the
decoder to use, reject, or supplement the head prior rather than enforcing agreement with it.

\section{Evaluation}
\label{sec:evaluation}

\subsection{Evaluation cohorts and endpoints}
\label{sec:cohorts}

All test data are retrospective, de-identified chest radiographs with radiologist-authored
reports (Table~\ref{tab:cohorts}; Appendix~\ref{app:data}). The evaluation pool contains
135,351 radiographs from purchased collections in the USA and India; it supplies the
benchmark and the composition subset and defines the support
criteria of the finding subsets analysed below. Generated reports are always compared with the
original radiologist report, never with a rewritten training target.

\paragraph{Benchmark cohort.} Reporting and classification are evaluated on a fixed benchmark
of 31,000 films sampled from the purchased data, each with a de-identified
reference report and 69 report-derived finding labels. Sampling enriched rare findings so that
even tail findings have meaningful prevalence: each label has at least 100 positive references
(Appendix Table~\ref{tab:benchmark-labels}). The benchmark includes 1,000 added films negative
for all 69 labels; its references average 2.02 positive CheXbert labels per film. Reference and
candidate reports pass through one normaliser, which keeps findings and impression and removes
identifiers, administrative and history fields, sign-offs, and comparison phrases; both are cut
to 2,600 characters. The benchmark is an enriched sample of the purchased data; enrichment changes the case
mix, so prevalence-dependent quantities (ECE, Brier score,
micro-F1) and the classification values are not population estimates. Table~\ref{tab:cohorts}
also lists the composition subset (Section~\ref{sec:ablations}) and the localisation cohort,
with mask-derived rather than manually delineated boxes.

\begin{table}[tbp]\centering\small\setlength{\tabcolsep}{4pt}
\caption{\textbf{Evaluation cohorts.}}
\label{tab:cohorts}
\begin{tabularx}{\textwidth}{@{}>{\raggedright\arraybackslash}p{2.3cm}r>{\raggedright\arraybackslash}X>{\raggedright\arraybackslash}X@{}}
\toprule\rowcolor{tablehead} \textbf{Cohort} & \textbf{Films} & \textbf{Source and reference standard} & \textbf{Analyses} \\
\midrule
Evaluation pool & 135,351 & Purchased collections from the USA and India;
radiologist reports & Source of the benchmark and composition subset; finding-support criteria\\
Benchmark & 31,000 & Purchased data; radiologist reports and 69 report-derived labels
($\ge$100 positives each); 1,000 added films negative for all 69 labels & Reporting (12 systems); head (32
findings); calibration (22); decoder (45 keys); decoder--head AUROC (89 rows)\\
Composition subset & 2,363 & Benchmark films among the 10,000 pool films of the composition
study & Context ablation; 29 configurations\\
Localisation cohort & 50,302 & Separate purchased-data cohort, disjoint from the benchmark;
mask-derived boxes for 26 classes & Box localisation\\
\bottomrule
\end{tabularx}
\par\vspace{5pt}
\begin{minipage}{\textwidth}\footnotesize\raggedright
Counts are radiographs (films); all data are
retrospective and de-identified. Finding counts in the last column are the subsets used by
each analysis.
\end{minipage}

\end{table}

\paragraph{Separation from training.} An image-key audit found no benchmark film in the
training data. At the study level, 257 benchmark films (0.8\%) share a study with a training
image; excluding them changes CheXbert micro-F1 by at most 0.001 for any of our reporting paths
and for GPT-6 Astra. Because the purchased collections contribute to both training and
testing, and image keys do not establish patient-level separation, the benchmark is an internal
rather than an external test set.

\paragraph{Classification endpoints.} The head is evaluated on 32 findings, each with at least
2,000 positive references in the evaluation pool and at least 431 on the benchmark. We
macro-average per-finding sensitivity, specificity, Youden $J$, balanced accuracy, and AUROC.
Fixed thresholds (Eq.~\eqref{eq:youden}) were selected on 1,000 films, 250 of which belong to
the benchmark, so we also report thresholded results on the 30,750 films outside the fitting
set; AUROC does not depend on the thresholds. The routed verdict, serialised as head context,
uses the head score for 25 of these findings and the mean of head and decoder-presence scores
for seven. Calibration covers the 22 head classes with at least 2,000 pool positives, each
counted against its own report-derived reference tag (a set overlapping, but not nested with,
the 32 thresholded findings): 15-bin ECE and Brier score (Eq.~\eqref{eq:ece}) before and after
Platt and isotonic maps cross-fitted between alternating film-index halves of the benchmark
(out-of-fold, but within one distribution).

The decoder's operating point is measured from greedy presence decisions over 45 keys of its
full-ontology JSON, each with at least 1,000 positives among the 126,856 pool films that have
Stage-2, Stage-3, and head outputs and at least 181 on the benchmark. The keys include a
CT-recommendation flag, an artifacts entry, and two effusion keys that share one reference label
(Appendix Table~\ref{tab:decoder45}). To compare ranking, we score per source row the head (MLD)
and the decoder's presence probability derived from JSON token log-probabilities rather than from
the generated Boolean value (LLM-JSON), both at the intermediate Stage-3 checkpoint of the
operating-point analysis. LLM-JSON is scored for the 89 source rows (decoder JSON keys, not
benchmark labels) emitted for at least 95\% of films and with at least 10 positive references; the
49 with a head counterpart form the paired comparison. Every row is scored on all 31,000 films; a
row not emitted for a film receives the minimum presence probability (Appendix~\ref{app:auc}).

\paragraph{Report endpoints.} We evaluate three paths of the final model:
classification$\to$FIR (Eq.~\eqref{eq:clsfir}), direct FIR (Eq.~\eqref{eq:fir}), and the
ontology report. For direct FIR, an output with no extractable report is decoded again with a
constrained report-opening prefix (the recovery procedure). CheXbert provides a reproducible
finding-level score, but only for 14 conditions \citep{chexbert}. Counting present and uncertain
states as positive, we report micro-F1 pooled over reports and labels, macro-F1 as the unweighted
mean of the 14 per-label values, and top-5 micro-F1 over cardiomegaly, edema, consolidation,
atelectasis, and pleural effusion. Agreement on these labels does not show that the rest of a
report is correct: findings outside the 14 conditions and attributes such as laterality, location,
and severity are not scored. The scored ontology text spans five report sections and is
substantially longer than the FIR text of the concise paths, but only its 14-label projection
enters the score. CheXbert compares texts rather than the radiograph, so a label unsupported by the
reference is a textual discrepancy, not a confirmed image-level error. Films without a report are excluded from that
system's scores (complete case), so scored-film counts and output coverage accompany every result
(Appendix~\ref{app:metrics}).

\paragraph{Comparison systems.} Four closed-source general-purpose models (GPT-6 Astra,
Gemini 3.1 Pro, Claude Opus 5.5, and DeepSeek v4.1 Flash) each receive one radiograph (RGB JPEG,
longest side 1,536 pixels) and one fixed instruction, selected on a separate 149-image
development split to discourage descriptions of absent ECG leads and invented prior
comparisons; no indication, view metadata, prior study, or exemplar is supplied, and
temperature is 0 where the interface accepts it. Five open medical models, UniRG-CXR
\citep{unirg}, CheXOne \citep{chexone}, MedGemma-4B, MedGemma-1.5-4B, and MedGemma-27B
\citep{medgemma,medgemma15}, are served with vLLM and prompted once per film for a FINDINGS
section (896-pixel JPEG, temperature 0, 380 output tokens). Our model likewise receives only the
radiograph, with greedy decoding and head verdicts computed from the same image. Instructions
differ between groups, so each system is measured under a fixed single-image protocol, not one
shared prompt.

\paragraph{Localisation and statistical analysis.} Box predictions in the $[0,1000]^2$ frame
are quantised to the 50-unit training grid, deduplicated with per-label non-maximum suppression
at 0.45, and greedily matched to reference boxes. We report matched-box intersection over union
(IoU) and Dice, together with precision, recall, and F1 at IoU$\,\ge0.5$ over all images,
including finding-negative images; macro overlap includes classes with at least 30 matched
boxes. Confidence intervals use 2,000 film-level bootstrap resamples, with CheXbert micro-F1
recomputed from pooled confusion counts. Differences between systems, paths, or training stages
are paired and resample the films scored for both members of the pair. Intervals treat films as
independent, are not clustered by patient, and are not adjusted for multiple comparisons.

\subsection{Ablation questions and comparison sets}
\label{sec:ablations}

Each ablation is tied to one technical question. First, does Stage~3 move the decoder away from
the false-negative-heavy operating point learned in Stage~2? We compare the Stage-2 model with
the intermediate Stage-3 checkpoint, taken after the composition continuation that introduces
the 6:1 presence-token weight (Eq.~\eqref{eq:weight}), on the 31,000 films and 45 keys. Because
that continuation also changes the training mixture, the comparison measures
the Stage-3 intervention as a whole, not token weighting alone.

Second, when a report improves after an explicit classification step, is the gain caused by the
generated JSON record or by screening context from the head? Six arms of the composition study
add or remove thresholded head context within each report path, and thereby also contrast direct
with classification-first generation, on the 2,363 benchmark films of the study. For direct FIR
only, the two arms also differ in decoding prefix: the no-context arm begins with a forced JSON
prefix and the context-enabled arm invokes the recovery procedure, so the direct-FIR pair is not a
pure context ablation.

Third, do longer reasoning and tool-formatted chains improve the final report? The
29-configuration composition study (six context arms, fourteen report-format variants, and nine
tool chains) compares each variant with routed classification$\to$FIR only on the films scored
for both (1,076--2,363 pairs); within-ontology contrasts use routed ontology reporting as the
reference. Tool chains receive only the radiograph and, when enabled, head context; every
intermediate response is generated by the model itself. These are exploratory inference-format experiments
with the final model, not ablations of the training data.

\section{Results and Analysis}
\label{sec:results}

Unless stated otherwise, results are for the final model on the 31,000-film cohort
(Section~\ref{sec:cohorts}); localisation uses the separate 50,302-image cohort. Brackets give
film-bootstrap 95\% confidence intervals, and differences are paired on the films scored for both
members of a comparison. Table~\ref{tab:principal} summarises the principal results.
Sections~\ref{sec:res-open} and~\ref{sec:res-closed} compare Qure-VL with open-source and
closed-source models, and Section~\ref{sec:res-ours} analyses the model itself.

\begin{table}[tbp]\centering\small\setlength{\tabcolsep}{4pt}
\caption{\textbf{Principal results for Qure-VL on the 31,000-film test cohort.}}
\label{tab:principal}
\begin{tabularx}{\textwidth}{@{}>{\raggedright\arraybackslash}p{0.14\textwidth}>{\raggedright\arraybackslash}p{0.27\textwidth}>{\raggedright\arraybackslash}X>{\raggedleft\arraybackslash}p{0.28\textwidth}@{}}\toprule\rowcolor{tablehead} \textbf{Domain} & \textbf{Metric} & \textbf{Protocol} & \textbf{Result} \\\midrule
Operating point & Sensitivity / specificity / $J$ & Stage 2 decoder; 45 ontology keys & 0.233 / 0.987 / 0.220\\
 & & Stage 3 decoder; same keys & 0.533 / 0.914 / 0.447\\
 & $\Delta J$, Stage 3 $-$ Stage 2 & Paired & +0.227 [0.222, 0.231]\\\midrule
Classification & Sensitivity / specificity & Head only; 32 findings & 0.826 / 0.803\\
 & $J$ / balanced accuracy / AUROC & Same & 0.629 / 0.815 / 0.887\\\midrule
Calibration & ECE, raw $\to$ isotonic & 22 findings; 15 bins; cross-fitted & 0.494 $\to$ 0.003\\
 & Brier, raw $\to$ isotonic & Same & 0.307 $\to$ 0.052\\\midrule
Localisation & F1 (precision / recall) & 50,302 images; IoU $\ge 0.5$ & 0.297 (0.471 / 0.217)\\\midrule
Report & CheXbert micro-F1 & Classification $\to$ FIR & 0.539 [0.536, 0.543]\\
 & $\Delta$ CheXbert micro-F1 & vs GPT-6 Astra, paired & +0.011 [+0.007, +0.014]\\
 & Report availability & Classification $\to$ FIR / ontology / direct FIR & 100.0\% / 97.5\% / 99.5\%\\\midrule
Efficiency & Head / FIR / classification $\to$ FIR & One H200-class GPU; batched & 0.12 / 0.31 / 0.58 s\\
\bottomrule\end{tabularx}
\par\vspace{5pt}
\begin{minipage}{\textwidth}\footnotesize\raggedright
Brackets are film-level bootstrap
95\% CIs (2,000 resamples). The operating-point rows use the Stage-2 model and the Stage-3 model after its composition
continuation; all other rows use the final model. Localisation uses the separate 50,302-image cohort.
\end{minipage}

\end{table}

\subsection{Comparison with open-source models}
\label{sec:res-open}

Table~\ref{tab:opensource} compares our three report paths with five open medical VLMs, each
prompted for a findings section and scored on the 30,607 films for which it returned a report
(Section~\ref{sec:cohorts}). UniRG-CXR (0.462 [0.458, 0.466]) and CheXOne (0.458 [0.455, 0.462])
lead the open models on CheXbert micro-F1, and the three MedGemma variants score 0.350--0.373. Every
one of our paths is above all five. On paired films, classification$\to$FIR exceeds UniRG-CXR by
0.077 [0.074, 0.081] and CheXOne by 0.081 [0.077, 0.085], and the MedGemma variants by 0.167--0.190.
The margin is wider on macro-F1 (0.439 against at most 0.354), so it is not confined to the most
frequent labels. CheXOne's macro-F1 (0.286) lies far below its micro-F1, reflecting near-zero F1
for pneumonia (0.001) and consolidation (0.007).

The open models also assert fewer findings than the reference reports. Four of the five name 1.62--1.80
positive CheXbert labels per report against 2.02 in the references (MedGemma-27B 2.18), whereas our
paths assert 2.03--2.33; for these four models lower agreement accompanies under-assertion. Per-label
F1 (Appendix Table~\ref{tab:open-per-label}) shows where the gain arises: classification$\to$FIR has
the highest F1 on ten of fourteen labels, most widely on fracture (0.458 versus at most 0.242), pleural
other (0.320 versus 0.144) and lung lesion (0.358 versus 0.233), whereas CheXOne is higher on lung
opacity (0.597) and edema (0.395), and on edema four of the five open models exceed our path. The open
models received a different prompt and image resolution from ours, and our model was trained on
reports from the same collection as the references, so the comparison describes each system under its
own protocol rather than a matched ranking.

\begin{table}[tbp]\centering\footnotesize\setlength{\tabcolsep}{3pt}
\caption{\textbf{Comparison with open-source medical models on the 31,000-film test cohort.}}
\label{tab:opensource}
\begin{tabularx}{\textwidth}{@{}Xrccccc@{}}\toprule\rowcolor{tablehead}
\textbf{System} & $N$ & \shortstack{\textbf{CheXbert}\\\textbf{micro-F1}} & \shortstack{\textbf{CheXbert}\\\textbf{macro-F1}}
& \shortstack{\textbf{Top-5}\\\textbf{micro-F1}} & \shortstack{\textbf{Positive}\\\textbf{labels/film}} & \shortstack{\textbf{$\Delta$ micro-F1 vs}\\\textbf{classification $\to$ FIR}}\\\midrule
\rowcolor{tablegroup}\multicolumn{7}{@{}l}{\bfseries Open-source medical models}\\[2pt]
UniRG-CXR \citep{unirg} & 30,607 & \begin{tabular}[t]{@{}c@{}}0.462\\{\scriptsize [0.458, 0.466]}\end{tabular} & \begin{tabular}[t]{@{}c@{}}0.354\\{\scriptsize [0.350, 0.358]}\end{tabular} & 0.491 & 1.78 & \begin{tabular}[t]{@{}c@{}}$-$0.077\\{\scriptsize [$-$0.081, $-$0.074]}\end{tabular}\\[4pt]
CheXOne \citep{chexone} & 30,607 & \begin{tabular}[t]{@{}c@{}}0.458\\{\scriptsize [0.455, 0.462]}\end{tabular} & \begin{tabular}[t]{@{}c@{}}0.286\\{\scriptsize [0.284, 0.289]}\end{tabular} & 0.449 & 1.65 & \begin{tabular}[t]{@{}c@{}}$-$0.081\\{\scriptsize [$-$0.085, $-$0.077]}\end{tabular}\\[4pt]
MedGemma-4B \citep{medgemma} & 30,607 & \begin{tabular}[t]{@{}c@{}}0.373\\{\scriptsize [0.369, 0.377]}\end{tabular} & \begin{tabular}[t]{@{}c@{}}0.279\\{\scriptsize [0.275, 0.282]}\end{tabular} & 0.409 & 1.80 & \begin{tabular}[t]{@{}c@{}}$-$0.167\\{\scriptsize [$-$0.171, $-$0.163]}\end{tabular}\\[4pt]
MedGemma-1.5-4B \citep{medgemma15} & 30,607 & \begin{tabular}[t]{@{}c@{}}0.350\\{\scriptsize [0.346, 0.354]}\end{tabular} & \begin{tabular}[t]{@{}c@{}}0.268\\{\scriptsize [0.265, 0.272]}\end{tabular} & 0.444 & 1.62 & \begin{tabular}[t]{@{}c@{}}$-$0.190\\{\scriptsize [$-$0.194, $-$0.186]}\end{tabular}\\[4pt]
MedGemma-27B \citep{medgemma} & 30,607 & \begin{tabular}[t]{@{}c@{}}0.351\\{\scriptsize [0.347, 0.354]}\end{tabular} & \begin{tabular}[t]{@{}c@{}}0.279\\{\scriptsize [0.276, 0.283]}\end{tabular} & 0.388 & 2.18 & \begin{tabular}[t]{@{}c@{}}$-$0.189\\{\scriptsize [$-$0.193, $-$0.185]}\end{tabular}\\[4pt]
\midrule
\rowcolor{tablegroup}\multicolumn{7}{@{}l}{\bfseries Ours: Qure-VL, final checkpoint}\\[2pt]
Classification $\to$ FIR & 31,000 & \textbf{\begin{tabular}[t]{@{}c@{}}0.539\\{\scriptsize [0.536, 0.543]}\end{tabular}} & \textbf{\begin{tabular}[t]{@{}c@{}}0.439\\{\scriptsize [0.435, 0.443]}\end{tabular}} & \textbf{0.572} & 2.28 & Reference\\[4pt]
Ontology report & 30,220 & \begin{tabular}[t]{@{}c@{}}0.524\\{\scriptsize [0.521, 0.528]}\end{tabular} & \begin{tabular}[t]{@{}c@{}}0.428\\{\scriptsize [0.424, 0.432]}\end{tabular} & 0.552 & 2.33 & \begin{tabular}[t]{@{}c@{}}$-$0.014\\{\scriptsize [$-$0.017, $-$0.012]}\end{tabular}\\[4pt]
Direct FIR + recovery & 30,835 & \begin{tabular}[t]{@{}c@{}}0.517\\{\scriptsize [0.514, 0.521]}\end{tabular} & \begin{tabular}[t]{@{}c@{}}0.425\\{\scriptsize [0.421, 0.428]}\end{tabular} & 0.563 & 2.03 & \begin{tabular}[t]{@{}c@{}}$-$0.023\\{\scriptsize [$-$0.025, $-$0.020]}\end{tabular}\\[4pt]
\bottomrule\end{tabularx}
\par\vspace{5pt}
\begin{minipage}{\textwidth}\footnotesize\raggedright
Every system is scored against the same radiologist reports with one report normaliser and the same CheXbert labeller. $\Delta$ is the paired micro-F1 difference from our classification $\to$ FIR path on the films both systems reported. $N$ is the number of films with a scored report. Top-5 is micro-F1 over cardiomegaly, edema, consolidation, atelectasis, and pleural effusion. Positive labels/film is the mean number of CheXbert labels asserted per report (present or uncertain); the reference reports assert 2.02. Bold marks the best value in each score column. Brackets are film-level bootstrap 95\% CIs.
\end{minipage}

\end{table}

\subsection{Comparison with closed-source models}
\label{sec:res-closed}

Table~\ref{tab:closedsource} compares the same three paths with four general-purpose closed-source
models, each given one radiograph and a fixed reporting instruction. GPT-6 Astra is the strongest of
these (micro-F1 0.529 [0.526, 0.532]); Gemini~3.1 Pro and Claude Opus~5.5 tie at 0.411, and DeepSeek
v4.1 Flash is lowest (0.329). Classification$\to$FIR exceeds GPT-6 Astra by $+0.011$ [$+0.007$,
$+0.014$] in micro-F1 and by $+0.012$ [$+0.007$, $+0.016$] in macro-F1 on all 31,000 films, and has
the highest top-5 micro-F1 (0.572 against 0.563). The ontology report is statistically
indistinguishable from GPT-6 Astra ($-0.003$ [$-0.006$, $+0.001$]), and direct FIR is slightly below
it ($-0.012$ [$-0.016$, $-0.009$]). Unlike the open models, the closed-source models over-assert:
they name 2.30--2.72 positive labels per report against 2.02 in the references, and Claude Opus~5.5,
which asserts the most, reaches the same micro-F1 as Gemini~3.1 Pro.

Per-label F1 (Appendix Table~\ref{tab:closed-per-label}) locates the differences.
Classification$\to$FIR leads every closed-source model on pneumothorax (0.695 versus at most 0.559),
fracture (0.458 versus 0.382), atelectasis (0.614 versus 0.577) and lung lesion (0.358 versus 0.334),
but trails GPT-6 Astra on lung opacity (0.555 versus 0.602) and edema (0.329 versus 0.408). Enlarged
cardiomediastinum is weak for every system and weakest for ours (0.074; Gemini highest at 0.214). The
closed-source models receive the cohort zero-shot, whereas our training corpus includes other films
from the same collection; excluding the 257 films that share a study with a training image changes
micro-F1 by at most 0.001 for any of our paths and for GPT-6 Astra (Section~\ref{sec:cohorts}).

\begin{table}[tbp]\centering\footnotesize\setlength{\tabcolsep}{3pt}
\caption{\textbf{Comparison with closed-source models on the 31,000-film test cohort.}}
\label{tab:closedsource}
\begin{tabularx}{\textwidth}{@{}Xrccccc@{}}\toprule\rowcolor{tablehead}
\textbf{System} & $N$ & \shortstack{\textbf{CheXbert}\\\textbf{micro-F1}} & \shortstack{\textbf{CheXbert}\\\textbf{macro-F1}}
& \shortstack{\textbf{Top-5}\\\textbf{micro-F1}} & \shortstack{\textbf{Positive}\\\textbf{labels/film}} & \shortstack{\textbf{$\Delta$ micro-F1}\\\textbf{vs GPT-6 Astra}}\\\midrule
\rowcolor{tablegroup}\multicolumn{7}{@{}l}{\bfseries Closed-source models}\\[2pt]
GPT-6 Astra & 31,000 & \begin{tabular}[t]{@{}c@{}}0.529\\{\scriptsize [0.526, 0.532]}\end{tabular} & \begin{tabular}[t]{@{}c@{}}0.427\\{\scriptsize [0.423, 0.431]}\end{tabular} & 0.563 & 2.31 & Reference\\[4pt]
Gemini 3.1 Pro & 31,000 & \begin{tabular}[t]{@{}c@{}}0.411\\{\scriptsize [0.407, 0.414]}\end{tabular} & \begin{tabular}[t]{@{}c@{}}0.302\\{\scriptsize [0.298, 0.305]}\end{tabular} & 0.442 & 2.34 & \begin{tabular}[t]{@{}c@{}}$-$0.118\\{\scriptsize [$-$0.122, $-$0.114]}\end{tabular}\\[4pt]
Claude Opus 5.5 & 31,000 & \begin{tabular}[t]{@{}c@{}}0.411\\{\scriptsize [0.407, 0.414]}\end{tabular} & \begin{tabular}[t]{@{}c@{}}0.285\\{\scriptsize [0.281, 0.288]}\end{tabular} & 0.409 & 2.72 & \begin{tabular}[t]{@{}c@{}}$-$0.118\\{\scriptsize [$-$0.121, $-$0.115]}\end{tabular}\\[4pt]
DeepSeek v4.1 Flash & 30,998 & \begin{tabular}[t]{@{}c@{}}0.329\\{\scriptsize [0.326, 0.333]}\end{tabular} & \begin{tabular}[t]{@{}c@{}}0.214\\{\scriptsize [0.211, 0.217]}\end{tabular} & 0.300 & 2.30 & \begin{tabular}[t]{@{}c@{}}$-$0.200\\{\scriptsize [$-$0.204, $-$0.196]}\end{tabular}\\[4pt]
\midrule
\rowcolor{tablegroup}\multicolumn{7}{@{}l}{\bfseries Ours: Qure-VL, final checkpoint}\\[2pt]
Classification $\to$ FIR & 31,000 & \textbf{\begin{tabular}[t]{@{}c@{}}0.539\\{\scriptsize [0.536, 0.543]}\end{tabular}} & \textbf{\begin{tabular}[t]{@{}c@{}}0.439\\{\scriptsize [0.435, 0.443]}\end{tabular}} & \textbf{0.572} & 2.28 & \begin{tabular}[t]{@{}c@{}}+0.011\\{\scriptsize [+0.007, +0.014]}\end{tabular}\\[4pt]
Ontology report & 30,220 & \begin{tabular}[t]{@{}c@{}}0.524\\{\scriptsize [0.521, 0.528]}\end{tabular} & \begin{tabular}[t]{@{}c@{}}0.428\\{\scriptsize [0.424, 0.432]}\end{tabular} & 0.552 & 2.33 & \begin{tabular}[t]{@{}c@{}}$-$0.003\\{\scriptsize [$-$0.006, +0.001]}\end{tabular}\\[4pt]
Direct FIR + recovery & 30,835 & \begin{tabular}[t]{@{}c@{}}0.517\\{\scriptsize [0.514, 0.521]}\end{tabular} & \begin{tabular}[t]{@{}c@{}}0.425\\{\scriptsize [0.421, 0.428]}\end{tabular} & 0.563 & 2.03 & \begin{tabular}[t]{@{}c@{}}$-$0.012\\{\scriptsize [$-$0.016, $-$0.009]}\end{tabular}\\[4pt]
\bottomrule\end{tabularx}
\par\vspace{5pt}
\begin{minipage}{\textwidth}\footnotesize\raggedright
Scoring is identical to Table~\ref{tab:opensource}. $\Delta$ is the paired micro-F1 difference from GPT-6 Astra, the strongest closed-source model, on the films both systems reported. $N$ is the number of films with a scored report. Top-5 is micro-F1 over cardiomegaly, edema, consolidation, atelectasis, and pleural effusion. Positive labels/film is the mean number of CheXbert labels asserted per report (present or uncertain); the reference reports assert 2.02. Bold marks the best value in each score column. Brackets are film-level bootstrap 95\% CIs.
\end{minipage}

\end{table}

\subsection{Analysis of Qure-VL}
\label{sec:res-ours}

We next analyse the model itself: the operating point of its decoder, the discrimination and
calibration of its head, the effect of structured intermediate supervision on its report paths, the
decision-context ablation, the ranking information in decoder and head scores, and its reliability
and cost.

\subsubsection{Accessing the decoder operating point}
\label{sec:res-operating}

The central training result is the change in the decoder's presence decisions between Stage~2 and
Stage~3. We read greedy presence decisions from the full-ontology classification JSON of the
Stage-2 model and of the intermediate Stage-3 checkpoint taken after the composition continuation,
the first continuation to apply the 6:1 presence-token weight, and macro-average them over the 45
ontology keys defined in Section~\ref{sec:cohorts}. The Stage-2 generator operated at sensitivity
0.233 [0.229, 0.236] and specificity 0.987 [0.987, 0.988] ($J=0.220$ [0.216, 0.223]). After the 6:1
positive-token weighting and the composition continuation, sensitivity rose to 0.533 [0.528,
0.538], specificity became 0.914 [0.913, 0.915], and $J$ reached 0.447 [0.442, 0.451]; balanced
accuracy increased from 0.610 to 0.723 (Table~\ref{tab:principal}). The paired changes were
$+0.300$ [0.296, 0.305] in sensitivity, $-0.074$ [$-0.074$, $-0.073$] in specificity and $+0.227$
[0.222, 0.231] in $J$, a relative gain of 103\%. Restricting the analysis to the 37 keys with
at least 2,000 positives among the same pool films gives the same picture ($J$ 0.231 $\to$
0.464). Fewer false negatives at the cost of some specificity is the direction predicted by the
downward shift of the greedy positive-token boundary in Eq.~\eqref{eq:weight}. Because the
continuation also introduces composition data, this is a curriculum-level ablation rather than
proof that token weighting alone caused the entire change.

Large shifts occurred for findings that Stage~2 almost never called positive. $J$ increased from
0.127 to 0.510 for pulmonary vascular congestion (sensitivity 0.134 $\to$ 0.592; 1,763 positives),
from 0.206 to 0.548 for pulmonary edema, from 0.134 to 0.428 for nodules, and from 0.189 to 0.645
for healed rib fracture. The weighting intervention therefore corrected a systematic reluctance to
emit \texttt{true}, rather than simply improving already balanced classes. Overlapping entries
remained well below the head. For perihilar opacities the decoder reached $J=0.179$, whereas the
head of the same checkpoint reaches 0.595 (AUROC 0.875); for the interstitial lung disease pattern
the values are 0.333 and 0.490 (AUROC 0.825). The head values use a retrospectively selected
Youden threshold, which favours the head. Three entries that overlap broader findings, reticular
opacities, pulmonary venous hypertension and vascular redistribution, remained almost never
positive ($J\le0.037$ after Stage~3). A global token weight can move the common decision boundary,
but it cannot prevent synonymous or nested ontology entries from dividing token probability;
per-finding weights or ontology consolidation are the natural extensions.

\subsubsection{Explicit decision interface, per-finding AUROC, and calibration}
\label{sec:res-interface}

The head achieved macro sensitivity 0.826 and specificity 0.803 across 32 findings, giving
$J=0.629$ [0.626, 0.633] and balanced accuracy 0.815 (Table~\ref{tab:principal}). In practical
terms, the fixed thresholds of Eq.~\eqref{eq:youden} recover roughly four-fifths of positive
references while calling about one-fifth of negative films positive. Macro AUROC 0.887 [0.885,
0.888] further shows that the scores preserve useful ranking across thresholds. This is the benefit
of the explicit interface: its sensitivity--specificity trade-off can be selected directly, whereas
the decoder's decision is embedded in generation. Averaging head and decoder-presence scores for
seven findings, as the routed verdict does, reduced aggregate $J$ to 0.621 [0.618, 0.625]
(sensitivity 0.816, specificity 0.805), indicating that two correlated estimates do not
automatically yield a better boundary. Of the 1,000 threshold-fitting films, 250 belong to the
cohort; on the remaining 30,750 films, AUROC and both $J$ values are unchanged to three decimals,
so overlap between fitting and test films does not explain the operating point.

Table~\ref{tab:head-auc} gives the per-finding results. AUROC ranges from 0.761 for aortic
tortuosity to 0.993 for the endotracheal tube. Support devices are recognised almost perfectly
(AUROC 0.969--0.993 and $J$ 0.807--0.973 for the endotracheal tube, PICC line, pacemaker, chest tube,
and central venous catheter), as are pneumothorax (0.981; $J=0.871$) and pleural effusion (0.959;
$J=0.775$). The lowest values belong to diffuse or nonspecific findings---aortic tortuosity,
degenerative changes, opacity, artifacts, and bronchitis (AUROC 0.761--0.789, $J$ 0.394--0.434)---whose
report descriptions are themselves variable. Discrimination does not fall with rarity: the ten least
frequent findings (431--1,031 positives) average AUROC 0.906 and $J=0.683$, against 0.857 and 0.555
for the ten most frequent (2,187--10,431 positives); without the four devices among the rare ten,
the remaining six average 0.856 and 0.550, level with the frequent findings.

\begin{table}[tbp]\centering\small\setlength{\tabcolsep}{5pt}
\caption{\textbf{Per-finding discrimination and operating point of the decision head.}}
\label{tab:head-auc}
\begin{tabularx}{\textwidth}{@{}>{\raggedright\arraybackslash}p{0.35\textwidth}*{5}{>{\raggedleft\arraybackslash}X}@{}}\toprule\rowcolor{tablehead} \textbf{Finding} & \textbf{$n^+$} & \textbf{AUROC} & \textbf{Sens.} & \textbf{Spec.} & \textbf{$J$} \\\midrule
Opacity & 10,431 & 0.779 & 0.716 & 0.718 & 0.434\\
Atelectasis & 8,212 & 0.857 & 0.719 & 0.833 & 0.553\\
Calcification & 7,140 & 0.855 & 0.854 & 0.685 & 0.539\\
Pleural effusion & 6,119 & 0.959 & 0.864 & 0.911 & 0.775\\
Cardiomegaly & 4,731 & 0.916 & 0.793 & 0.866 & 0.659\\
Fibrosis & 3,998 & 0.850 & 0.835 & 0.708 & 0.543\\
Pneumonia & 3,936 & 0.833 & 0.803 & 0.695 & 0.498\\
Artifacts & 2,534 & 0.789 & 0.768 & 0.658 & 0.426\\
Pleural thickening & 2,238 & 0.879 & 0.838 & 0.759 & 0.597\\
Consolidation & 2,187 & 0.848 & 0.735 & 0.790 & 0.525\\
Nodules & 2,153 & 0.841 & 0.866 & 0.613 & 0.479\\
Degenerative changes & 1,977 & 0.771 & 0.790 & 0.624 & 0.414\\
COPD & 1,931 & 0.874 & 0.707 & 0.864 & 0.571\\
Hyperinflation & 1,899 & 0.867 & 0.828 & 0.746 & 0.574\\
Pulm.\ vascular congestion & 1,763 & 0.897 & 0.808 & 0.832 & 0.640\\
Granuloma & 1,687 & 0.930 & 0.838 & 0.873 & 0.711\\
Scoliosis & 1,643 & 0.930 & 0.870 & 0.842 & 0.712\\
Pulmonary edema & 1,628 & 0.924 & 0.771 & 0.894 & 0.666\\
Pneumothorax & 1,602 & 0.981 & 0.913 & 0.958 & 0.871\\
Perihilar opacities & 1,516 & 0.881 & 0.841 & 0.776 & 0.617\\
Endotracheal tube & 1,455 & 0.993 & 0.995 & 0.978 & 0.973\\
ILD & 1,113 & 0.871 & 0.884 & 0.644 & 0.528\\
Healed rib fracture & 1,031 & 0.927 & 0.812 & 0.911 & 0.723\\
PICC line & 1,025 & 0.989 & 0.920 & 0.977 & 0.897\\
Osteopenia & 992 & 0.861 & 0.792 & 0.747 & 0.539\\
Aortic tortuosity & 919 & 0.761 & 0.787 & 0.607 & 0.394\\
Bronchitis & 840 & 0.789 & 0.806 & 0.611 & 0.417\\
Chest tube & 837 & 0.978 & 0.933 & 0.956 & 0.889\\
Emphysema & 818 & 0.906 & 0.725 & 0.893 & 0.618\\
Pacemaker & 678 & 0.985 & 0.976 & 0.965 & 0.941\\
Low lung volumes & 618 & 0.893 & 0.783 & 0.824 & 0.607\\
Central venous catheter & 431 & 0.969 & 0.861 & 0.946 & 0.807\\
\bottomrule\end{tabularx}
\par\vspace{5pt}
\begin{minipage}{\textwidth}\footnotesize\raggedright
Final model, 31,000-film test cohort,
32 findings with at least 431 positive references, ordered by positive count. AUROC is computed from the raw head score;
sensitivity, specificity, and Youden's $J$ use the fixed head-only threshold of each finding. $n^+$ is the number of positive
references. Macro means over the 32 findings: AUROC 0.887 [0.885, 0.888],
sensitivity 0.826, specificity 0.803, $J$ 0.629.
\end{minipage}

\end{table}

Raw head scores ranked films well but were poor estimates of absolute probability. On the 22
calibration findings, macro ECE (Eq.~\eqref{eq:ece}) was 0.494 and the Brier score 0.307.
Cross-fitted Platt scaling reduced ECE to 0.010; isotonic regression reduced it to 0.003, and both
maps reduced the Brier score to 0.052. Recalibration changes the numerical meaning of a score, not
the underlying visual representation or the preferred sensitivity--specificity trade-off. The
result therefore separates three often conflated properties: discrimination (AUROC), a chosen
decision rule ($J$ at a threshold), and probability calibration \citep{guo}. Because the cohort is
enriched for rare findings, these ECE and Brier values describe this case mix rather than a
clinical population.

Single-pass localisation achieved micro/macro IoU 0.587/0.621, matched-box Dice 0.704, and F1
0.297 at IoU$\,\ge0.5$ (precision 0.471, recall 0.217). Querying all head-positive findings at the
most permissive tested threshold offset raised recall to 0.484 but reduced precision to 0.108 and
F1 to 0.177; matched-box IoU also fell to 0.564. Composition therefore changed the
precision--recall trade-off rather than uniformly improving localisation.

\subsubsection{Report paths and structured intermediate supervision}
\label{sec:res-structure}

\begin{figure}[tbp]\centering
\includegraphics[width=0.84\textwidth]{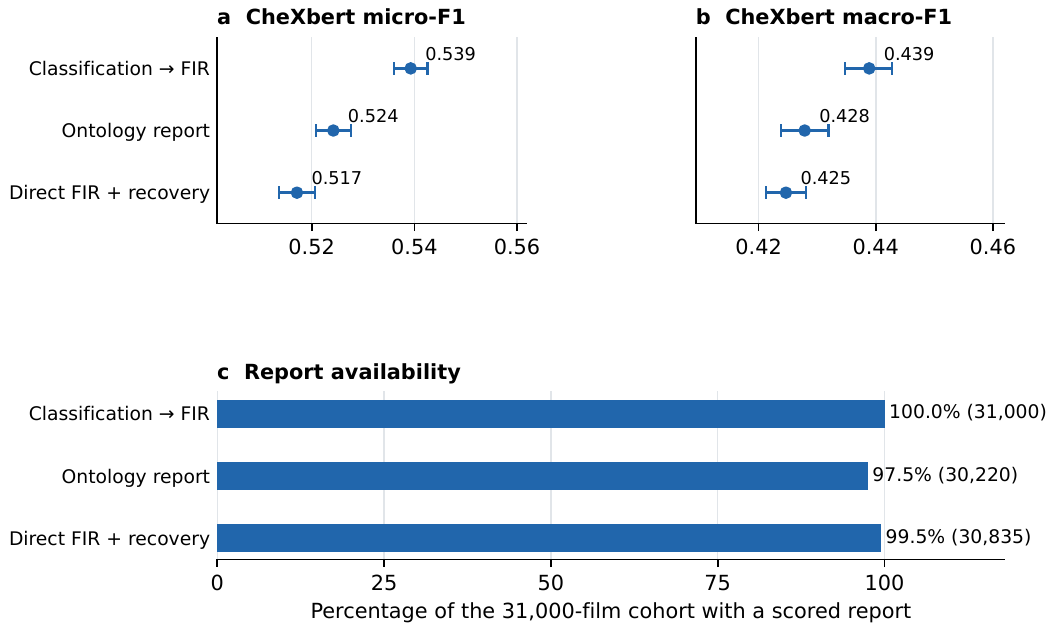}
\caption{\textbf{Report quality and successful-output coverage.} (a) CheXbert micro-F1 and
(b) CheXbert macro-F1 for the three principal reporting paths of the final model, with
film-bootstrap 95\% confidence intervals. The axes differ between panels. (c) Films with a scored report as a percentage of all 31,000 films in the cohort, with
counts in parentheses; direct FIR includes a second decoding attempt for initial failures.
Conditional scores and successful-output coverage therefore describe different system properties.}
\label{fig:report-quality}
\end{figure}

Asking the decoder to emit classification JSON before concise prose (Eq.~\eqref{eq:clsfir})
produced the highest CheXbert micro-F1 of our paths, 0.539 [0.536, 0.543], against 0.524 for the
ontology report and 0.517 for direct FIR (Tables~\ref{tab:opensource} and~\ref{tab:closedsource}). On shared films, the ontology
report was 0.014 [0.012, 0.017] below classification$\to$FIR (30,220 films) and direct FIR 0.023
[0.020, 0.025] below it (30,835 films). The intermediate JSON therefore helps the CheXbert
endpoint by externalising finding decisions before surface realisation. The same ordering holds
for macro-F1 (0.439, 0.428, and 0.425; Figure~\ref{fig:report-quality}). Qure-VL generates reports across more than 100 tags. CheXbert measures agreement within its
defined label space, while complementary head and decoder discrimination analyses evaluate the
finding sets specified in Section~\ref{sec:res-scores}. These measurements assess different
aspects of the model and do not by themselves validate every report finding and attribute.

The report scores in Tables~\ref{tab:opensource} and~\ref{tab:closedsource} are conditional on the decoder returning an
extractable report. Classification$\to$FIR returned one for all 31,000 films and the ontology path
for 30,220 (97.5\%); direct FIR reaches 30,835 (99.5\%) only because films without an extractable
first-attempt report are decoded again with a constrained report-opening prefix. Excluding failed
generations would make a path appear better simply by removing its hardest cases;
Figure~\ref{fig:report-quality} therefore reports conditional content quality together with
full-cohort output coverage.

\subsubsection{Ablation: head context versus an explicit classification turn}
\label{sec:res-context}

The paired ablation on the 2,363 composition-study films of the cohort separates two interventions
(Table~\ref{tab:context}): routed predictions from the head and an explicit classification turn
generated by the decoder. For direct FIR, the context-enabled protocol improved CheXbert micro-F1
by 0.130 [0.116, 0.146] over 2,318 shared films, but the two arms also differ in decoding prefix
(forced JSON without context, recovery with context), and the forced-JSON variants that receive head context score
0.104--0.115 below routed classification$\to$FIR in the composition study, so the difference cannot be
attributed to head context. Once the decoder emitted classification JSON before FIR, removing head
context changed CheXbert micro-F1 from 0.538 to 0.539 (paired difference
$+0.001$ [$-0.009$, $+0.011$]); on all 10,000 composition-study images, the same comparison
favoured removing the context by 0.009 [0.004, 0.014], which this subset neither confirms nor
excludes. The corresponding ontology difference was also small ($-0.005$ [$-0.017$, $+0.006$] for
removing context, 2,270 films). With head context and recovery, direct FIR remained 0.022 [0.012,
0.032] below routed classification$\to$FIR. This advantage does not come from prepending head
predictions; it accompanies the explicit decision turn, but direct FIR also differs in its recovery
prefix. The head is valuable as a
thresholdable interface, but its serialised output is not universally useful context.

\begin{table}[tbp]\centering\small\setlength{\tabcolsep}{4pt}
\caption{\textbf{Decision-context ablation on 2,363 paired test films.}}
\label{tab:context}\label{tab:ablation-main}
\begin{tabularx}{\textwidth}{@{}Xrc@{}}\toprule\rowcolor{tablehead} \textbf{Configuration} & \textbf{$n$} & \textbf{CheXbert micro-F1} \\\midrule
FIR, head context & 2,363 & 0.516\\
FIR, no context (forced JSON prefix) & 2,318 & 0.386\\
Classification $\to$ FIR, head context & 2,363 & 0.538\\
Classification $\to$ FIR, no context & 2,363 & \textbf{0.539}\\
Ontology, head context & 2,311 & 0.516\\
Ontology, no context & 2,322 & 0.513\\
\midrule
FIR: context $-$ no context & 2,318 & +0.130 [+0.116, +0.146]\\
Classification $\to$ FIR: context $-$ no context & 2,363 & $-$0.001 [$-$0.011, +0.009]\\
Ontology: context $-$ no context & 2,270 & +0.005 [$-$0.006, +0.017]\\
\bottomrule\end{tabularx}
\par\vspace{5pt}
\begin{minipage}{\textwidth}\footnotesize\raggedright
The films are those of the 10,000-image
composition study that belong to the 31,000-film cohort. $n$ is the number of extractable reports (upper panel) or shared
films (lower panel). The lower panel gives paired CheXbert micro-F1 differences with film-bootstrap 95\% CIs. The direct-FIR
pair also differs in decoding prefix (forced JSON without context; recovery with context) and does not isolate the context.
\end{minipage}

\end{table}

\begin{figure}[tbp]\centering
\includegraphics[width=0.92\textwidth]{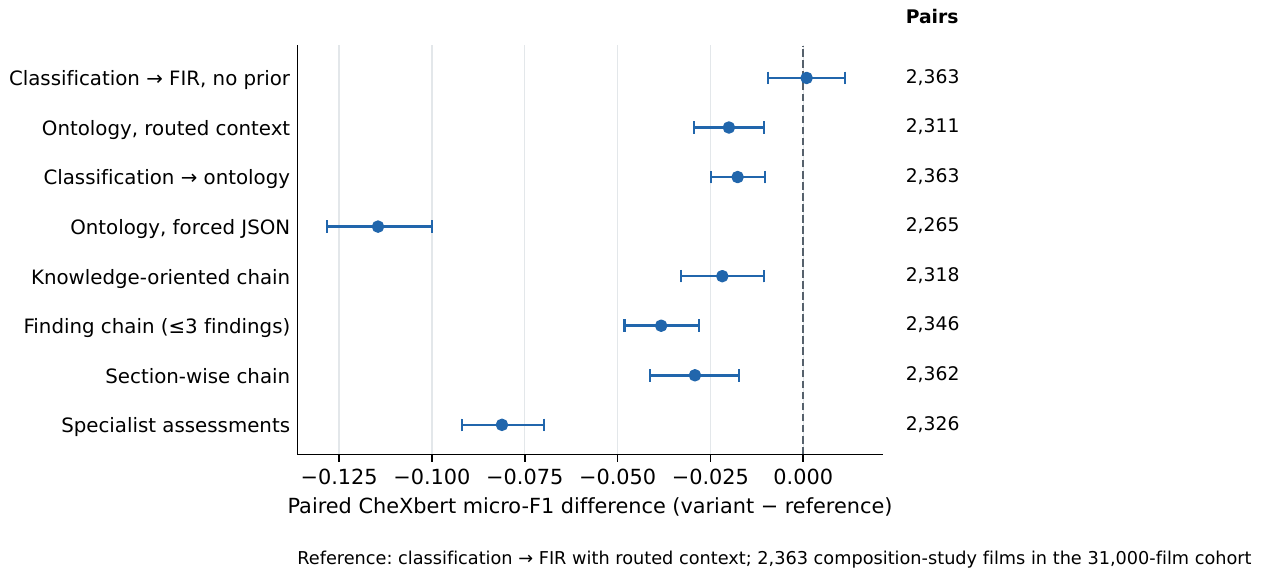}
\caption{\textbf{Paired effects of reporting and composition variants.} Each point is a paired
CheXbert micro-F1 difference (variant $-$ reference) relative to classification$\to$FIR with routed
context, on the films scored by both arms among the 2,363 composition-study films in the
31,000-film cohort. Rows: classification$\to$FIR without the prior; ontology reporting with routed
context; classification$\to$ontology; ontology reporting with forced JSON; the knowledge-oriented,
finding ($\le3$ findings) and section-wise chains; and specialist assessments. Horizontal bars are
unadjusted film-bootstrap 95\% intervals; the right column gives paired counts. Positive values
favour the variant. The forced-JSON arm changes the initial generation prefix, and tool-chain
responses are generated by the same model rather than supplied by an external verifier. These
comparisons are selected from an exploratory 29-configuration analysis
(Appendix~\ref{app:detailed}).}
\label{fig:composition-paired}
\end{figure}

The broader composition study reinforces this path dependence (Figure~\ref{fig:composition-paired}).
Within ontology reporting, replacing the routed verdict with head-only context changed CheXbert
micro-F1 by $+0.000$ [$-0.007$, $+0.007$] (2,275 pairs). Classification$\to$ontology produced
reports for all 2,363 films, against 2,311 for direct ontology reporting, and on shared films its
paired difference from direct ontology was $+0.003$ [$-0.007$, $+0.012$]: the completed
classification turn made an extractable report more likely without detectably changing its
content. With head-only context, classification$\to$FIR likewise returned 2,359 reports and
free-running FIR 1,928 (81.6\%). This differs from the forced-JSON condition.
Classification$\to$ontology supplies a complete first-turn decision record that the subsequent
report can use, whereas forced JSON constrains the beginning of the ontology-report turn to
tool-like syntax without supplying a completed prior decision. The former stabilises the
conversation; the latter reduced CheXbert micro-F1 by 0.096 [0.082, 0.111] relative to routed
ontology reporting (2,213 pairs), and the three forced-JSON FIR variants were 0.110--0.115 below
routed classification$\to$FIR.

No tool-formatted chain exceeded routed classification$\to$FIR. The knowledge-oriented chain
($-0.022$ [$-0.033$, $-0.011$]) and the two 87-tool variants ($-0.021$ [$-0.033$, $-0.008$] with
head context, on 1,893 films, and $-0.022$ [$-0.034$, $-0.010$] without) came closest, followed by
the section-wise ($-0.029$ [$-0.041$, $-0.017$]), graph-first ($-0.034$ [$-0.046$, $-0.022$]) and
three-finding chains ($-0.038$ [$-0.048$, $-0.028$]); specialist assessments were 0.081 [0.070,
0.092] below. Extending the finding chain to every
head-positive finding left CheXbert micro-F1 unchanged (0.500) while generation cost rose from 2.38
to 3.28 seconds per film per GPU. Because all intermediate responses were generated by the same
model, these are effects of inference format, not evidence that external retrieval or independent
verification improved the report (Tables~\ref{tab:composition} and~\ref{tab:toolchains}).

\subsubsection{Head scores versus decoder token scores}
\label{sec:res-scores}

\begin{figure}[tb]\centering
\includegraphics[width=0.7\textwidth]{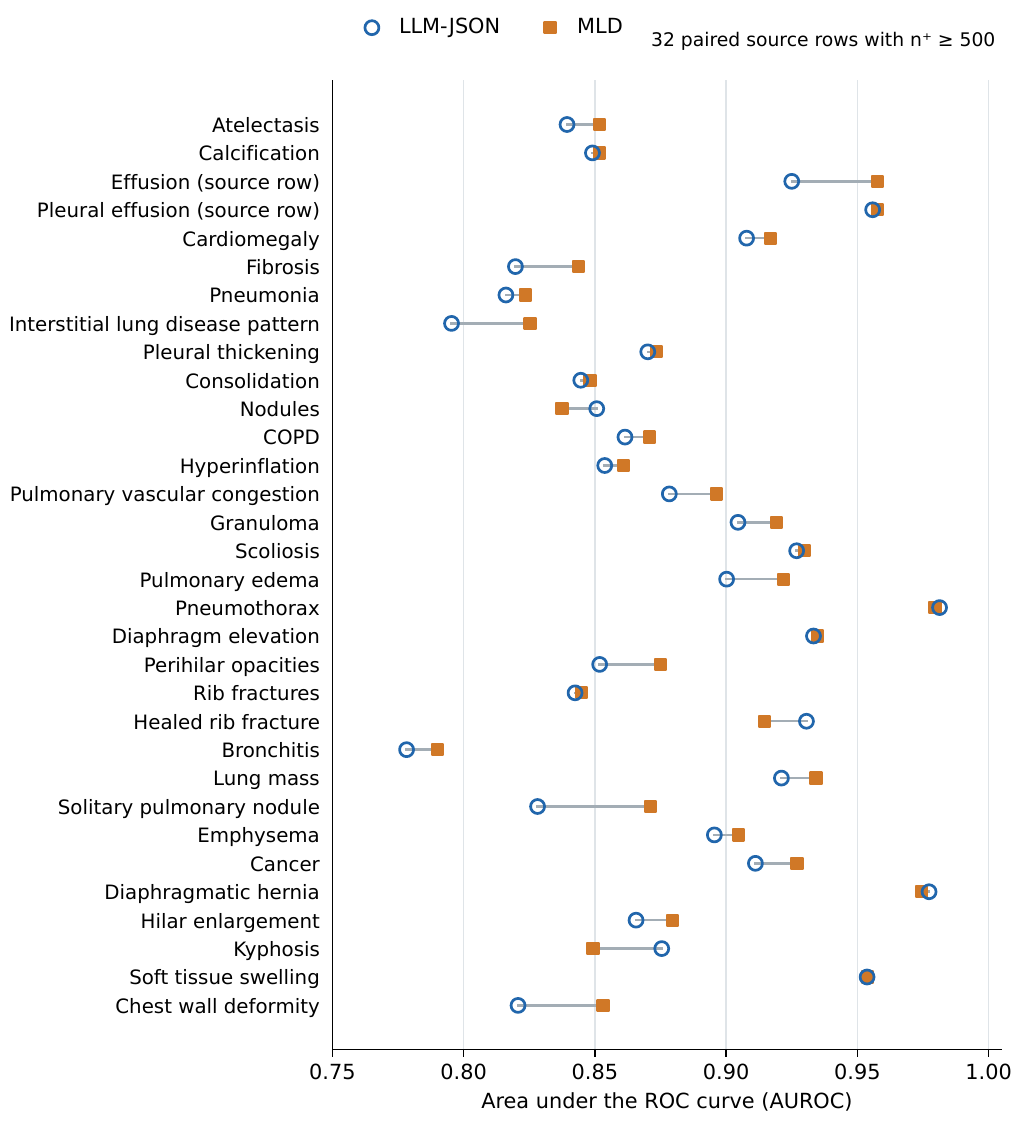}
\caption{\textbf{LLM-JSON and MLD discrimination by source label.} Connected markers compare AUROCs
at the intermediate Stage-3 checkpoint for the 32 paired source rows with at least 500 positive
references in the 31,000-film cohort, ordered by positive support. Circles denote LLM-JSON and
squares MLD; higher is better, and the horizontal axis starts at 0.75. Point estimates are shown
without confidence intervals. The two effusion rows are separate decoder keys scored against the
same reference label and should not be read as independent clinical concepts. All 49 paired rows
are listed in Appendix~\ref{app:auc}.}
\label{fig:auc}
\end{figure}

A comparison of classification-JSON token scores and MLD scores provides a complementary view of
ranking (Table~\ref{tab:auc-main} and Figure~\ref{fig:auc}). At the intermediate Stage-3 checkpoint of
Section~\ref{sec:res-operating}, LLM-JSON is scored for 89 source rows, 49 of which have a head
counterpart. Over these 49 paired rows, macro AUROC was 0.881 for LLM-JSON and 0.893 for MLD; MLD
was higher on 40 rows before rounding (at three decimals, 38 higher, eight lower and three tied).
MLD leads most for lordosis abnormalities (by 0.077), pulmonary venous hypertension (0.075) and
solitary pulmonary nodule (0.043), and LLM-JSON for pericardial effusion (0.029), kyphosis (0.026)
and mediastinal mass (0.023); four of these six rows have fewer than 250 positives. The separate
effusion and pleural effusion rows share their 6,146 positives and MLD AUROC (0.958) but differ in
LLM-JSON AUROC (0.925 and 0.956), so the decoder's ranking depends on which near-synonymous key is
read, the same division across related entries seen in Section~\ref{sec:res-operating}. These are
point estimates without confidence intervals (Appendix~\ref{app:auc}, Table~\ref{tab:auc-full}). The
32-finding head summary of Section~\ref{sec:res-interface} (AUROC 0.887) uses the final model and a
different finding set.

The comparison also shows that the decoder's limitation lies more in its operating point than in its
ranking. For nodules and healed rib fracture, LLM-JSON ranks at least as well as MLD (AUROC 0.851
versus 0.837, and 0.931 versus 0.915), yet the greedy decisions of the same checkpoint reach $J$ of
0.428 and 0.645, against 0.536 and 0.700 for the head at its Youden threshold. The ranking
information is present in the token distribution; greedy decoding at a fixed boundary does not
expose it as a selectable operating point.

\begin{table}[tbp]\centering\small\setlength{\tabcolsep}{6pt}
\caption{\textbf{Decoder (LLM-JSON) and head (MLD) AUROCs for the most frequent source rows.}}
\label{tab:auc-main}
\begin{tabularx}{\textwidth}{@{}Xrrr@{}}\toprule\rowcolor{tablehead} \textbf{Source finding} & \textbf{$n^+$} & \textbf{LLM-JSON AUROC} & \textbf{MLD AUROC} \\\midrule
Atelectasis & 8,212 & 0.839 & \textbf{0.852}\\
Calcification & 7,140 & 0.849 & \textbf{0.852}\\
Effusion & 6,146 & 0.925 & \textbf{0.958}\\
Pleural effusion & 6,146 & 0.956 & \textbf{0.958}\\
Cardiomegaly & 4,731 & 0.908 & \textbf{0.917}\\
Fibrosis & 3,998 & 0.820 & \textbf{0.844}\\
Pneumonia & 3,936 & 0.816 & \textbf{0.824}\\
Interstitial lung disease pattern & 2,986 & 0.795 & \textbf{0.825}\\
Pleural thickening & 2,238 & 0.870 & \textbf{0.874}\\
Consolidation & 2,187 & 0.845 & \textbf{0.848}\\
Nodules & 2,153 & \textbf{0.851} & 0.837\\
COPD & 1,931 & 0.861 & \textbf{0.871}\\
\midrule
\multicolumn{2}{@{}l}{Macro mean, all 49 paired source rows} & 0.881 & \textbf{0.893}\\
\bottomrule\end{tabularx}
\par\vspace{5pt}
\begin{minipage}{\textwidth}\footnotesize\raggedright
The twelve paired source rows
with the largest positive counts on the 31,000-film cohort, shown without selection by performance, at the intermediate
Stage-3 checkpoint. $n^+$ is the positive-reference count. AUROCs use all 31,000 films; a film for which the decoder did not
emit the row (at most 5\% of films) receives the minimum presence probability. Bold marks the higher AUROC per row,
including ties. All 49 paired rows are listed in Appendix~\ref{app:auc}.
\end{minipage}

\end{table}

A separate comparison asks whether combining estimators yields a better decision boundary. An
independently trained second encoder, an InternVL-based \citep{internvl} classification head,
reached macro AUROC 0.861 and $J=0.586$ on the 22 calibration findings, against 0.886 and 0.632 for
the head of the final model, with $J$ taken at each finding's Youden-optimal threshold on the
cohort. Averaging the two scores gave AUROC 0.883 and $J=0.628$, and the mean per-finding
correlation between the two heads' scores was 0.870. The ensemble therefore did not improve on the
head: the two estimators carry largely overlapping information, and the simplest direct head
remains the most useful controllable interface.

\subsubsection{Reliability and efficiency}
\label{sec:res-reliability}

Figure~\ref{fig:report-quality}c reports output coverage: classification$\to$FIR, ontology
reporting, and direct FIR after the recovery procedure returned reports for 100.0\%, 97.5\%, and
99.5\% of the 31,000 films. On one H200-class GPU, amortised batch costs were 0.12 seconds per image
for head scoring, 0.31 for direct FIR, 0.58 for classification$\to$FIR, and 0.55 for ontology
reporting; computing the decoder-presence scores used by the routed verdict adds about 0.86 seconds.
These measurements show that explicit classification roughly doubles generation cost relative to
direct FIR, but they are throughput estimates rather than single-image latency and omit part of the
cost of repeated decoding.

\section{Discussion}
\label{sec:discussion}

The results show that an autoregressive VLM contains at least two distinct decision problems.
The first is visual discrimination: can the model rank images by the evidence for each finding?
The second is generation control: under a particular prompt and token history, will the decoder
emit a positive assertion? The decision head addresses the first problem by exposing a fixed,
thresholdable score vector; token weighting addresses the second by changing the relative loss
of positive and negative presence tokens. Their different outcomes support this separation. On
the 31,000-film cohort the head attains macro AUROC 0.887 and $J=0.629$ over 32 findings, whereas
weighting principally increases decoder sensitivity, from 0.233 to 0.533, and moves $J$ from
0.220 to 0.447 over 45 ontology keys (Table~\ref{tab:principal}). Judged by ranking alone, the head
also exceeds the decoder's own JSON presence probability on 40 of 49 paired source rows at an
intermediate Stage-3 checkpoint (Figure~\ref{fig:auc}; Appendix~\ref{app:auc}). Calibration then
acts on a third property---whether a numerical score is interpretable as a probability---without
choosing the operating point itself: cross-fitted recalibration lowers macro ECE from 0.494 to at most 0.010.

The Stage~2--Stage~3 change is technically important because it provides evidence that a VLM's
implicit operating point can be accessed through its training objective. The observed change has
the direction predicted by the binary log-odds analysis (Eq.~\eqref{eq:weight}): positive
weighting reduces false negatives at the cost of some specificity. Its largest effects occur where
Stage~2 almost never predicts a positive finding; for pulmonary vascular congestion, decoder
sensitivity rises from 0.134 to 0.592. The gain is incomplete for overlapping ontology entries,
however: for perihilar opacities the decoder's $J$ remains 0.179, against 0.595 for the head of the
same checkpoint, consistent with a single global weight being unable to decide how probability
should be distributed among related names. A controlled sweep of $w$ under a fixed data mixture,
followed by per-finding or hierarchy-aware weights, is the appropriate next test.

The report ablations explain why a good classifier is not automatically good prompt context. A
completed classification JSON turn and serialised head predictions provide different information.
The JSON turn records a full set of decoder decisions in the same conversational trajectory as the
report; head context supplies a selected summary from outside the decoder that may be incomplete or
inconsistent with what the decoder infers from the image. Classification$\to$FIR gives the highest
CheXbert agreement of our three paths (0.539, exceeding direct FIR by 0.023 [0.020, 0.025] on
paired films), yet on the 2,363 composition films removing head context from that path leaves its
score unchanged ($+0.001$ [$-0.009$, $+0.011$]; Table~\ref{tab:context}). For direct FIR, the context
arms also differ in decoding prefix (forced JSON versus recovery), so their large difference cannot
be attributed to the context. The head is therefore valuable even when its text serialisation is
not: it provides the controllable decision interface, while its usefulness as generation context
depends on the downstream format.

The composition study sharpens this interpretation (Figure~\ref{fig:composition-paired}). A complete
classification turn increases the probability of obtaining an extractable report---with head-only
context, classification$\to$FIR returned 2,359 reports and free-running FIR 1,928---whereas merely
forcing the ontology-report turn to begin with JSON syntax lowers CheXbert micro-F1 by 0.096
[0.082, 0.111] relative to routed ontology reporting. The former supplies a finished semantic intermediate
representation; the latter only constrains the surface form. No tool-formatted chain exceeded routed
classification$\to$FIR: a short knowledge-oriented chain was 0.022 [0.011, 0.033] lower, and
extending the finding chain to every head-positive finding left agreement unchanged (0.500) while
raising generation cost from 2.38 to 3.28\,s per film. Additional tokens help only when the
intermediate representation matches the next task; chain length itself is not a source of
reliability, and because the same model generates every intermediate response, these are effects of
inference format rather than of retrieval or verification.

The external comparison should be read with the scope of its endpoint in mind.
Classification\allowbreak$\to$FIR has the highest CheXbert micro-F1 of the twelve systems and exceeds GPT-6
Astra by 0.011 [0.007, 0.014] on paired films (Tables~\ref{tab:opensource} and~\ref{tab:closedsource}), while Qure-VL supports reporting across more than 100 tags. CheXbert does not credit the
additional long-tail findings and attributes that the
ontology report enumerates nor penalises errors outside its label space, so the ontology report's
lower micro-F1 does not show that its additional content is less accurate, and the lead of
classification$\to$FIR does not show that the rest of its report is correct. Report-level agreement
across the full ontology requires a validated concept mapping or expert review
(Appendix~\ref{app:outstanding}); within this study, head and decoder discrimination is assessed over the
specified evaluation finding sets, and report quality is read together with output
coverage (Figure~\ref{fig:report-quality}).

Taken together, the experiments support a specific architecture choice rather than a generic
preference for more modules. Averaging head and decoder scores for seven findings lowers $J$ from
0.629 to 0.621, and an independently trained second encoder is redundant on 22 findings (ensemble
$J$ 0.628 versus 0.632 for the head alone), suggesting that their errors are too correlated to
justify the added complexity. The fused head is useful because it exposes a different interface,
not because every estimate should be combined with it. The same principle applies at evaluation
time: AUROC tests ranking, thresholded sensitivity and specificity test a selected decision policy,
calibration tests the score scale, CheXbert tests a fixed label projection, and coverage tests
whether the system returns an assessable output. These endpoints identify different failure modes and should remain separate when
selecting a model or inference path.

\section{Limitations}
\label{sec:limitations}

We acknowledge the following limitations.
\begin{itemize}
\item \textbf{Teacher-derived targets.} The structured targets were generated from radiologist
reports by language-model teachers. They expose attributes and relations that are difficult to
learn from prose, but they inherit omissions and ambiguities of the source report and can add
annotation or formatting errors; attribute-level validation across the ontology is incomplete. The
supervision families were not each removed and retrained under a matched budget, so the results
support the complete curriculum without quantifying the contribution of each family, including
RadThought and knowledge graphs. Long-form reasoning outputs are not independently validated
clinical explanations, and longer tool-formatted chains did not consistently improve report agreement.

\item \textbf{Curriculum-level token-weight ablation and a global weight.} The Stage~2--Stage~3
comparison (Section~\ref{sec:res-operating}) is not a single-factor ablation: the composition
continuation that introduces the token weights also changes the data mixture and adds composition
examples. The 6:1 weight is also global despite class-dependent prevalence, and overlapping
ontology concepts can divide token probability. A fixed-budget sweep is required to isolate the
weight and to evaluate class-specific or ontology-aware alternatives.

\item \textbf{Threshold-fitting overlap.} The fixed operating thresholds were selected on 1,000
films, 250 of which belong to the 31,000-film test cohort. Excluding them changes the head's point
estimates by less than 0.001, but fully independent operating points require disjoint
fitting data. Calibration maps are cross-fitted within the cohort and do not show calibration under
source shift.

\item \textbf{Enriched benchmark and image-level separation.} The test cohort comes from
purchased data collections that also contribute training data; it is an internal
test set. Sampling
enriched rare findings so that every finding has at least 100 positive references, which changes
the case mix: prevalence-dependent results (micro-F1, ECE, Brier score) and the thresholded
classification values are not population estimates. Separation was audited at the image and study
levels (no test film occurs in training; excluding the 257 films that share a study with a training
image changes micro-F1 by at most 0.001), not at the patient level, and film-level intervals ignore
clustering by patient.

\item \textbf{Unmatched comparison protocols.} The closed-source models received one fixed reporting
instruction with 1,536-pixel images through provider aliases; the open models were prompted for a
findings section with 896-pixel images (reports for 30,607 films); our model used its own
preprocessing and output formats and was trained on reports from the same collection as the
references. The comparison describes each system under its own protocol, not a matched ranking.

\end{itemize}

\section{Conclusion}
\label{sec:conclusion}

Qure-VL brings broad finding coverage and explicit decision control into a compact chest X-ray
reporting model. Full-ontology supervision gives more than 100 finding concepts a consistent place
in the generative target, while RadThought, hierarchical knowledge graphs, and spatial grounding
connect findings to structured interpretation and image regions. A curriculum beginning with
10.62 million training conversations integrates these capabilities with a fused 132-label
ML-Decoder head. The resulting architecture exposes finding scores, decision thresholds, and
report composition as related components that can be evaluated separately and trained together.

The retrospective evaluation shows why these distinctions matter. The final head achieved macro
AUROC 0.887 over 32 findings, while the Stage-2 to intermediate Stage-3 curriculum transition
increased the decoder's Youden $J$ from 0.220 to 0.447 over 45 ontology keys. Classification-first
reporting achieved the highest CheXbert agreement among our report paths and the nine comparison
models under the evaluated protocols, with micro-F1 0.539 and a report returned for every film.
Composition analyses showed that head-derived context provided no detectable additional gain when
the reporting path already included an explicit classification turn, and longer tool-formatted
reasoning chains did not consistently improve reporting. The value of intermediate structure therefore
depends on the information it contributes and how that information is used in the final report.

The clinical motivation is to preserve relevant findings while making the balance between
omissions and unsupported assertions accessible to evaluation and control. Qure-VL provides a
practical design for pursuing that objective through complementary supervision, shared visual
features, and explicit finding decisions. The present evidence concerns an enriched retrospective
cohort and automated evaluation of a model designed to report across more than 100 tags; patient-level external validation,
expert assessment across the full ontology, and workflow studies are needed to determine clinical
benefit. Qure-VL makes the connection between what a model detects and what it reports an explicit
part of model design, training, and evaluation.

\clearpage
\small
{\sloppy\emergencystretch=2em
}

\clearpage
\normalfont\normalsize
\setcounter{page}{1}
\setcounter{table}{0}
\setcounter{figure}{0}
\setcounter{equation}{0}
\setcounter{footnote}{0}
\setcounter{lstlisting}{0}
\makeatletter
\let\maketitle\QureSavedMakeTitle
\let\@maketitle\QureSavedInnerTitle
\let\title\QureSavedTitle
\let\author\QureSavedAuthor
\let\date\QureSavedDate
\makeatother
\author{\QureAuthorBlock}
\date{}
\title{Supplementary Appendix\\[5pt]
\large Qure-VL: Long-Tail Automated Radiology Report Generation}
\widowpenalty=150
\clubpenalty=150
\renewcommand{\topfraction}{0.7}
\renewcommand{\textfraction}{0.2}
\renewcommand{\floatpagefraction}{0.5}
\lstset{basicstyle=\ttfamily\footnotesize}
\makeatletter\@clubpenalty=150\makeatother

\maketitle
\thispagestyle{plain}
\renewcommand{\thepage}{S\arabic{page}}
\appendix
\renewcommand{\thesection}{\Alph{section}}
\renewcommand{\thetable}{S\arabic{table}}
\renewcommand{\thefigure}{S\arabic{figure}}
\renewcommand{\theequation}{S\arabic{equation}}
\noindent This appendix accompanies the main paper. Main-paper cross-references retain
their original numbers; supplementary tables, figures, equations, and pages carry an S prefix.
\section{Training and Test Data}
\label{app:data}
This appendix describes the data used to train the model (Section~\ref{app:traindata})
and to evaluate it (Section~\ref{app:testdata}). Training data are counted in
conversations, because one study can supply several targets; test data are counted in
radiographs (films), each scored once per system. All data are retrospective
and de-identified.

\subsection{Training data}
\label{app:traindata}

\subsubsection{Image sources and report-derived targets}
Training images come from two public collections, MIMIC-CXR and CheXpert Plus
\citep{supp:mimiccxr,supp:chexpertplus}, and de-identified radiographs purchased from data providers in
the USA and India. The data cover varied acquisition conditions, including portable
studies, support devices, and postoperative appearances. Purchased data also supply the reporting benchmark
(Section~\ref{app:benchmark}); the checks that separate the two are described in
Section~\ref{app:separation}.

Radiologist reports are the textual source of every non-spatial target. Large language
models served as annotators that restructure each report into the target formats.
Report-derived head labels and finding (classification) records were generated with
Gemini~3 Flash (preview release) at temperature 0.8, and report and section rewrites with
Gemini~2.5 Flash at temperature 0.1. RadThought targets were generated with a
Gemini Flash-family model and two-image comparison text with a DeepSeek-family model;
knowledge graphs are likewise language-model restructurings of the source reports.
Rewriting prompts request direct-image language and the removal of administrative
identifiers, and conversation composition removes identification and prior-comparison
headings from single-image structured reports. Annotator outputs are parsed into
canonical JSON; in Stage~2, 1,534 unparseable records were discarded.
These targets are model-generated restructurings of radiologist reports rather than
independent expert annotations. They inherit the omissions of the source reports (a
finding that the report does not mention may still be present in the image) as well as
any errors of the annotation model, and prompting alone does not guarantee that every
target meets the requested constraints.

\subsubsection{Supervision types}
Table~\ref{tab:stage1-supervision} lists the Stage-1 supervision types with their record counts.
Each set is counted before deduplication and preprocessing, and several sets share
source images, so their sum is neither a number of examinations nor the Stage-1 total of
10,621,734 training conversations. Main-paper Table~\ref{tab:supervision} groups these sets
by target type; its 2,280,105 localisation records are the pathology-box, internally generated box, and
box-comparison sets (1,099,480 + 618,006 + 562,619).

\begin{table}[htbp]\centering\small
\caption{\textbf{Stage-1 supervision types.}}
\label{tab:stage1-supervision}
\begin{tabularx}{\textwidth}{@{}lXr@{}}\toprule\rowcolor{tablehead} \textbf{Supervision} & \textbf{Target} & \textbf{Records} \\ \midrule
Report rewriting & Ontology, structured-JSON, and FIR reports and single sections (nine prompt families) & 1,055,549\\
Classification, RadThought, report & Combined in one assistant turn & 455,382\\
Classification, RadThought, report & The same products over successive turns & 455,382\\
Knowledge graph & Hierarchy of positive findings and typed triples & 1,451,706\\
Pathology boxes & Finding label with box coordinates & 1,099,480\\
Internally generated box annotations & Label with box coordinates & 618,006\\
Inverse grounding & Finding or device named for a supplied region & 617,858\\
Report comparison & Similarities, differences, and relative severity across images & 490,796\\
Box comparison & Boxes for two or three supplied images & 562,619\\
\bottomrule\end{tabularx}
\par\vspace{5pt}
\begin{minipage}{\textwidth}\footnotesize\raggedright
Records are conversations; several records
can derive from one image. Compact finding labels, attributed finding records, and
clinical-description instructions are additional Stage-1 sources without a separately
reported size.
\end{minipage}

\end{table}

\paragraph{Clinical descriptions and task-specific interpretation.}
General instruction records connect radiographic appearances to short answers, extended
descriptions, and condition-focused outputs. For example, a condition-specific instruction
can request a description of COPD-related appearances together with a structured status
field. Such examples complement comprehensive reports by asking for a focused interpretation
of the same visual evidence, and they introduce medical terminology and output conventions
before the later stages require the model to combine classification, context, and reporting.
Risk categories and disease hypotheses in these targets are statements derived from the
source reports, not validated image-only diagnostic criteria.

\paragraph{Compact finding labels and attributed finding records.}
Two classification formats provide different levels of supervision. Compact targets emit
canonical finding tokens, giving the model a short mapping from the image to the reporting
vocabulary; they are drawn from the public datasets and purchased collections.
Attributed targets expand a finding into \texttt{presence}, \texttt{size},
\texttt{location}, and \texttt{characteristics}. This separates naming an abnormality from
describing it: identifying a pleural effusion, for example, does not by itself specify its
side or size. Stage~1 uses a positive-oriented extraction format; Stage~2 introduces
full-ontology enumeration with explicit absent entries.

\paragraph{Ontology reports and anatomical report structure.}
An ontology-oriented target contains Findings, Summary, Complete Reasoning, Impression,
Recommendations, and Prominence Score. Findings record individual observations;
the summary compresses their overall pattern; the impression prioritises the diagnostic
interpretation. Explanatory and prominence fields add supervision about relationships and
salience but are auxiliary outputs, not adjudicated clinical evidence. A structured-JSON
format organises content under anatomical and technical headings, including lungs, pleural
spaces, cardiomediastinum, bones, devices, and image quality, and a concise FIR format
supplies Findings, Impression, and Recommendations. These formats are alternative
projections of the same source report. The rewriting set (1,055,549 records) also contains
requests for individual sections, so the model learns to produce complete reports as well
as findings, an impression, or a summary alone. Recommendations are optional report
content, not validated management advice.

\paragraph{RadThought: evidence, multi-level reasoning, and synthesis.}
\label{detail:sec:kbdata}
RadThought is the report-derived reasoning supervision used to teach Qure-VL an extended,
structured path from observations to interpretation. A record begins with atomic evidence
predicates: findings and explicit absences, anatomical locations, severity, and characteristics.
Section-wise explanations then organise these observations, and successive reasoning levels relate
them to candidate diagnostic hypotheses before a final synthesis and, when present in the target,
recommendations. The hierarchy preserves the distinction between an asserted observation and a
hypothesis that it may support. Long-form reasoning here refers to this multi-stage generated
representation, rather than to a measured increase in diagnostic accuracy from producing more tokens.

The RadThought family contains 710,866 reasoning records (main-paper
Table~\ref{tab:supervision}). The records are generated from radiologist-report content and paired
with the corresponding image for autoregressive training. Combined and multiturn instructions link
classification, RadThought, and an ontology report: in the combined form these products make up one
assistant response, and in the multiturn form the same study is revisited through successive
requests. These two instruction sets each contain 455,382 records and share their source images;
the counts describe supervision records and alternative conversation structures, not independent
cohorts. Dedicated boundary tokens delimit the reasoning segment. The illustrative RadThought
example in Appendix~\ref{sec:examples} omits these tokens and abbreviates the explanatory stages.
Training does not invoke a symbolic solver or check formal entailment, and a fluent diagnostic
chain is not evidence of correctness.

\paragraph{Hierarchical knowledge graphs and typed triples.}
\label{detail:sec:kgdata}
Knowledge-graph supervision makes the composition of a finding explicit.
Each positive finding is linked to anatomical site, region, morphology, diagnostic
hypotheses, and associated findings. The target is rendered in two complementary forms:
a human-readable hierarchy and a list of subject--relation--object triples.
Relations such as \texttt{has\_anatomy\_site}, \texttt{has\_morphology},
\texttt{suggests}, and \texttt{associated\_with} distinguish an observation's attributes
from its relationship to other observations. The graph set contains 1,451,706 records.
The graph describes entities and their connections, whereas RadThought organises explicit
absences and successive levels of diagnostic interpretation. Used together in the training mixture,
they provide relational and sequential supervision for long-form reasoning that connects local
findings to a coherent report. Neither replaces the final report. We did not ablate these formats
individually, so their separate contributions to reporting quality remain to be measured.

\paragraph{Localisation and inverse grounding.}
\label{detail:sec:bboxdata}
Spatial supervision covers pathology boxes, nodules, medical devices, and anatomical
landmarks (Table~\ref{tab:stage1-supervision}). Boxes are serialised as a finding label and
\texttt{bbox\_2d} coordinates in the normalised frame $[0,1000]^2$, which preserves the
meaning of a box across image sizes but does not encode physical measurements.
Mask-derived box targets come from an in-house segmentation model: its masks are thresholded and converted to connected-component or contour boxes, with
thresholds of 0.33 or 0.7.
These targets are weak spatial supervision; agreement with them is not equivalent to
agreement with manually delineated regions. Inverse-grounding instructions reverse the
mapping: the prompt supplies one or more regions and the target names the finding or
device in each (617,858 records). Training both directions connects the finding
vocabulary to image locations without a separate output head, but it does not guarantee
sentence-level grounding in generated reports.

\paragraph{Multi-image comparison.}
Multi-image records ask the model to inspect each supplied image and describe their
similarities, differences, or relative severity. The report-comparison set contains
490,796 records, and the box-comparison set (562,619 records) requests spatial outputs for
two or three images. Comparison is supported only when the relevant images are supplied,
so these tasks are distinct from the single-image reporting endpoint evaluated in the paper.

\subsubsection{Training mixture by stage}
Table~\ref{tab:stagemix} summarises the data seen in each training stage
(Appendix~\ref{app:training}). Stage~1 draws on thirteen sources, including the sets in
Table~\ref{tab:stage1-supervision}.
Stage~2 uses classification-led conversations whose opening turn enumerates the full
generative ontology, with absent entries set to \texttt{null}, followed by report, graph,
or RadThought continuations. Its head targets are 132-dimensional label vectors matched to
images by key: 639,134 study records with 2,479,866 positive assignments (3.88 per
record); images without a match are masked from the head loss rather than treated as
negative. Stage~3 proceeds through four continuations, beginning with image-aligned
compositions built from nineteen templates (Table~\ref{tab:templates}).

\begin{table}[htbp]\centering\small
\caption{\textbf{Training data by stage.}}
\label{tab:stagemix}
\begin{tabularx}{\textwidth}{@{}lXr@{}}\toprule\rowcolor{tablehead} \textbf{Stage} & \textbf{Data} & \textbf{Size} \\ \midrule
1. Full-data adaptation & Thirteen sources (Table~\ref{tab:stage1-supervision}); training / validation & 10,621,734 / 107,277\\
2. Joint head training & Classification-led conversations & 3,089,726\\
 & Head-label study records & 639,134\\
3a. Composition & Nineteen templates (Table~\ref{tab:templates}), after the template hold-out & 401,920\\
3b. Head context & Refresher conversations & 47,191\\
 & Head-guided conversations (seven templates) & 71,074\\
3c. Tools & Tool-formatted records & approx.\ 673,000\\
3d. Expanded tools & Tool-formatted records (87 schemas, Appendix~\ref{app:tools}) & 502,000\\
 & Retention records & 120,202\\
\bottomrule\end{tabularx}
\par\vspace{5pt}
\begin{minipage}{\textwidth}\footnotesize\raggedright
Counts are conversations or records; the
continuations of Stage~3 are run in the order listed, and the last yields the final model.
\end{minipage}

\par\vspace{7pt}\normalsize\leftskip=0pt\rightskip=0pt\parfillskip=0pt plus 1fil
\noindent\textbf{Tool-calling data.} Tool-formatted conversations were built on capabilities learned in Stage 1,
including classification JSON, knowledge graphs, RadThought reasoning, and localisation. These
capabilities were recast as implicit tool calls: the model generated structured intermediate outputs and
used them as additional context to compose the final report, rather than invoking external functions.
Training therefore taught the model to use its own learned capabilities as intermediate steps during
generation. Injected head predictions remained a separate source of context.

\par\vspace{3pt}\noindent\textbf{Retention data.} These are non-tool replay conversations covering earlier classification-led,
localisation, inverse-grounding, and comparison tasks. They are mixed with tool-formatted
conversations to maintain previously learned task capabilities while the model learns tool-formatted
composition.
\end{table}

Among the composition templates (Table~\ref{tab:templates}), classification-led chains
train transitions from finding records to reports, graphs, and localisation targets, and
replay and region-identification templates maintain auxiliary skills. In the head-guided templates, the learned head scores each image and
selected predictions are serialised as context while the target remains the report-derived
output (Section~\ref{sec:curriculum}).

\begin{table}[htbp]\centering\small
\caption{\textbf{Stage-3 composition templates.}}
\label{tab:templates}
\begin{tabularx}{\textwidth}{@{}lXr@{}}\toprule\rowcolor{tablehead} \textbf{ID} & \textbf{Task chain} & \textbf{Records} \\ \midrule
A & classification $\to$ boxes & 24,754\\
B & classification $\to$ boxes $\to$ ontology report & 24,734\\
C & classification $\to$ boxes $\to$ graph & 24,690\\
D & classification $\to$ RadThought $\to$ ontology report & 40,000\\
E & classification $\to$ graph & 19,993\\
F & classification $\to$ boxes $\to$ RadThought & 14,859\\
G & classification $\to$ two to four report sections & 40,000\\
H & classification $\to$ boxes $\to$ report $\to$ recommendations & 14,843\\
I & classification of image 1 $\to$ image 2 $\to$ comparison & 6,318\\
K & box-comparison replay & 40,000\\
M & nodule-box replay & 20,000\\
N & classification $\to$ structured report & 25,000\\
O & classification $\to$ boxes $\to$ RadThought $\to$ structured report & 19,799\\
P & classification $\to$ boxes $\to$ structured report & 19,797\\
Q & classification $\to$ RadThought $\to$ structured report & 15,000\\
R & classification $\to$ structured report $\to$ graph & 14,990\\
S & classification $\to$ graph $\to$ structured report & 14,993\\
T & classification $\to$ region identification & 9,050\\
U & region identification, nodule replay & 15,000\\
\bottomrule\end{tabularx}
\par\vspace{5pt}
\begin{minipage}{\textwidth}\footnotesize\raggedright
Counts are before 100 conversations per
template are held out for validation (403,820 in total; 401,920 for training). Each chain
uses targets derived for the same image, except the two-image comparison (I).
RadThought denotes the multi-level reasoning target.
\end{minipage}

\end{table}

\subsubsection{Validation split}
Stage~1 holds out 1\% of conversations with a fixed data seed (42), assigned before
sequence packing; Stage~2 holds out 0.2\% of its conversations; Stage~3 reserves 100
conversations per composition template, and each later continuation has its own held-out
set. The split is made at the conversation level. Conversations derived from the same study,
or from studies of the same patient, can therefore fall on both sides, so validation loss
monitors optimisation and format learning rather than generalisation to unseen patients.
All performance estimates in the paper come from the separate test data below.

\subsubsection{Label vocabularies and long-tail support}
The head vocabulary has 132 canonical classes; Table~\ref{tab:vocabulary}
(Appendix~\ref{app:tables}) lists their positive study counts in the head-training labels,
which range from 183,718 (atelectasis) to 210 (lung surgery). These counts measure
training support, not the number of independently adjudicated positives available for
each report-generation concept. The generative ontology contains more than 100 concepts in
seven categories (general findings, lung cancer, COPD, interstitial lung disease,
pulmonary hypertension, edema, and other findings) with overlapping levels of specificity.
A general nodule concept and a morphology-specific nodule concept, for example, should not
be counted as independent clinical events, so evaluation over the full ontology requires
an explicit mapping of synonyms, parent--child findings, and uncertain assertions
(Appendix~\ref{app:outstanding}).

\subsection{Test data}
\label{app:testdata}

\subsubsection{Reporting and classification benchmark (31,000 films)}
\label{app:benchmark}
The evaluation pool contains 135,479 retrospectively acquired images from purchased
collections in the USA and India, of which 135,351 are decodable radiographs. The benchmark
is a fixed set of 31,000 films drawn from a 51,283-film subset of the purchased data,
each with a de-identified reference report and
69 report-derived finding labels. Sampling enriched rare findings so that even tail findings
have meaningful prevalence: every finding has at least 100 positive references
(Table~\ref{tab:benchmark-labels} lists the 69 labels with their positive references). The
31,000 films include 1,000 films added to the sample that are negative for all 69 labels;
some of their reports describe findings outside these labels. The references are
the original radiologist reports, not the rewritten training targets; they contain on
average 2.02 positive CheXbert labels per film. Before scoring, candidate and reference
reports pass through one report normaliser, which removes identifiers, administrative and
history fields, sign-off blocks, and comparison phrases while keeping findings and
impression, and both texts are cut to 2,600 characters. Every system is scored on the same
films and references, and the number of films with a scored report is given with each
result.

{\small\begin{longtable}{@{}p{7cm}rr@{}}
\caption{\textbf{The 69 report-derived benchmark labels.} Positive references and prevalence on the 31,000-film
benchmark, ordered by support. 2,506 films (8.1\%) are negative for all 69 labels, including the 1,000 films added to
the sample for this purpose.}\label{tab:benchmark-labels}\\
\toprule\rowcolor{tablehead} \textbf{Label} & \textbf{Positives} & \textbf{Prevalence (\%)} \\\midrule\endfirsthead
\multicolumn{3}{l}{\textit{Table~\ref{tab:benchmark-labels}, continued}}\\
\toprule\rowcolor{tablehead} \textbf{Label} & \textbf{Positives} & \textbf{Prevalence (\%)} \\\midrule\endhead
\midrule\multicolumn{3}{r}{\textit{Continued on next page}}\\\endfoot
\bottomrule\endlastfoot
Atelectasis & 8,212 & 26.49\\
Calcification & 7,140 & 23.03\\
Pleural effusion & 6,146 & 19.83\\
Cardiomegaly & 4,731 & 15.26\\
Fibrosis & 3,998 & 12.90\\
Pneumonia & 3,936 & 12.70\\
Interstitial lung disease & 2,986 & 9.63\\
Pleural thickening & 2,238 & 7.22\\
Consolidation & 2,187 & 7.05\\
Pulmonary nodule & 2,153 & 6.95\\
COPD & 1,931 & 6.23\\
Hyperinflation & 1,899 & 6.13\\
Pulmonary vascular congestion & 1,763 & 5.69\\
Granuloma & 1,687 & 5.44\\
Scoliosis & 1,643 & 5.30\\
Pulmonary edema & 1,628 & 5.25\\
Pneumothorax & 1,602 & 5.17\\
Elevated diaphragm & 1,543 & 4.98\\
Perihilar opacities & 1,516 & 4.89\\
Rib fracture & 1,510 & 4.87\\
Endotracheal tube & 1,455 & 4.69\\
Healed rib fracture & 1,031 & 3.33\\
PICC line & 1,025 & 3.31\\
Osteopenia & 992 & 3.20\\
Chest tube & 837 & 2.70\\
Mass & 833 & 2.69\\
Solitary pulmonary nodule & 819 & 2.64\\
Emphysema & 818 & 2.64\\
Malignancy & 708 & 2.28\\
Diaphragmatic hernia & 698 & 2.25\\
Hilar enlargement & 687 & 2.22\\
Pacemaker & 678 & 2.19\\
Kyphosis & 656 & 2.12\\
Low lung volumes & 618 & 1.99\\
Soft tissue swelling & 557 & 1.80\\
Chest wall deformity & 545 & 1.76\\
Hilar lymphadenopathy & 490 & 1.58\\
Sternotomy wires & 485 & 1.56\\
Subcutaneous emphysema & 482 & 1.55\\
Central venous catheter & 431 & 1.39\\
Sternotomy & 425 & 1.37\\
Calcified pulmonary nodule & 398 & 1.28\\
Clavicle fracture & 386 & 1.25\\
Tracheostomy tube & 369 & 1.19\\
Mediastinal widening & 341 & 1.10\\
Postoperative changes & 306 & 0.99\\
Surgical hardware & 298 & 0.96\\
Feeding tube & 292 & 0.94\\
Aortic ectasia & 277 & 0.89\\
Aortic aneurysm & 275 & 0.89\\
Pneumonitis & 257 & 0.83\\
Diffuse pulmonary nodules & 245 & 0.79\\
Mediastinal mass & 244 & 0.79\\
Mediastinal shift & 241 & 0.78\\
CABG & 239 & 0.77\\
Loop recorder & 238 & 0.77\\
Pneumomediastinum & 237 & 0.76\\
Cavitary nodule & 224 & 0.72\\
Pulmonary venous hypertension & 181 & 0.58\\
Hydropneumothorax & 160 & 0.52\\
Mediastinal drain & 151 & 0.49\\
Reactive airways disease & 140 & 0.45\\
Ground glass nodule & 126 & 0.41\\
Pulmonary hypertension & 124 & 0.40\\
Respiratory failure & 121 & 0.39\\
Bronchiectasis & 119 & 0.38\\
MPA dilation & 116 & 0.37\\
Compression fracture & 115 & 0.37\\
Rotation & 105 & 0.34\\
\end{longtable}}

The classification analyses use subsets of findings defined by their support. The head
operating-point analysis covers 32 thresholded findings, each with at least 2,000 positive
references in the evaluation pool and at least 431 in the benchmark. Calibration covers the
22 head classes with at least 2,000 positives in the pool when each class is counted against
its own report-derived reference tag, a set that overlaps with the 32 thresholded findings
but neither contains nor is contained in them. The decoder operating-point analysis
(Section~\ref{sec:res-operating} of the main paper) measures greedy presence decisions in
the decoder's full-ontology JSON over 45 ontology keys, each with at least 1,000 positives
among the 126,856 pool films that have Stage-2, Stage-3, and head outputs and at least 181
in the benchmark (Table~\ref{tab:decoder45}). These keys are not 45 distinct findings: they
include the \texttt{ct\_recommendation} and \texttt{artifacts} entries, and the
\texttt{effusion} and \texttt{pleural\_effusion} entries, which are scored against the same
reference label. The comparison of decoder and head scores (Appendix~\ref{app:auc}) uses
source rows of the decoder's JSON classification that are emitted for at least 95\% of
films and have at least 10 positive references (89 rows, 49 of which have a head
counterpart); the 100-positive floor applies to the 69 benchmark labels, not to these rows.
That comparison and the decoder operating-point analysis are computed at the intermediate
Stage-3 checkpoint taken at the end of the composition continuation (the operating-point
analysis compares it with the Stage-2 model), whereas the head operating-point, calibration,
principal reporting, and composition analyses use the final model.

\Needspace{12\baselineskip}
{\small\begin{longtable}{@{}p{6.4cm}rrr@{}}
\caption{\textbf{The 45 ontology keys of the decoder operating-point analysis.} Keys of the decoder's full-ontology
classification JSON with at least 1,000 positive references among the 126,856 evaluation-pool films that have Stage-2,
Stage-3 and head outputs. Positives and Youden $J$ of the greedy presence decision on the 31,000-film benchmark, for the
Stage-2 model and the intermediate Stage-3 checkpoint. \texttt{effusion} and \texttt{pleural\_effusion} are separate
keys scored against the same reference label.}\label{tab:decoder45}\\
\toprule\rowcolor{tablehead} \textbf{Ontology key} & \textbf{Positives} & \textbf{Stage-2 $J$} & \textbf{Stage-3 $J$} \\\midrule\endfirsthead
\multicolumn{4}{l}{\textit{Table~\ref{tab:decoder45}, continued}}\\
\toprule\rowcolor{tablehead} \textbf{Ontology key} & \textbf{Positives} & \textbf{Stage-2 $J$} & \textbf{Stage-3 $J$} \\\midrule\endhead
\midrule\multicolumn{4}{r}{\textit{Continued on next page}}\\\endfoot
\bottomrule\endlastfoot
Atelectasis & 8,212 & 0.393 & 0.538\\
Calcification & 7,140 & 0.322 & 0.532\\
Effusion & 6,146 & 0.712 & 0.771\\
Pleural effusion & 6,146 & 0.712 & 0.771\\
Cardiomegaly & 4,731 & 0.489 & 0.637\\
Fibrosis & 3,998 & 0.207 & 0.453\\
Pneumonia & 3,936 & 0.225 & 0.461\\
Interstitial lung disease pattern & 2,986 & 0.159 & 0.333\\
Artifacts & 2,534 & 0.139 & 0.383\\
Pleural thickening & 2,238 & 0.130 & 0.500\\
Consolidation & 2,187 & 0.281 & 0.542\\
Nodules & 2,153 & 0.134 & 0.428\\
CT recommendation & 2,132 & 0.065 & 0.242\\
COPD & 1,931 & 0.265 & 0.564\\
Hyperinflation & 1,899 & 0.175 & 0.535\\
Interstitial thickening & 1,785 & 0.006 & 0.268\\
Pulmonary vascular congestion & 1,763 & 0.127 & 0.510\\
Granuloma & 1,687 & 0.394 & 0.641\\
Scoliosis & 1,643 & 0.399 & 0.649\\
Pulmonary edema & 1,628 & 0.206 & 0.548\\
Pneumothorax & 1,602 & 0.620 & 0.825\\
Diaphragm elevation & 1,543 & 0.386 & 0.671\\
Perihilar opacities & 1,516 & 0.040 & 0.179\\
Rib fractures & 1,510 & 0.148 & 0.492\\
Interstitial edema & 1,224 & 0.100 & 0.399\\
Bronchial wall thickening & 1,139 & 0.001 & 0.248\\
ILD (interstitial lung disease) & 1,113 & 0.262 & 0.372\\
Healed rib fracture & 1,031 & 0.189 & 0.645\\
Bronchitis & 840 & 0.000 & 0.086\\
Chest tube & 837 & 0.556 & 0.598\\
Lung mass & 833 & 0.258 & 0.436\\
Solitary pulmonary nodule & 819 & 0.137 & 0.463\\
Emphysema & 818 & 0.128 & 0.542\\
Reticular opacities & 767 & 0.000 & 0.017\\
Cancer & 708 & 0.056 & 0.284\\
Solitary nodules & 702 & 0.149 & 0.483\\
Diaphragmatic hernia & 698 & 0.587 & 0.808\\
Hilar enlargement & 687 & 0.036 & 0.309\\
Kyphosis & 656 & 0.066 & 0.323\\
Soft tissue swelling & 557 & 0.443 & 0.797\\
Chest wall deformity & 545 & 0.018 & 0.153\\
Alveolar edema & 521 & 0.075 & 0.300\\
Hilar lymphadenopathy & 490 & 0.096 & 0.319\\
Vascular redistribution cephalization & 286 & 0.000 & 0.037\\
Pulmonary venous hypertension & 181 & 0.000 & 0.005\\
\end{longtable}}

The benchmark is an enriched sample of the purchased data rather than a representative
population sample. Enrichment changes the case mix, so
prevalence-dependent quantities (ECE, Brier score, micro-F1) and the classification values
are not population estimates.

\subsubsection{Composition subset (2,363 films)}
The composition study evaluated 29 configurations of the final model on 10,000 images from
the evaluation pool. Of these, 2,363 belong to the benchmark, and we report the study on
these films with the same references, normaliser, and scorers as the main comparison.
Differences between configurations are paired on films for which both configurations
produced a report.

\subsubsection{Localisation cohort (50,302 images)}
\label{app:loccohort}
Localisation is evaluated on a separate cohort of 50,302 purchased images,
none of which belongs to the reporting benchmark. Reference boxes cover 26
classes and are derived from segmentation masks rather than manual delineation; per-class
reference counts range from 19 (hiatal hernia) to 824 (fracture)
(Appendix~\ref{app:loc}). The cohort includes images without reference boxes, so false
positives on negative images count against precision. Agreement with these references
measures spatial consistency with a segmentation-derived standard, not with expert
delineation.

\subsubsection{Separation of training, tuning, and test data}
\label{app:separation}
An image-key audit finds no benchmark film in the training data. At the study level, 257
benchmark films (0.8\%) share a study with a training image; excluding them changes CheXbert
micro-F1 by at most 0.001 for any of our reporting paths and for GPT-6 Astra (micro-F1 after exclusion: classification-to-FIR
0.540, GPT-6 Astra 0.530). The fixed classification thresholds were selected on 1,000 films, 250 of
which belong to the benchmark; on the 30,750 films outside the fitting set, the head's
thresholded results change by less than 0.001 (macro AUROC 0.887; Youden's $J$
0.629 for head-only and 0.621 for routed verdicts). Calibration maps are cross-fitted between
alternating film-index halves of the benchmark, and the closed-source instruction was selected
on a separate 149-image development split. These checks operate on image and study keys; they
do not establish patient-level separation, and because the purchased collections contribute
to both training and testing, the benchmark is an internal rather than an external test set.
The localisation cohort is a held-out set of 50,302 images with mask-derived reference boxes,
distinct from the reporting benchmark (Section~\ref{app:loccohort}); localisation scores
measure agreement with these mask-derived references.

\FloatBarrier
\section{Training Configuration}
\label{app:training}

The model is trained by supervised fine-tuning (SFT) in three stages: full-data adaptation
(Stage~1), joint training with the ML-Decoder head (Stage~2), and training to use head
context, compose tasks, and call tools (Stage~3). Stage~3 is carried out as four successive
continuations, each initialised from the model produced by the previous one: a composition
continuation, a head-context continuation, a tool continuation, and an expanded-tool
continuation whose output is the final model. The continuations differ in data mixture,
trainable modules, and head-loss coefficient, but share the Stage-3 objective and batch
size, so we treat them as one stage. Table~\ref{tab:hparams} summarises the configuration
of each stage and continuation, and Table~\ref{tab:stagemix} the corresponding training data.

Throughout, a \emph{conversation} is one instruction--response exchange, possibly with
several turns, about one radiograph or one set of radiographs. Several conversations can
be derived from the same image, so conversation counts measure the amount of supervision,
not the number of independent examinations.

\subsection{Stage 1: full-data adaptation}
\paragraph{Objective and initialisation.}
We initialise from the released Qwen3.5-2B weights and optimise the autoregressive
next-token loss on assistant tokens with uniform token weights ($\lambda_{\mathrm{AR}}=1$,
$\lambda_{\mathrm{ASL}}=0$); the head is not yet attached. The visual encoder, spatial
merger, and language decoder are trained jointly at learning rate $10^{-5}$.

\paragraph{Data.}
The training data combine MIMIC-CXR, CheXpert Plus, and de-identified radiographs purchased
from data providers in the USA and India, rendered as thirteen
supervision sources
(Appendix~\ref{app:traindata}): compact finding labels, attributed finding records,
clinical-description instructions, report rewrites (ontology, structured-JSON, and FIR
reports and single sections), combined and multi-turn
classification--RadThought--report conversations, knowledge graphs, pathology, nodule,
device, and landmark boxes, inverse grounding, and two- or three-image report and box
comparisons.

\paragraph{Validation and units.}
A random 1\% of conversations (data seed 42) is held out before packing, leaving
10,621,734 training and 107,277 validation conversations. To use the 28,000-token context
efficiently, Stage~1 packs several conversations into each training sequence (mean packed
length 27,808.4 tokens). The two splits thereby form 1,328,891 training and 13,427
validation packed sequences, about eight conversations per sequence: the conversation and
packed-sequence counts describe the same data in different units. Stage-1 batch sizes and
step counts refer to packed sequences, whereas Stages~2 and~3 disable packing, so their
batches and steps count conversations.

\paragraph{Optimisation.}
With a global batch of 256 packed sequences and 5\% warm-up, Stage~1 runs for 5,191
optimisation steps, one complete pass over the packed training set.

\subsection{Stage 2: joint ML-Decoder training}
\paragraph{Objective and initialisation.}
Stage~2 starts from the Stage-1 model after 5,191 steps and attaches the ML-Decoder head.
It optimises Eq.~\textup{(\ref{eq:joint})} with $\lambda_{\mathrm{AR}}=1$ and
$\lambda_{\mathrm{ASL}}=0.03$: the autoregressive loss on the finding record and its
continuations, plus the asymmetric loss of the head over its 132 labels. All four modules
are trainable, with learning rates $2\times10^{-5}$ (encoder), $10^{-4}$ (merger),
$2\times10^{-6}$ (decoder), and $5\times10^{-4}$ (head).

\paragraph{Data.}
The data are 3,089,726 classification-led conversations. Each opens with a request for
the full-ontology finding record, in which every finding is listed with an explicit
present or absent entry, and continues with a report, knowledge graph, or RadThought
reasoning record for the same image (Section~\ref{sec:supervision}). Head targets are
report-derived 132-dimensional label vectors, available for 639,134 studies with 2,479,866
positive assignments; images without a label vector contribute only to the autoregressive
loss. Packing is disabled so that each image stays aligned with its label vector.

\paragraph{Validation and optimisation.}
A random 0.2\% of conversations is held out for validation. With a global batch of 1,120
conversations, we use the model after 1,800 optimisation steps, before a complete pass
over the training conversations.

\subsection{Stage 3: head context, composition, and tools}
All four continuations use a global batch of 1,024 conversations and the weighted
autoregressive loss of Section~\ref{sec:objectives} (Eq.~\textup{(\ref{eq:lar})}): the presence tokens
\texttt{true} and \texttt{false} receive weights 6 and 1, and JSON scaffolding tokens 0.5
(Appendix~\ref{app:weighting}); from the head-context continuation onwards, single-digit
coordinate tokens additionally receive weight 2. The loss covers assistant tokens only:
injected head context and tool observations are inputs, whereas tool responses that the
assistant itself generates are targets. Each continuation is monitored on a held-out
validation set constructed together with its training data (Table~\ref{tab:hparams}).

\paragraph{Composition continuation (300 steps).}
This continuation is initialised from the Stage-2 model after 1,800 steps. Its data are
401,920 image-aligned conversations from nineteen composition templates that chain
classification with boxes, RadThought reasoning records, graphs, report sections, structured
reports, and two-image comparison, or that replay localisation and region-identification
tasks (Table~\ref{tab:templates}); 100 conversations per
template (1,900 in total) are held out for validation. The encoder and head are frozen,
the merger and decoder are updated, and the head loss is disabled
($\lambda_{\mathrm{ASL}}=0$). We use the model after 300 steps, before a complete pass.
Because the merger continues to adapt, head scores at this point already differ from
those of Stage~2 (Eq.~\textup{(\ref{eq:fused})}). This intermediate model is the one used for the
decoder operating-point analysis (main-paper Section~\ref{sec:res-operating}) and the
LLM-JSON versus MLD AUROC comparison (Appendix~\ref{app:auc}).

\paragraph{Head-context continuation (116 steps).}
This continuation is initialised from the model after the composition continuation. Its
data are 71,074 head-guided conversations from seven templates and 47,191 refresher
conversations (118,265 in total), with 600 and 808 conversations, respectively, held out
for validation. In a head-guided conversation, the head scores the training image, its
confident and near-threshold predictions are serialised as context before the request, and
the target remains the report-derived output; whole-context dropout and independent
confident-entry dropout (probability 0.15 each) expose the decoder to missing as well as
erroneous context (Section~\ref{sec:curriculum}). The refresher conversations are
additional compositions drawn with a different random seed, which keep the composition
tasks in the mixture. The encoder and head remain frozen and $\lambda_{\mathrm{ASL}}=0$.
The 116 steps form one complete pass.

\paragraph{Tool continuation (250 steps).}
This continuation is initialised from the model after the head-context continuation. Its
data, approximately 673,000 conversations, combine tool-formatted conversations, in which
the assistant issues tool requests with arguments, receives or generates observations, and
writes the final output (Section~\ref{sec:curriculum}), with retention conversations without
tools that repeat classification-led, localisation, inverse-grounding, and comparison
tasks; 3,500 conversations are held out. All modules are trainable: the encoder is
unfrozen at learning rate $2\times10^{-6}$, and the head loss resumes on images with a
label vector, with $\lambda_{\mathrm{ASL}}$ decaying from 0.30 under the schedule below.
We use the model after 250 steps, before a complete pass.

\paragraph{Expanded-tool continuation and final model (608 steps).}
This continuation is initialised from the model after the tool continuation. Its data are
502,000 tool-formatted conversations and 120,202 retention conversations (622,202 in
total), with 5,100 conversations held out. Both tool continuations draw on the same
87-schema inventory; the expanded-tool conversations expose more schemas per conversation
and contain longer tool-call chains. All modules remain trainable, $\lambda_{\mathrm{ASL}}$
decays from 0.15, and warm-up is shortened to 3\%. The 608 steps form one complete pass.
The resulting model is the final model, used for all reporting, model-comparison, head
operating-point, calibration, and composition results; analyses that use an earlier model
state this explicitly.

\begin{table}[htbp]\centering\small\setlength{\tabcolsep}{3pt}
\caption{\textbf{Training configuration of the three stages.}}
\label{tab:hparams}
\begin{tabular}{@{}lrrrrrr@{}}\toprule\rowcolor{tablehead}
 & \textbf{Stage 1} & \textbf{Stage 2} & \multicolumn{4}{c}{\textbf{Stage 3 continuations}}\\
\cmidrule(l){4-7}
\rowcolor{tablehead} & \textbf{Full data} & \textbf{Joint head} & \textbf{Compose} & \textbf{Context} & \textbf{Tools} & \textbf{Expanded}\\ \midrule
Initialised from & Qwen3.5-2B & Stage 1 & Stage 2 & Compose & Context & Tools\\
Training conversations & 10,621,734 & 3.09M$^{a}$ & 401,920 & 118,265 & $\approx$673k & 622,202\\
Validation held out & 107,277 & 0.2\% & 1,900 & 1,408 & 3,500 & 5,100\\ \midrule
Decoder LR & $10^{-5}$ & $2\cdot10^{-6}$ & $4\cdot10^{-6}$ & $4\cdot10^{-6}$ & $4\cdot10^{-6}$ & $4\cdot10^{-6}$\\
Encoder LR & $10^{-5}$ & $2\cdot10^{-5}$ & frozen & frozen & $2\cdot10^{-6}$ & $2\cdot10^{-6}$\\
Merger LR & $10^{-5}$ & $10^{-4}$ & $5\cdot10^{-5}$ & $5\cdot10^{-5}$ & $5\cdot10^{-5}$ & $5\cdot10^{-5}$\\
Head status & absent & trainable & frozen & frozen & trainable & trainable\\
$\lambda_{\mathrm{ASL}}$ & -- & 0.03 & 0 & 0 & $0.30\to0.05$ & $0.15\to0.05$\\
Per-device batch & 8 & 28 & 8 & 8 & 8 & 8\\
Accumulation & 4 & 5 & 16 & 16 & 16 & 16\\
Global batch & 256$^{b}$ & 1,120 & 1,024 & 1,024 & 1,024 & 1,024\\
Warm-up fraction & .05 & .05 & .05 & .05 & .05 & .03\\
Model seed & 42 & 42 & 42 & 42 & 42 & 42\\
Data seed & 42 & 42 & 42 & 123 & 42 & 42\\
Packing & yes & no & no & no & no & no\\ \midrule
Optimisation steps & 5,191 & 1,800 & 300 & 116 & 250 & 608\\
Passes over training data & 1 & $<1$ & $<1$ & 1 & $<1$ & 1\\
\bottomrule\end{tabular}
\par\vspace{5pt}
\begin{minipage}{\textwidth}\footnotesize\raggedright
The four rightmost columns are the
successive Stage-3 continuations; the last produces the final model. Training and
validation sizes are conversations. Global batch is the per-device batch times eight GPUs
times gradient accumulation. Arrows give the start and end of the cosine head-loss
schedule. $^{a}$Before the 0.2\% validation split. $^{b}$Packed sequences of up to 28,000
tokens; all other batches count conversations.
\end{minipage}

\end{table}

\paragraph{Common settings.}
All stages use eight GPUs, full fine-tuning of the trainable modules in \texttt{bfloat16},
fused AdamW ($\beta_1=0.9$, $\beta_2=0.95$, $\epsilon=10^{-8}$) with weight decay 0.1,
gradient clipping at norm 1.0, cosine learning-rate decay after warm-up, and a maximum
sequence length of 28,000 tokens. Each stage and continuation is configured for one epoch; Stage~2 and the
composition and tool continuations are used before that epoch completes, so they see only
part of their training data.

\paragraph{Parameter count.}
The final model has 2,734,628,804 parameters, counting the tied input and output text
embeddings separately, of which the head accounts for approximately 12.8M. The ``2B'' refers to
the Qwen3.5-2B backbone family.

\paragraph{Head-loss schedule.}
In the two tool continuations, the head-loss coefficient decays with the optimisation step
$t$ of the continuation as
\[
\lambda_{\mathrm{ASL}}(t)=\lambda_{\mathrm{end}}+
\frac{\lambda_{\mathrm{start}}-\lambda_{\mathrm{end}}}{2}
\left[1+\cos\!\left(\pi\min(t/T,1)\right)\right],\qquad T=800,
\]
with $\lambda_{\mathrm{start}}=0.30$ in the tool continuation, $\lambda_{\mathrm{start}}=0.15$
in the expanded-tool continuation, and $\lambda_{\mathrm{end}}=0.05$. Both continuations end
before $t=T$ (after 250 and 608 steps), so the coefficient has not fully decayed to
$\lambda_{\mathrm{end}}$ when the final model is taken. The composition and head-context
continuations use $\lambda_{\mathrm{ASL}}=0$.

\section{Interpretation of Presence-Token Weighting}
\label{app:weighting}
Consider a binary target with conditional positive probability $\pi^\ast\in(0,1)$.
For a freely optimised probability $\pi$, positive weight $w>0$ gives
\[
\ell_w(\pi)=-w\pi^\ast\log\pi-(1-\pi^\ast)\log(1-\pi).
\]
Differentiation and strict convexity give the unique optimum
\begin{equation}
\tilde\pi=\frac{w\pi^\ast}{w\pi^\ast+1-\pi^\ast},
\qquad
\operatorname{logit}\tilde\pi=\operatorname{logit}\pi^\ast+\log w.
\label{eq:shift}
\end{equation}
Thus $\tilde\pi>1/2$ if and only if $\pi^\ast>1/(1+w)$.
For $w=6$, this idealised boundary is $1/7$.

The argument concerns a population optimum in an unconstrained binary problem.
An autoregressive decoder shares parameters across images, tokens, and tasks; its
optimisation need not realise this mapping. It therefore does not imply unchanged decoder
AUROC, a prescribed clinical operating point, or calibrated output probabilities.
Rank invariance for a head requires that every component affecting its scores be fixed,
including the spatial merger used in Eq.~\textup{(\ref{eq:fused})}.

\section{LLM-JSON and MLD Discrimination}
\label{app:auc}

This appendix gives the complete per-row comparison behind main-paper
Section~\ref{sec:res-scores}, which asks whether the dedicated multi-label head (MLD) ranks films
by finding presence better than the decoder's own structured output. LLM-JSON scores each
source finding by the presence probability, computed from token log-probabilities, that the
decoder assigns in its own JSON classification; MLD scores it by the matching output of the
multi-label head computed from the same image. Both scores come from an intermediate
Stage-3 checkpoint: the model after the composition continuation and before the
head-context and tool continuations (Appendix~\ref{app:training}). The head-only
operating-point and calibration analyses of the main paper instead use the head of the
final model, after the expanded-tool continuation, on a different finding set; the macro
AUROC reported there (0.887 over 32 thresholded findings) is therefore not directly
comparable with the MLD means below.

A source row is a key of the decoder's JSON classification. Its positives are counted from
report-derived reference tags matched to that row, not from the 69 labels used to sample the
benchmark (Appendix~\ref{app:benchmark}), so the benchmark's 100-positive floor does not
apply and some rows have fewer than 100 positives. A source row is scored for LLM-JSON only
if the decoder emits it for at least 95\% of films and it has at least 10 positive
references. Every row is evaluated on all 31,000 films; a film on which the decoder does not
emit a row receives the minimum presence probability (zero) for that row. On this basis, 89
source rows are scored for LLM-JSON, and the 49 with a head counterpart form the paired
comparison. Of these 49, 41 are emitted for every film; the least frequently emitted,
Kerley B lines, is emitted for 30,016 films (96.8\%).

Over the 49 paired rows, the unweighted mean AUROC is 0.881 for LLM-JSON and 0.893 for
MLD; over all 89 scored rows, the LLM-JSON mean is 0.876. Restricted to the 11 paired rows
with at least 2,000 positives, the means are 0.861 and 0.872, so the head's margin is of
similar size (about 0.01) among the best-supported rows. MLD has the higher unrounded AUROC
on 40 of the 49 rows; at three decimals, MLD is higher on 38 rows, LLM-JSON on eight, and
three tie. The largest LLM-JSON advantages are for pericardial effusion ($+0.029$), kyphosis
($+0.026$), and mediastinal mass ($+0.023$); the largest MLD advantages are for lordosis
abnormalities ($-0.077$), pulmonary venous hypertension ($-0.075$), and solitary pulmonary
nodule ($-0.043$). Four of these six rows have fewer than 250 positives (35 for lordosis
abnormalities and 36 for pericardial effusion), so the extremes of the distribution are its
least stable estimates. Both interfaces therefore carry finding-specific signal, and the
head's advantage is small but consistent across rows rather than driven by a few findings.
Neither row set coincides with the 32 thresholded findings of the head operating-point analysis.

The source rows \emph{effusion} and \emph{pleural effusion} are separate keys in the
decoder's JSON. Both are scored against the same reference label and the same head output,
so they share positive support (6,146) and MLD AUROC (0.958) but differ in LLM-JSON AUROC
(0.925 and 0.956). We keep them as separate source rows rather than merging them: the
difference shows that the decoder's presence score depends on which near-synonymous key is
read. Consequently, the table should not be interpreted as 49 independent, harmonised
ontology concepts.

$\Delta$ is computed from the unrounded AUROCs, so it can differ by 0.001 from the
difference of the displayed values, and a row whose displayed AUROCs tie can carry a
non-zero $\Delta$. Unrounded AUROCs and the number of films on which the decoder emitted
each row are part of the planned evaluation release (Appendix~\ref{sec:release}). These are
point estimates: we report no confidence intervals, significance tests, or ROC curves for
this comparison, and row-level differences should be read descriptively.

\small
\begin{longtable}{@{}p{6.0cm}rrrr@{}}
\caption{\textbf{Complete LLM-JSON and MLD AUROC comparison on the 31,000-film cohort} (intermediate Stage-3 checkpoint). $\Delta$ is
LLM-JSON AUROC minus MLD AUROC, computed before rounding. Positive values favour LLM-JSON.
Bold marks the higher AUROC in each row, including ties.}\label{tab:auc-full}\\
\toprule\rowcolor{tablehead} \textbf{Source finding} & \textbf{$n^+$} & \textbf{LLM-JSON} & \textbf{MLD} & \textbf{$\Delta$} \\\midrule\endfirsthead
\multicolumn{5}{l}{\textit{Table~\ref{tab:auc-full}, continued}}\\
\toprule\rowcolor{tablehead} \textbf{Source finding} & \textbf{$n^+$} & \textbf{LLM-JSON} & \textbf{MLD} & \textbf{$\Delta$} \\\midrule\endhead
\midrule\multicolumn{5}{r}{\textit{Continued on next page}}\\\endfoot
\bottomrule\endlastfoot
Atelectasis & 8,212 & 0.839 & \textbf{0.852} & $-$0.012 \\
Calcification & 7,140 & 0.849 & \textbf{0.852} & $-$0.003 \\
Effusion & 6,146 & 0.925 & \textbf{0.958} & $-$0.033 \\
Pleural effusion & 6,146 & 0.956 & \textbf{0.958} & $-$0.002 \\
Cardiomegaly & 4,731 & 0.908 & \textbf{0.917} & $-$0.009 \\
Fibrosis & 3,998 & 0.820 & \textbf{0.844} & $-$0.024 \\
Pneumonia & 3,936 & 0.816 & \textbf{0.824} & $-$0.008 \\
Interstitial lung disease pattern & 2,986 & 0.795 & \textbf{0.825} & $-$0.030 \\
Pleural thickening & 2,238 & 0.870 & \textbf{0.874} & $-$0.003 \\
Consolidation & 2,187 & 0.845 & \textbf{0.848} & $-$0.003 \\
Nodules & 2,153 & \textbf{0.851} & 0.837 & +0.013 \\
COPD & 1,931 & 0.861 & \textbf{0.871} & $-$0.009 \\
Hyperinflation & 1,899 & 0.854 & \textbf{0.861} & $-$0.007 \\
Pulmonary vascular congestion & 1,763 & 0.878 & \textbf{0.896} & $-$0.018 \\
Granuloma & 1,687 & 0.905 & \textbf{0.919} & $-$0.015 \\
Scoliosis & 1,643 & 0.927 & \textbf{0.930} & $-$0.003 \\
Pulmonary edema & 1,628 & 0.900 & \textbf{0.922} & $-$0.022 \\
Pneumothorax & 1,602 & \textbf{0.981} & 0.980 & +0.002 \\
Diaphragm elevation & 1,543 & 0.933 & \textbf{0.935} & $-$0.002 \\
Perihilar opacities & 1,516 & 0.852 & \textbf{0.875} & $-$0.023 \\
Rib fractures & 1,510 & 0.842 & \textbf{0.845} & $-$0.002 \\
Healed rib fracture & 1,031 & \textbf{0.931} & 0.915 & +0.016 \\
Bronchitis & 840 & 0.778 & \textbf{0.790} & $-$0.012 \\
Lung mass & 833 & 0.921 & \textbf{0.934} & $-$0.013 \\
Solitary pulmonary nodule & 819 & 0.828 & \textbf{0.871} & $-$0.043 \\
Emphysema & 818 & 0.896 & \textbf{0.905} & $-$0.009 \\
Cancer & 708 & 0.911 & \textbf{0.927} & $-$0.016 \\
Diaphragmatic hernia & 698 & \textbf{0.977} & 0.974 & +0.003 \\
Hilar enlargement & 687 & 0.866 & \textbf{0.880} & $-$0.014 \\
Kyphosis & 656 & \textbf{0.875} & 0.849 & +0.026 \\
Soft tissue swelling & 557 & \textbf{0.954} & \textbf{0.954} & $-$0.000 \\
Chest wall deformity & 545 & 0.821 & \textbf{0.853} & $-$0.032 \\
Hilar lymphadenopathy & 490 & 0.905 & \textbf{0.922} & $-$0.017 \\
Calcified nodules & 398 & 0.901 & \textbf{0.922} & $-$0.021 \\
Clavicle fracture & 386 & 0.952 & \textbf{0.958} & $-$0.006 \\
Mediastinal widening & 341 & 0.875 & \textbf{0.876} & $-$0.001 \\
Aortic aneurysm & 275 & 0.839 & \textbf{0.876} & $-$0.037 \\
Diffused nodules & 245 & 0.882 & \textbf{0.899} & $-$0.017 \\
Mediastinal mass & 244 & \textbf{0.922} & 0.899 & +0.023 \\
Cavitary nodule & 224 & \textbf{0.914} & \textbf{0.914} & $-$0.001 \\
Pulmonary venous hypertension & 181 & 0.862 & \textbf{0.936} & $-$0.075 \\
Ground glass nodule & 126 & 0.778 & \textbf{0.809} & $-$0.031 \\
Pulmonary hypertension & 124 & 0.786 & \textbf{0.799} & $-$0.013 \\
MPA dilation & 116 & 0.904 & \textbf{0.914} & $-$0.009 \\
Hemothorax & 51 & \textbf{0.941} & \textbf{0.941} & +0.001 \\
Kerley B lines & 42 & 0.901 & \textbf{0.936} & $-$0.034 \\
Pericardial effusion & 36 & \textbf{0.897} & 0.868 & +0.029 \\
Lordosis abnormalities & 35 & 0.761 & \textbf{0.837} & $-$0.077 \\
Empyema & 24 & \textbf{0.969} & 0.960 & +0.008 \\
\end{longtable}
\normalsize

\section{Supplementary Retrospective Results}
\label{app:detailed}
This appendix reports supplementary results, each with the number of films that contribute to
it; all use the 31,000-film benchmark except the localisation sweep (Table~\ref{tab:bboxsweep}),
which uses the 50,302-image localisation cohort. The composition study evaluated 29 configurations
of the final model on 10,000 images; Tables~\ref{tab:ablation}, \ref{tab:composition},
and~\ref{tab:toolchains} report the 2,363 of these that belong to the 31,000-film cohort,
whereas the per-label tables use the full 31,000-film cohort. In the composition tables,
each configuration is compared with routed classification-to-FIR by the paired CheXbert
micro-F1 difference on films for which both produced a report; contrasts between
ontology-report variants quoted in the text use routed ontology reporting as the
reference. Table means are conditional on available outputs, so paired differences need
not equal differences between marginal means, and paired counts can be smaller than the
marginal $N_r$. The composition sweep is exploratory, and its intervals are not adjusted
for multiplicity. Bold marks the best displayed metric within a comparison, including
ties: higher CheXbert, but lower computation time. Counts and paired differences are not
ranked; emphasis does not imply significance.

\subsection{Head-context ablations}
These ablations ask whether supplying the head's predicted findings to the decoder (the
routed prior) changes report content when the reporting path is otherwise fixed.
\begin{table}[htbp]\centering\small\setlength{\tabcolsep}{3pt}
\caption{\textbf{Six head-context ablations.}}
\label{tab:ablation}
\begin{tabularx}{\textwidth}{@{}Xrcc@{}}\toprule\rowcolor{tablehead} \textbf{Configuration} & \textbf{$N_r$} & \textbf{CheXbert} & \textbf{$\Delta$ vs reference [95\% CI]} \\ \midrule
FIR, routed prior + recovery & 2,363 & 0.516 & $-$0.022 [$-$0.032, $-$0.012]\\
FIR, no prior, forced JSON & 2,318 & 0.386 & $-$0.151 [$-$0.167, $-$0.137]\\
Classification $\to$ FIR, routed & 2,363 & 0.538 & Reference\\
Classification $\to$ FIR, no prior & 2,363 & \textbf{0.539} & +0.001 [$-$0.009, +0.011]\\
Ontology, routed prior & 2,311 & 0.516 & $-$0.020 [$-$0.029, $-$0.011]\\
Ontology, no prior & 2,322 & 0.513 & $-$0.027 [$-$0.038, $-$0.016]\\
\bottomrule\end{tabularx}
\par\vspace{5pt}
\begin{minipage}{\textwidth}\footnotesize\raggedright
$N_r$ is the number of extractable reports among the 2,363 composition-study films that belong to the 31,000-film cohort. $\Delta$ is the paired CheXbert micro-F1 difference from routed classification-to-FIR on shared films, with an unadjusted film-bootstrap 95\% CI. Direct-FIR arms also differ in recovery/prefix handling and do not isolate the prior effect.
\end{minipage}

\end{table}

Removing the prior in classification-to-FIR changes CheXbert-F1 by $+0.001$
[$-0.009$, $+0.011$] over 2,363 paired reports; on all 10,000 images this comparison was
$+0.009$ [0.004, 0.014], so the subset neither confirms nor excludes that gain. In ontology
reporting, the no-prior minus prior difference is $-0.005$ [$-0.017$, $+0.006$] over 2,270
pairs. Where the prior can be isolated, its effect on CheXbert agreement is therefore not
detectable on this subset. The two direct-FIR arms also differ in decoding prefix: the
no-prior arm begins with a forced JSON prefix, whereas the arm with the prior uses the
recovery procedure. The difference between their marginal CheXbert values (0.516 versus
0.386 in Table~\ref{tab:ablation}) therefore cannot be attributed to the prior.

\subsection{Report-composition variants}
These variants ask whether an explicit intermediate step (classification, report
sections, or verification) or a forced output format changes report agreement and the
fraction of films with an extractable report.
\begin{table}[htbp]\centering\small\setlength{\tabcolsep}{3pt}
\caption{\textbf{Fourteen additional report-composition configurations.}}
\label{tab:composition}
\begin{tabularx}{\textwidth}{@{}Xrcc@{}}\toprule\rowcolor{tablehead} \textbf{Configuration} & \textbf{$N_r$} & \textbf{CheXbert} & \textbf{$\Delta$ vs reference [95\% CI]} \\ \midrule
FIR, head-only, free run & 1,928 & 0.536 & $-$0.006 [$-$0.016, +0.004]\\
Classification $\to$ FIR, head-only & 2,359 & 0.533 & $-$0.005 [$-$0.011, +0.002]\\
Ontology, head-only & 2,316 & 0.518 & $-$0.019 [$-$0.028, $-$0.010]\\
Ontology, routed, forced JSON & 2,265 & 0.424 & $-$0.115 [$-$0.128, $-$0.100]\\
Classification $\to$ ontology, routed & 2,363 & 0.521 & $-$0.018 [$-$0.025, $-$0.010]\\
Classification $\to$ ontology, head-only & 2,359 & 0.521 & $-$0.017 [$-$0.025, $-$0.009]\\
Classification $\to$ ontology, head-only, forced & 2,363 & 0.520 & $-$0.018 [$-$0.027, $-$0.010]\\
Classification $\to$ FIR $\to$ verification & 1,076 & 0.459 & $-$0.005 [$-$0.016, +0.005]\\
Classification $\to$ report sections, head-only & 2,361 & \textbf{0.537} & $-$0.001 [$-$0.008, +0.006]\\
FIR, routed, forced JSON & 2,279 & 0.425 & $-$0.114 [$-$0.128, $-$0.100]\\
FIR, head-only, forced JSON & 2,278 & 0.428 & $-$0.110 [$-$0.124, $-$0.097]\\
FIR, head-only, free run + recovery & 2,357 & 0.513 & $-$0.025 [$-$0.036, $-$0.015]\\
Ontology, head-only, forced JSON & 2,273 & 0.434 & $-$0.104 [$-$0.118, $-$0.091]\\
FIR, routed, forced JSON + tool cue & 2,280 & 0.424 & $-$0.115 [$-$0.129, $-$0.102]\\
\bottomrule\end{tabularx}
\par\vspace{5pt}
\begin{minipage}{\textwidth}\footnotesize\raggedright
$N_r$ is the number of extractable reports among the 2,363 composition-study films that belong to the 31,000-film cohort. $\Delta$ is the paired CheXbert micro-F1 difference from routed classification-to-FIR on shared films, with an unadjusted film-bootstrap 95\% CI. $N_r$ counts extractable reports, not strict validity of the entire generation.
\end{minipage}

\end{table}

Classification-to-ontology with routed context yields 2,363 extractable reports,
compared with 2,311 for the direct ontology path; its paired CheXbert difference from
direct ontology reporting is $+0.003$ [$-0.007$, $+0.012$] over 2,311 pairs. Head-only and
routed ontology paths differ by $+0.000$ [$-0.007$, $+0.007$] over 2,275 pairs. Neither
comparison establishes clinical equivalence. Head-only classification-to-FIR yields 2,359
reports, compared with 1,928 (81.6\%) for head-only free-running FIR; the verification
variant yields 1,076 (45.5\%). An intermediate classification turn thus mainly improves
the reliability of report extraction rather than report agreement.

Forcing the routed ontology path to begin with report JSON lowers CheXbert-F1 by 0.096
[0.082, 0.111] relative to routed ontology over 2,213 pairs, and the three forced-JSON FIR
variants in Table~\ref{tab:composition} are 0.110--0.115 below routed classification-to-FIR.
Together with the no-prior forced-JSON FIR arm of Table~\ref{tab:ablation} ($-0.151$), the
six direct-path arms with a forced JSON prefix are the six largest losses in the study,
0.104--0.151 below the reference. The forced-JSON FIR variant with a tool cue uses the
no-prior forced prefix with the routed verdict added, so it is distinct from the direct FIR
path with recovery; both forced routed FIR variants still leave some films without an
extractable report (2,279 and 2,280 of 2,363).

\subsection{Tool-chain configurations}
Tool chains ask whether intermediate knowledge generated by the model itself improves the
final report.
\begin{table}[htbp]\centering\small\setlength{\tabcolsep}{3pt}
\caption{\textbf{Nine self-executed tool-chain configurations.}}
\label{tab:toolchains}
\begin{tabularx}{\textwidth}{@{}Xrccr@{}}\toprule\rowcolor{tablehead} \textbf{Configuration} & \textbf{$N_r$} & \textbf{CheXbert} & \textbf{$\Delta$ vs reference [95\% CI]} & \textbf{s / film / GPU} \\ \midrule
Finding chain, at most three findings & 2,346 & 0.500 & $-$0.038 [$-$0.048, $-$0.028] & 2.38\\
Finding chain, all head-positive findings & 2,298 & 0.500 & $-$0.038 [$-$0.048, $-$0.027] & 3.28\\
Specialist + finding chain & 2,294 & 0.465 & $-$0.074 [$-$0.085, $-$0.063] & 1.79\\
Specialist assessments & 2,326 & 0.457 & $-$0.081 [$-$0.092, $-$0.070] & 0.59\\
Knowledge-oriented chain & 2,318 & \textbf{0.517} & $-$0.022 [$-$0.033, $-$0.011] & 1.05\\
Section-wise chain & 2,362 & 0.509 & $-$0.029 [$-$0.041, $-$0.017] & 0.81\\
Graph-first chain & 2,363 & 0.504 & $-$0.034 [$-$0.046, $-$0.022] & 0.51\\
All 87 tools, head context & 1,893 & 0.515 & $-$0.021 [$-$0.033, $-$0.008] & 0.32\\
All 87 tools, no head context & 2,315 & \textbf{0.517} & $-$0.022 [$-$0.034, $-$0.010] & \textbf{0.25}\\
\bottomrule\end{tabularx}
\par\vspace{5pt}
\begin{minipage}{\textwidth}\footnotesize\raggedright
$N_r$ is the number of extractable reports among the 2,363 composition-study films that belong to the 31,000-film cohort. $\Delta$ is the paired CheXbert micro-F1 difference from routed classification-to-FIR on shared films, with an unadjusted film-bootstrap 95\% CI. Time is the amortised generation time in seconds per film per GPU, measured on the full 10,000-image composition study and excluding construction of the head context; lower is better.
\end{minipage}

\end{table}

The finding chain requests detection, localisation, and attributed records, followed
by prominence ranking, a full report, and verification. Its expanded version applies
the finding-level operations to every head-positive label. The specialist chain
requests system-specific assessments, whereas the combined chain includes both
specialist and finding-level operations. The knowledge-oriented chain requests eight
responses for a lead finding: definition, ontology category, related findings,
prevalence, threshold, guideline snippet, CT recommendation, and follow-up interval.
The section-wise chain requests an intermediate diagnostic scaffold and separate
report sections before composition. The graph-first chain requests scene and
knowledge graphs followed by a confidence report.

No tool chain exceeds routed classification-to-FIR. The paired CheXbert difference is
$-0.022$ [$-0.033$, $-0.011$] for the knowledge-oriented chain, $-0.038$ [$-0.048$,
$-0.028$] for the at-most-three-finding chain, $-0.029$ [$-0.041$, $-0.017$] for the
section-wise chain, and $-0.081$ [$-0.092$, $-0.070$] for specialist assessments.
Extending the finding chain to all head-positive findings leaves CheXbert unchanged
(0.500) while generation cost, timed on the full 10,000-image study, rises from 2.38 to
3.28 seconds per film per GPU. With head context, the 87-tool variant yields 1,893
extractable reports, compared with 2,315 without. Each intermediate response is generated
by the same model; none of these tool names establishes independent retrieval, image
verification, or execution of a symbolic solver. Within this design, self-generated
intermediate knowledge does not improve agreement with the reference, and expanding a chain
raises its cost without changing that agreement.

\subsection{External open models}
The open models are UniRG-CXR, CheXOne, and three MedGemma variants (4B, 1.5-4B, and 27B)
\citep{supp:unirg,supp:chexone,supp:medgemma,supp:medgemma15}. Each was served with vLLM and prompted once per
film for a FINDINGS section, with an 896-pixel JPEG, temperature 0, and 380 output tokens.
Their reports cover 30,607 of the 31,000 films and are scored with the same report
normaliser, CheXbert labeller, and film-level bootstrap as every other system. Main-paper
Table~\ref{tab:opensource} compares their aggregate scores with our three paths;
Table~\ref{tab:open-per-label} gives per-label CheXbert F1 against our classification-to-FIR
path. Model names refer to public model-hub releases rather than immutable checkpoint
identifiers, and the prompt differs from that of the closed-source comparison.

\begin{table}[htbp]\centering\small\setlength{\tabcolsep}{5pt}
\caption{\textbf{CheXbert F1 by label: our classification-to-FIR path and the five open models.}}
\label{tab:open-per-label}
\begin{tabularx}{\textwidth}{@{}Xrrrrrrr@{}}\toprule\rowcolor{tablehead} \textbf{Label} & \textbf{Support} & \textbf{Ours} & \textbf{UniRG} & \textbf{CheXOne} & \textbf{MG-4B} & \textbf{MG-1.5} & \textbf{MG-27B} \\\midrule
Lung opacity & 12,373 & 0.555 & 0.514 & \textbf{0.597} & 0.445 & 0.281 & 0.435\\
Support devices & 8,401 & \textbf{0.781} & 0.775 & 0.763 & 0.716 & 0.734 & 0.600\\
Atelectasis & 7,833 & \textbf{0.614} & 0.498 & 0.316 & 0.256 & 0.348 & 0.369\\
Pleural effusion & 5,938 & \textbf{0.731} & 0.714 & 0.691 & 0.630 & 0.652 & 0.531\\
Cardiomegaly & 5,702 & \textbf{0.563} & 0.435 & 0.422 & 0.484 & 0.459 & 0.418\\
Enlarged cardiomediastinum & 3,679 & 0.074 & 0.090 & 0.021 & \textbf{0.113} & 0.020 & 0.083\\
Pneumonia & 3,144 & \textbf{0.347} & 0.276 & 0.001 & 0.244 & 0.160 & 0.259\\
Lung lesion & 3,061 & \textbf{0.358} & 0.224 & 0.137 & 0.194 & 0.203 & 0.233\\
Consolidation & 2,872 & \textbf{0.249} & 0.114 & 0.007 & 0.161 & 0.108 & 0.177\\
Pleural other & 2,718 & \textbf{0.320} & 0.037 & 0.028 & 0.048 & 0.053 & 0.144\\
Fracture & 2,670 & \textbf{0.458} & 0.242 & 0.030 & 0.078 & 0.056 & 0.062\\
Edema & 2,102 & 0.329 & 0.365 & \textbf{0.395} & 0.343 & 0.376 & 0.290\\
Pneumothorax & 1,658 & \textbf{0.695} & 0.603 & 0.528 & 0.144 & 0.267 & 0.268\\
No finding & 380 & 0.070 & 0.069 & \textbf{0.075} & 0.044 & 0.040 & 0.044\\
\bottomrule\end{tabularx}
\par\vspace{5pt}
\begin{minipage}{\textwidth}\footnotesize\raggedright
Support is the reference positive count on the 31,000-film cohort; rows are ordered by support.
Bold marks each row's highest F1.
\end{minipage}

\end{table}

Our classification-to-FIR path has the highest F1 on ten of the fourteen labels in
Table~\ref{tab:open-per-label}, with the widest margins on fracture (0.458 versus at most
0.242), pleural other (0.320 versus 0.144), and lung lesion (0.358 versus 0.233). CheXOne
is higher on lung opacity (0.597) and edema (0.395); on edema, four of the five open
models exceed our path. MedGemma-4B leads on enlarged cardiomediastinum (0.113), and
CheXOne's F1 is near zero for pneumonia (0.001) and consolidation (0.007). The No Finding
label has only 380 reference positives, so its F1 is unstable here and in
Table~\ref{tab:closed-per-label}.

\subsection{Closed-source models}
\label{app:closedmodels}
We evaluated four closed-source models on the same 31,000 films as our three reporting
paths and the open models, against the same reference reports, with the same report
normaliser, CheXbert labeller, and film-level bootstrap (main-paper
Section~\ref{sec:evaluation}). Each model received one radiograph and one fixed
instruction, with no indication, view metadata, prior study, or exemplar. The instruction
was selected on a separate 149-image development split and includes guards against
reporting ECG leads and inventing prior-study comparisons. Images were converted to RGB,
downscaled to a longest side of 1,536 pixels, and sent as JPEG through a common API gateway.
Models were queried through the identifiers \texttt{openai/gpt-6-astra},
\texttt{google/gemini-3.1-pro-preview}, \texttt{anthropic/claude-opus-5.5}, and
\texttt{deepseek/deepseek-v4.1-flash}; these are provider aliases rather than immutable
model versions. Decoding used temperature 0 where the provider accepted it; the GPT model
rejects an explicit temperature, so its provider default applies. GPT-6 Astra, Gemini 3.1
Pro, and Claude Opus 5.5 returned a report for all 31,000 films; DeepSeek v4.1 Flash
returned no report for two films and has 30,998. Our three paths are evaluated on reports
that the final model generated for the same films from the radiograph alone. Paired
micro-F1 differences from GPT-6 Astra, computed on the films both systems reported, are in
main-paper Table~\ref{tab:closedsource}. Support in the per-label tables counts reference
positives over all 31,000 films; each system's F1 uses the films for which it produced a
report.

\begin{table}[htbp]\centering\small\setlength{\tabcolsep}{5pt}
\caption{\textbf{CheXbert F1 by label: our classification-to-FIR path and the four closed-source/API models.}}
\label{tab:closed-per-label}
\begin{tabularx}{\textwidth}{@{}Xrrrrrr@{}}\toprule\rowcolor{tablehead} \textbf{Label} & \textbf{Support} & \textbf{Ours} & \textbf{GPT-6} & \textbf{Gemini} & \textbf{Claude} & \textbf{DeepSeek} \\\midrule
Lung opacity & 12,373 & 0.555 & \textbf{0.602} & 0.518 & 0.576 & 0.498\\
Support devices & 8,401 & \textbf{0.781} & 0.772 & 0.720 & 0.605 & 0.608\\
Atelectasis & 7,833 & \textbf{0.614} & 0.577 & 0.456 & 0.484 & 0.271\\
Pleural effusion & 5,938 & \textbf{0.731} & 0.716 & 0.570 & 0.494 & 0.423\\
Cardiomegaly & 5,702 & 0.563 & \textbf{0.573} & 0.445 & 0.373 & 0.278\\
Enlarged cardiomediastinum & 3,679 & 0.074 & 0.091 & \textbf{0.214} & 0.081 & 0.146\\
Pneumonia & 3,144 & \textbf{0.347} & 0.317 & 0.245 & 0.212 & 0.143\\
Lung lesion & 3,061 & \textbf{0.358} & 0.334 & 0.182 & 0.192 & 0.119\\
Consolidation & 2,872 & \textbf{0.249} & 0.217 & 0.236 & 0.225 & 0.197\\
Pleural other & 2,718 & 0.320 & \textbf{0.323} & 0.109 & 0.170 & 0.031\\
Fracture & 2,670 & \textbf{0.458} & 0.382 & 0.031 & 0.055 & 0.036\\
Edema & 2,102 & 0.329 & \textbf{0.408} & 0.272 & 0.286 & 0.207\\
Pneumothorax & 1,658 & \textbf{0.695} & 0.559 & 0.179 & 0.165 & 0.006\\
No finding & 380 & 0.070 & \textbf{0.107} & 0.047 & 0.066 & 0.032\\
\bottomrule\end{tabularx}
\par\vspace{5pt}
\begin{minipage}{\textwidth}\footnotesize\raggedright
Support is the reference positive count on the 31,000-film cohort; rows are ordered by support.
Bold marks each row's highest F1.
\end{minipage}

\end{table}

Our classification-to-FIR path has the highest F1 on eight of the fourteen labels in
Table~\ref{tab:closed-per-label}. It leads every closed model on pneumothorax (0.695
versus at most 0.559), fracture (0.458 versus 0.382), atelectasis (0.614 versus 0.577),
and lung lesion (0.358 versus 0.334). It is below GPT-6 Astra on lung opacity (0.555
versus 0.602) and edema (0.329 versus 0.408). Enlarged cardiomediastinum is weak for all
five systems and weakest for ours (0.074); Gemini 3.1 Pro scores highest on it (0.214).
Among the closed models alone, GPT-6 Astra has the highest F1 on twelve of the fourteen
labels, and Gemini leads on enlarged cardiomediastinum and consolidation. Fracture and
pneumothorax separate GPT-6 Astra most clearly from the other three, which reach at most
0.055 on fracture and 0.179 on pneumothorax. The unweighted mean of each column
reproduces that system's macro-F1 in Table~\ref{tab:closedsource} after rounding.

This is not a zero-shot comparison for our model: its training corpus includes other
films from the purchased collections used in this study, whereas the closed models receive the cohort
zero-shot. Excluding the 257 films that share a study with a training image changes
micro-F1 by at most 0.001 for any of our paths and for GPT-6 Astra
(Appendix~\ref{app:separation}). Prompts and image preprocessing differ between the three
groups of models.

\FloatBarrier

\subsection{Localisation operating-point sweep}
\begin{table}[htbp]\centering\small\setlength{\tabcolsep}{5pt}
\caption{\textbf{Localisation under different querying policies.}}
\label{tab:bboxsweep}
\begin{tabularx}{\textwidth}{@{}Xrrrrr@{}}\toprule\rowcolor{tablehead} \textbf{Configuration} & \textbf{IoU} & \textbf{F1} & \textbf{Precision} & \textbf{Recall} & \textbf{Macro-F1} \\\midrule
Bare single pass & \textbf{0.587} & \textbf{0.297} & \textbf{0.471} & 0.217 & \textbf{0.203}\\
Composition, offset $+0.10$ & 0.579 & 0.293 & 0.293 & 0.292 & 0.176\\
Composition, Youden threshold & 0.572 & 0.252 & 0.181 & 0.419 & 0.141\\
Composition, offset $-0.10$ & 0.564 & 0.177 & 0.108 & \textbf{0.484} & 0.119\\\bottomrule
\end{tabularx}
\par\vspace{5pt}
\begin{minipage}{\textwidth}\footnotesize\raggedright
Evaluation uses all 50,302 images, including negatives. IoU is averaged over
matched boxes; detection precision, recall, and F1 use an IoU threshold of 0.5
and include unmatched boxes. Offsets are relative to the head's raw-score
Youden threshold. The reference boxes are mask-derived. Bold marks each metric's maximum.
\end{minipage}

\end{table}

Table~\ref{tab:bboxsweep} shows how the composition threshold trades precision for recall.

Lowering the threshold offset to $-0.10$ raises recall from 0.217 for the bare single pass
to 0.484, approximately a 2.2-fold increase, while precision falls from 0.471 to 0.108 and
F1 from 0.297 to 0.177. Results at the Youden threshold lie between those at the two
offsets (recall 0.419, precision 0.181, F1 0.252), and no composition setting exceeds the
single-pass F1; the $+0.10$ offset comes closest (0.293). Macro-F1 falls from 0.203 for the
single pass through 0.176 and 0.141 to 0.119 as the threshold is lowered, whereas mean IoU
over matched boxes changes little (0.587 to 0.564), so additional queries mainly add
unmatched predictions rather than degrading the boxes that do match.

\FloatBarrier
\section{A Worked Classification-to-Report Example}
\label{app:walk}
\begin{figure}[t]\centering
\includegraphics[width=0.46\columnwidth]{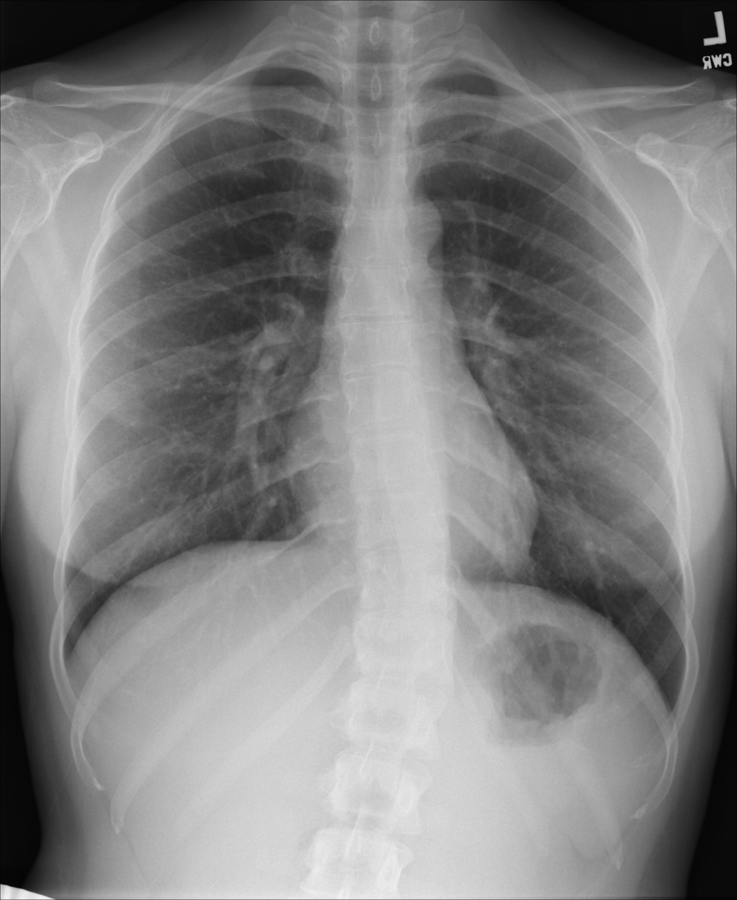}
\caption{\textbf{Input radiograph for the worked example.} Frontal view, de-identified; only a laterality marker is present.
The thoracolumbar curvature described by both the model and the reference is visible.}
\label{fig:walkimg}
\end{figure}

This appendix traces the routed classification-to-FIR path, in which the head verdict is
injected as a prior, on one de-identified film from the purchased data in the
evaluation pool (Figure~\ref{fig:walkimg}). The example illustrates how the decoder revises
its context, how the parser tolerates schema errors, and which errors a 14-label metric
cannot detect; it was not selected to demonstrate clinical correctness. All prompts and outputs below are
reproduced verbatim from the final model, served with SGLang and decoded greedily
(temperature $0$, top-$k$ $1$, top-$p$ $1.0$, repetition penalty $1.0$, at most $4{,}000$
new tokens, $16$k-token context; system prompt \emph{``You are a helpful medical
assistant.''}).

\subsection*{Step 0 --- screening decision from the fused head}
A single encoder-plus-head pass (\S\ref{sec:head}) yields 132 raw sigmoid scores. Each of
the 32 findings with a fixed operating threshold (\S\ref{sec:cohorts}) is decided by applying
that threshold to its estimator: the head score for 25 findings, and the mean of the head
and decoder-presence scores for the other seven. Findings without a threshold cannot enter
the verdict. Positive decisions are serialised as the screening context.
Table~\ref{tab:walkhead} shows the ten highest head scores for this film and the resulting
present set.

\begin{table}[h!]\centering\small
\caption{\textbf{Raw head scores (top 10), operating points, and the resulting verdict for the example film.}}
\label{tab:walkhead}
\begin{tabular}{@{}lcccl@{}}\toprule\rowcolor{tablehead} \textbf{tag} & \textbf{head score} & \textbf{Youden thr.} & \textbf{estimator} & \textbf{verdict} \\ \midrule
scoliosis & 0.851 & 0.633 & head & \textbf{present}\\
kyphosis & 0.702 & --- & (not thresholded) & not selected\\
normal & 0.699 & --- & (not thresholded) & not selected\\
granuloma & 0.687 & 0.621 & head & \textbf{present}\\
pulmonary\_nodule & 0.665 & 0.390 & mean(head, LM) & absent\\
calcified\_pulmonary\_nodule & 0.654 & --- & (not thresholded) & not selected\\
calcified\_granuloma & 0.650 & --- & (not thresholded) & not selected\\
calcification & 0.642 & 0.696 & head & absent\\
bronchitis & 0.617 & 0.587 & head & \textbf{present}\\
peribronchial\_thickening & 0.604 & --- & (not thresholded) & not selected\\
\bottomrule\end{tabular}
\par\vspace{5pt}
\begin{minipage}{\textwidth}\footnotesize\raggedright
High-score tags without a fitted threshold (e.g.\ \emph{normal}, \emph{kyphosis}) are not selected;
\emph{pulmonary\_nodule} exceeds its threshold on the head alone but its estimator is the head--LM mean,
which fell below $0.39$.
\end{minipage}

\end{table}
\FloatBarrier

\noindent Present set $\hat{y}^{\mathrm{h}}=\{$bronchitis, granuloma, scoliosis$\}$.

\subsection*{Step 1 --- turn 1: full-ontology classification with the prior injected}
The user turn contains the fixed classification prompt, a tool-use cue, and the image. The
head verdict is inserted at the start of the assistant turn as a completed
\texttt{screening\_head} tool call and its response, so the decoder begins generating
\emph{after} it.

\noindent\begin{minipage}{\textwidth}
\begin{lstlisting}[caption={Turn-1 user message (verbatim).},captionpos=t]
Classify the abnormalities in the given chest x-ray as a detailed JSON report. Return a single JSON object with the ontology categories general, lung_cancer, copd, ild, pulmonary_hypertension, edema and other_findings. Under each category, report every finding of that category as an object with the keys presence, size, location and characteristics. Set presence to true when the finding is present in the image and false when it is absent, and report every finding including the absent ones. For an absent finding set size, location and characteristics to null; for a present finding give a very short characterization in each, or null where it does not apply.
Use the available tools and show each step before the final answer.
<image>
\end{lstlisting}
\end{minipage}\par\medskip
\noindent\begin{minipage}{\textwidth}
\begin{lstlisting}[caption={Injected assistant prefix (verbatim): the head verdict as a completed tool call.},captionpos=t]
<think>

</think>

<tool_call>
<function=screening_head>
</function>
</tool_call><tool_response>{"confident": [{"tag": "bronchitis", "prob": 0.9}, {"tag": "granuloma", "prob": 0.9}, {"tag": "scoliosis", "prob": 0.9}], "uncertain": []}</tool_response>
\end{lstlisting}
\end{minipage}\par\medskip

\begin{lstlisting}[caption={Turn-1 output (abridged): the model\textquotesingle s own full-ontology classification. Present entries are shown verbatim; the remaining entries are all \texttt{"presence": false}.},captionpos=t]
{
  "general": {
    "calcification": {"presence": true, "size": "small", "location": "left lung base", "characteristics": "calcified granuloma"},
    "granuloma": {"presence": true, "size": "small", "location": "left lung base", "characteristics": "calcified"},
    "scoliosis": {"presence": true, "size": "mild", "location": "thoracic spine", "characteristics": "dextroscoliosis"},
    "nodules": {"presence": false, "size": null, "location": null, "characteristics": null},
    "solitary_nodules": {"presence": false, "size": null, "location": null, "characteristics": null},
    ... (81 further findings, all "presence": false) ...
  },
  "lung_cancer": { ... }, "copd": { ... }, "ild": { ... }, "pulmonary_hypertension": { ... }, "edema": { ... }, "other_findings": { ... }
}
\end{lstlisting}

\noindent The constant \texttt{prob: 0.9} values above are verdict-encoding placeholders,
not the scores in Table~\ref{tab:walkhead} or calibrated probabilities.
Two observations follow. First, the decoder \emph{revises} the prior rather than echoing it: it
drops \emph{bronchitis} (head $0.617$, just above its $0.587$ threshold) and adds \emph{calcification},
while confirming \emph{granuloma} and \emph{scoliosis}---the behaviour the head-guided stage trains for
(\S\ref{sec:curriculum}). Second, the $11{,}698$-character object contains one syntax slip deep in the
list of absent findings; our parser tolerates it, and the report turn does not depend on the
object being strictly valid JSON.

\subsection*{Step 2 --- turn 2: the report, grounded in turn 1}
The turn-1 output is returned as the assistant message and a second user turn requests the report.

\begin{lstlisting}[caption={Turn-2 user message (verbatim); the conversation carries the turn-1 classification as the preceding assistant turn.},captionpos=t]
Generate the Findings, Impression, and CT / follow-up recommendations for the given chest X-ray.
Use the available tools and show each step before the final answer.
\end{lstlisting}
\noindent\begin{minipage}{\textwidth}
\begin{lstlisting}[caption={Turn-2 output (verbatim): the delivered report.},captionpos=t]
Findings:
* Mild dextroscoliosis of the thoracic spine.
* Small calcified granuloma in the left lung base.

Impression:
No acute cardiopulmonary disease is identified.

Recommendations:
No further imaging recommendations based on current findings.
\end{lstlisting}
\end{minipage}\par\medskip

\subsection*{Step 3 --- comparison with the reference and scoring}
\begin{lstlisting}[caption={Radiologist-authored reference report for the same film (verbatim).},captionpos=t]
XRAY CHEST 2 VIEWS
FRONTAL AND LATERAL CHEST X-RAY

Clinical Indication: V70.3

No comparison studies are available. Cardiomediastinal silhouette and pulmonary vascularity are within normal limits. No airspace consolidations or definite pneumothorax or pleural effusions. Trachea is midline. There is levoscoliosis of the thoracolumbar junction with maximum convexity at the T12-L1 level.

IMPRESSION: No acute cardiopulmonary abnormality. Levoscoliosis at the thoracolumbar junction
\end{lstlisting}

\noindent The texts agree on the broad impression of no acute cardiopulmonary abnormality
but disagree in two important details: the model writes \emph{dextroscoliosis}
where the reference says \emph{levoscoliosis} (a laterality error), and it reports a small calcified
granuloma the reference does not mention. Scoring this film shows the limits of CheXbert
agreement: the CheXbert labeller assigns all fourteen CheXpert conditions ``absent'' to both texts (scoliosis and
granuloma are not CheXpert conditions), so the film contributes true negatives and no TP/FP/FN to
micro-F1, while the laterality discrepancy and the reference-unsupported granuloma are outside the
14-label projection. Detecting such errors requires finding- and attribute-level evaluation
(Appendix~\ref{app:outstanding}). The reference also describes a two-view study, whereas the
model received only the frontal image; an adjudication of unsupported image findings would
need to account for this difference in available views.

\paragraph{Variant without the prior.} The composition study of \S\ref{sec:res-context}
runs exactly this two-turn path with the prefix of Step~1 deleted (the decoder starts at
\texttt{<think></think>} and classifies from the image alone). On the 2,363 composition-study
films that belong to the 31,000-film benchmark, this variant scores $0.539$ CheXbert-F1 versus
$0.538$ with the prior (paired difference $+0.001$ [$-0.009$, $+0.011$]). The subset therefore
neither confirms nor excludes the $+0.009$ [$0.004$, $0.014$] gain from removing the prior
observed on all 10,000 composition-study images.

\section{Metric Definitions and Implementation}
\label{app:metrics}

\subsection{Reference preparation and CheXbert}
Each generated report is paired with the reference report of the same film. Extracting the
report text from a model's output and preparing the reference are separate steps. The
scored text of each of our paths is fixed: for classification-to-FIR and direct FIR it is
the Findings, Impression, and Recommendations text of the FIR turn; for the ontology report
it is the concatenation of the findings list, summary, reasoning, impression, and
recommendation sections, without headings. Ontology texts are therefore substantially
longer than FIR texts, although only their 14-label projection is scored. For every
system, reference and candidate reports then pass through the same report normaliser, which
removes identifiers, administrative and history fields, sign-off blocks, and comparison
phrases while keeping findings and impression text; both texts are then cut to 2,600
characters.

CheXbert scoring uses the released labeller \citep{supp:chexbert}. In each of its 14 output
heads we count classes 1 and 3 (present and uncertain) as positive. This uncertainty
convention affects micro-F1 and is applied identically to candidate and reference.
Micro-F1 pools true positives, false positives, and false negatives over reports and
labels; macro-F1 is the unweighted mean of the 14 per-label F1 values; top-5 micro-F1
pools only cardiomegaly, edema, consolidation, atelectasis, and pleural effusion.

\subsection{CLARE: severity-weighted finding agreement}
CLARE is a supplementary reference-conditioned judge that weights findings by clinical
significance. We define it here for completeness; CLARE results are not reported for the
31,000-film benchmark. For a reference/candidate pair, the judge returns a list of positive
reference findings $\mathcal{F}$ and unsupported candidate findings $\mathcal{U}$.
Each finding receives significance weight
$w(f)\in\{3,2,1\}$ for critical, major, or minor, respectively.
Reference coverage is $a(f)=1$ for covered, $1/2$ for partial, and $0$ for omitted.
Define
\[
V=\sum_{f\in\mathcal{F}}w(f),\qquad
C=\sum_{f\in\mathcal{F}}w(f)a(f),\qquad
U=\sum_{u\in\mathcal{U}}w(u).
\]
The per-report scores are
\begin{equation}
R=\frac{C}{V},\qquad P=\frac{C}{C+U},\qquad
F_1=\frac{2PR}{P+R}.
\label{eq:clare}
\end{equation}
We set $R=1$ if $V=0$, $P=1$ if $C+U=0$, and $F_1=0$ if $P+R=0$. Corpus CLARE-F1 is
the arithmetic mean of report-level F1 values, not a micro-F1 over all extracted findings
and not the harmonic mean of corpus-average precision and recall.

Completeness is the unweighted fraction of reference findings marked covered or partial,
with denominator $\max(1,|\mathcal{F}|)$. Critical-miss rate pools omitted critical
reference findings over all critical reference findings. Critical unsupported assertions
are counted per scored report. Attribute correctness is pooled over covered/partial
reference findings, and negation agreement is one minus the fraction of explicit
reference negations contradicted by the candidate. These are separate outputs;
attribute and negation penalties are not additional terms in Eq.~\eqref{eq:clare}.

CLARE extracts findings in natural language; it is not constrained to the 132 head tags,
so a fixed-ontology score would require an additional canonical mapping and separate
validation. The judge compares texts, not the radiograph, so an unsupported assertion is a
reference-relative discrepancy rather than a confirmed image-level hallucination.

\subsection{Judge configuration}
The judge is an open-weight 27B language model (Qwen3.8-27B), served locally with
temperature 0, explicit thinking disabled, and at most 1,100 output tokens. Before the
judge prompt is constructed, selected formatting is removed and each normalised reference
and candidate is truncated to 2,600 characters.

A response is accepted only when generation ends with a stop condition, the output parses
as strict JSON, and all four required fields are present: \texttt{reference\_findings},
\texttt{negations}, \texttt{unsupported}, and \texttt{action\_equivalence}. Failed cases
are retried up to three times; persistent failures are excluded and counted.

\subsection{Judge validation}
\label{sec:clareval}
We validated the judge with perturbation and repeatability tests (Table~\ref{tab:clareval}).
Identity and shuffled-pair tests check basic behaviour, negation reversal and critical
omission test sensitivity to specific errors, and repeated judgements measure stability.
None of these replaces expert validation. In particular, only 35\% of the 32
critical-omission perturbations are registered as critical misses, which motivates a larger
adjudicated sensitivity analysis.

\begin{table}[htbp]\centering\small
\caption{\textbf{CLARE perturbation and repeatability checks.}}
\label{tab:clareval}
\begin{tabularx}{\textwidth}{@{}lrX@{}}\toprule\rowcolor{tablehead} \textbf{Test} & $\boldsymbol{n}$ & \textbf{Result} \\ \midrule
Identity & 150 & F1, completeness, negation agreement: 1.00\\
Shuffled pairs & 150 & CLARE-F1: 0.084\\
Negation reversal & 77 & Negation agreement: 0.39; F1: 0.75\\
Critical omission & 32 & Completeness: 0.85; critical-miss detection: 0.35\\
Test--retest & 150 & Pearson: 0.987; Spearman: 0.993; mean absolute F1 difference: 0.0073\\
\bottomrule\end{tabularx}
\par\vspace{5pt}
\begin{minipage}{\textwidth}\footnotesize\raggedright
Perturbation subsets differ in size.
The critical-omission result is a limitation of the judge, not evidence that critical
errors are reliably detected.
\end{minipage}

\end{table}

\subsection{Statistical reporting}
Report-level confidence intervals use 2,000 film-level bootstrap resamples; CheXbert
micro-F1 is recomputed from pooled confusion counts within each resample. Paired
comparisons are restricted to the films scored for both systems, which are resampled
jointly, and the relevant aggregate is recomputed for each system within each resample.
Estimates are complete case: films without a report are excluded from that system's
scores, and the scored count $N$ is reported with every result. Complete-case comparisons
do not remove potential selection bias from missing outputs. Intervals are not adjusted
for multiple comparisons, and the 29-configuration composition study is exploratory.
Intervals also treat films as independent; patient-clustered intervals and failure-aware
sensitivity analyses are left to future work (Appendix~\ref{app:outstanding}).

\section{Head Vocabulary and Training Support}\label{app:tables}
Positive study counts for the 132 head classes in the head-training labels (639,134 studies;
mean 3.88 positive classes per study), ordered by count.
\small
\begin{longtable}{@{}rp{10cm}r@{}}
\caption{\textbf{Canonical MLD vocabulary and positive study counts.}
Counts are positive studies in the head-training labels; they describe training support,
not evaluation support.}\label{tab:vocabulary}\\
\toprule\rowcolor{tablehead} \textbf{No.} & \textbf{Canonical tag} & \textbf{Positive studies} \\\midrule\endfirsthead
\multicolumn{3}{l}{\textit{Table~\ref{tab:vocabulary}, continued}}\\
\toprule\rowcolor{tablehead} \textbf{No.} & \textbf{Canonical tag} & \textbf{Positive studies} \\\midrule\endhead
\midrule\multicolumn{3}{r}{\textit{Continued on next page}}\\\endfoot
\bottomrule\endlastfoot
1 & atelectasis & 183,718 \\
2 & pleural\_effusion & 173,385 \\
3 & cardiomegaly & 159,450 \\
4 & opacity & 115,211 \\
5 & pulmonary\_edema & 113,757 \\
6 & consolidation & 107,054 \\
7 & normal & 101,674 \\
8 & low\_lung\_volumes & 70,841 \\
9 & calcification & 67,393 \\
10 & pneumonia & 64,206 \\
11 & degenerative\_changes & 59,565 \\
12 & interstitial\_lung\_disease & 58,284 \\
13 & feeding\_tube & 56,593 \\
14 & endotracheal\_tube & 48,633 \\
15 & catheter & 46,932 \\
16 & artifact & 46,672 \\
17 & pulmonary\_vascular\_congestion & 45,442 \\
18 & central\_venous\_catheter & 44,225 \\
19 & chest\_tube & 41,890 \\
20 & copd & 41,006 \\
21 & picc\_line & 39,215 \\
22 & aortic\_tortuosity & 37,138 \\
23 & surgical\_hardware & 32,687 \\
24 & pneumothorax & 31,924 \\
25 & pulmonary\_nodule & 31,437 \\
26 & sternotomy\_wires & 31,369 \\
27 & fibrosis & 28,810 \\
28 & infiltrate & 28,649 \\
29 & atherosclerosis & 27,856 \\
30 & hyperinflation & 26,306 \\
31 & pacemaker & 26,150 \\
32 & elevated\_diaphragm & 23,908 \\
33 & rib\_fracture & 19,167 \\
34 & perihilar\_opacities & 17,306 \\
35 & pleural\_thickening & 16,803 \\
36 & healed\_rib\_fracture & 16,350 \\
37 & scarring & 15,646 \\
38 & scoliosis & 14,732 \\
39 & granuloma & 13,566 \\
40 & emphysema & 13,034 \\
41 & pulmonary\_hypertension & 12,336 \\
42 & support\_device & 12,164 \\
43 & malignancy & 11,951 \\
44 & basilar\_opacity & 11,470 \\
45 & sternotomy & 11,306 \\
46 & calcified\_pulmonary\_nodule & 11,151 \\
47 & mass & 10,920 \\
48 & tracheostomy\_tube & 10,738 \\
49 & subcutaneous\_emphysema & 10,551 \\
50 & peribronchial\_thickening & 10,423 \\
51 & hilar\_enlargement & 10,276 \\
52 & mediastinal\_widening & 10,135 \\
53 & calcified\_granuloma & 10,041 \\
54 & prosthetic & 9,715 \\
55 & osteopenia & 9,315 \\
56 & cabg & 9,231 \\
57 & retrocardiac\_opacity & 8,828 \\
58 & diaphragmatic\_hernia & 8,439 \\
59 & soft\_tissue\_swelling & 8,064 \\
60 & aspiration & 7,017 \\
61 & hardware\_wire & 6,663 \\
62 & airspace\_opacity & 6,492 \\
63 & kyphosis & 6,476 \\
64 & pulmonary\_artery\_catheter & 5,675 \\
65 & cardiac\_defibrillator & 5,628 \\
66 & solitary\_pulmonary\_nodule & 5,198 \\
67 & port\_catheter & 4,739 \\
68 & chest\_wall\_deformity & 4,722 \\
69 & clavicle\_fracture & 4,329 \\
70 & hilar\_lymphadenopathy & 4,289 \\
71 & mediastinal\_drain & 3,818 \\
72 & aortic\_aneurysm & 3,730 \\
73 & spinal\_hardware & 3,649 \\
74 & mediastinal\_shift & 3,318 \\
75 & heart\_failure & 3,306 \\
76 & mpa\_dilation & 3,197 \\
77 & ground\_glass\_opacities & 3,182 \\
78 & bronchitis & 3,175 \\
79 & diffuse\_pulmonary\_nodules & 2,770 \\
80 & rotation & 2,300 \\
81 & pericardial\_effusion & 2,217 \\
82 & tracheostomy & 2,194 \\
83 & endotracheal\_tube\_removed & 2,188 \\
84 & pneumomediastinum & 2,174 \\
85 & prosthetic\_valve & 2,123 \\
86 & mediastinal\_mass & 2,004 \\
87 & pneumoperitoneum & 1,981 \\
88 & hydropneumothorax & 1,712 \\
89 & dialysis\_catheter & 1,625 \\
90 & tracheal\_shift & 1,589 \\
91 & bronchiectasis & 1,468 \\
92 & postoperative\_changes & 1,396 \\
93 & nipple\_shadows & 1,373 \\
94 & ards & 1,312 \\
95 & aeration & 1,282 \\
96 & epidural\_catheter & 1,212 \\
97 & hemothorax & 1,197 \\
98 & enteric\_tube\_removed & 1,187 \\
99 & aortic\_abnormality & 1,177 \\
100 & pulmonary\_venous\_hypertension & 1,175 \\
101 & cavity & 1,168 \\
102 & respiratory\_failure & 1,091 \\
103 & lymphadenopathy & 1,027 \\
104 & aortic\_ectasia & 978 \\
105 & pleural\_plaque & 953 \\
106 & kerley\_lines & 948 \\
107 & lordosis\_abnormality & 821 \\
108 & orthopedic\_hardware & 749 \\
109 & lesion & 746 \\
110 & ground\_glass\_nodule & 727 \\
111 & pneumonitis & 700 \\
112 & bone\_metastasis & 612 \\
113 & loop\_recorder & 597 \\
114 & cavitary\_nodule & 582 \\
115 & empyema & 581 \\
116 & osseous\_structures & 579 \\
117 & lung\_transplant & 555 \\
118 & metastasis & 546 \\
119 & reactive\_airways\_disease & 529 \\
120 & intubation & 467 \\
121 & fibro\_lesion & 409 \\
122 & aneurysm & 404 \\
123 & fissural\_thickening & 381 \\
124 & lvad & 321 \\
125 & pleural\_calcification & 320 \\
126 & pleural\_scarring & 311 \\
127 & demineralization & 305 \\
128 & end\_of\_the\_vessel & 262 \\
129 & hilar\_mass & 244 \\
130 & compression\_fracture & 234 \\
131 & tented\_diaphragm & 212 \\
132 & lung\_surgery & 210 \\
\end{longtable}
\normalsize

\section{Per-Class Localisation (26 Classes)}
\label{app:loc}
IoU, Dice, F1, and recall at IoU 0.5 on the 50,302-image localisation cohort
(Appendix~\ref{app:loccohort}) under the bare single-pass protocol, ordered by IoU.
GT boxes are reference boxes derived from segmentation masks. IoU and Dice average over
matched boxes; F1 and recall include unmatched predictions and references. Class names are
those of the localisation label set, written out in full; comparison with head classes
requires an explicit mapping. The last two classes score zero on every metric. The macro summaries of
Table~\ref{tab:bboxsweep} use a support-restricted class set and are therefore not the mean of the values listed here.
{\small\renewcommand{\arraystretch}{1.12}\setlength{\extrarowheight}{0pt}
\begin{longtable}{@{}p{4.4cm}rrrrr@{}}
\toprule\rowcolor{tablehead} \textbf{finding} & \textbf{GT boxes} & \textbf{IoU} & \textbf{Dice} & \textbf{F1@.5} & \textbf{recall@.5} \\ \midrule\endhead
bulla & 80 & 0.801 & 0.881 & 0.280 & 0.163 \\
reticular opacity & 754 & 0.756 & 0.850 & 0.169 & 0.093 \\
hiatal hernia & 19 & 0.747 & 0.846 & 0.812 & 0.684 \\
mass & 388 & 0.741 & 0.834 & 0.412 & 0.271 \\
malignant & 183 & 0.738 & 0.830 & 0.123 & 0.066 \\
metastasis & 102 & 0.718 & 0.818 & 0.583 & 0.431 \\
hilar mass & 62 & 0.678 & 0.782 & 0.347 & 0.210 \\
pneumothorax & 472 & 0.677 & 0.778 & 0.588 & 0.424 \\
nodule & 635 & 0.655 & 0.716 & 0.269 & 0.195 \\
atelectasis & 484 & 0.644 & 0.764 & 0.371 & 0.229 \\
mediastinal mass & 138 & 0.612 & 0.723 & 0.327 & 0.196 \\
hilar lymphadenopathy & 530 & 0.612 & 0.735 & 0.553 & 0.409 \\
fracture & 824 & 0.598 & 0.687 & 0.333 & 0.269 \\
consolidation & 654 & 0.595 & 0.719 & 0.507 & 0.356 \\
opacity & 713 & 0.593 & 0.710 & 0.475 & 0.335 \\
haziness & 636 & 0.589 & 0.709 & 0.025 & 0.013 \\
bronchitis & 779 & 0.582 & 0.707 & 0.188 & 0.106 \\
calcification & 621 & 0.572 & 0.691 & 0.368 & 0.241 \\
pleural effusion & 519 & 0.550 & 0.672 & 0.347 & 0.216 \\
pleural thickening & 566 & 0.527 & 0.653 & 0.048 & 0.025 \\
fibrosis & 564 & 0.516 & 0.642 & 0.167 & 0.098 \\
enlarged hila & 140 & 0.502 & 0.641 & 0.145 & 0.079 \\
tuberculosis & 472 & 0.478 & 0.602 & 0.193 & 0.112 \\*
mediastinal widening & 122 & 0.345 & 0.484 & 0.016 & 0.008 \\*
inhomogeneous & 749 & 0.000 & 0.000 & 0.000 & 0.000 \\*
reticular & 392 & 0.000 & 0.000 & 0.000 & 0.000 \\
\bottomrule\end{longtable}}
\section{Tool Schemas Used in Training}
\label{app:tools}
The 87 tool schemas of the expanded tool-formatted training data (Stage~3) are listed below.
Descriptions specify each tool's intended inputs and outputs. During training, a tool
response is either an injected observation, such as head predictions, or generated by the
model itself; a listed tool is therefore not evidence of external execution or clinical
validation, and self-generated responses remain model predictions. The principal reporting
paths expose only nine of them: \texttt{screening\_head}, \texttt{detect}, \texttt{locate},
\texttt{record}, \texttt{rank\_prominence}, \texttt{full\_report},
\texttt{verify\_report\_vs\_json}, \texttt{differential}, and \texttt{normal\_screen}. The
composition study additionally evaluates tool-chain configurations built from these schemas
(Table~\ref{tab:toolchains}), two of which expose all 87. Guideline-shaped outputs
(for example, Lung-RADS and Fleischner categories) and recommendation tools are not validated
clinical decision rules.
{\small\begin{longtable}{@{}p{5.3cm}p{9.4cm}@{}}
\toprule\rowcolor{tablehead} \textbf{tool} & \textbf{description} \\ \midrule\endhead
\texttt{screening\_head} & Run the ML-Decoder screening head on the current film. Returns confident findings with probabilities and near-threshold findings to verify. \\
\texttt{detect} & Localise one finding; returns boxes in 0-1000 coordinates. \\
\texttt{detect\_all} & Every box on the film with its canonical label. \\
\texttt{count} & Number of instances of a finding. \\
\texttt{locate} & Side and zone of a finding in words. \\
\texttt{zone\_of} & Side and zone (upper/mid/lower) of a box. \\
\texttt{laterality} & left / right / midline of a box. \\
\texttt{measure} & Width, height, area and longest axis of a box in normalised units, plus size bin. \\
\texttt{size\_bin} & Size category of a finding. \\
\texttt{crop\_region} & Return a crop of the film as an image. \\
\texttt{zoom} & Return a magnified crop. \\
\texttt{identify\_region} & Name what lies inside a box. \\
\texttt{characterize} & Border, density, calcification, homogeneity, multiplicity of a finding. \\
\texttt{contour\_check} & Severity and characteristic of a structure (cardiac silhouette, mediastinal contours, diaphragm). \\
\texttt{device\_scan} & All support devices present and their positions. \\
\texttt{device\_tip\_position} & Tip box of a device and its anatomical relation. \\
\texttt{anatomy\_landmarks} & Boxes of carina, clavicles, GE junction, spinous processes. \\
\texttt{hemithorax\_extent} & Left and right lung field boxes. \\
\texttt{segment} & Mask polygon of a finding. \\
\texttt{image\_quality} & Rotation, inspiration, penetration, artifacts. \\
\texttt{view\_projection} & AP / PA / lateral. \\
\texttt{prior\_study} & Return the earlier film of this patient as an image. \\
\texttt{compare\_boxes} & Boxes of a finding matched across current and prior film. \\
\texttt{change\_detection} & new / resolved / stable / progressed for a finding versus the prior. \\
\texttt{severity} & mild / moderate / severe. \\
\texttt{extent} & focal / multifocal / diffuse / bilateral. \\
\texttt{malignancy\_assessment} & lung\_cancer category block and risk flags \\
\texttt{ph\_assessment} & pulmonary hypertension block \\
\texttt{edema\_grading} & edema block \\
\texttt{ild\_pattern} & ILD block \\
\texttt{copd\_assessment} & COPD block \\
\texttt{pneumothorax\_assessment} & presence, side, size, tension signs \\
\texttt{effusion\_assessment} & side, size, loculation, empyema/hemothorax \\
\texttt{consolidation\_pattern} & lobar / patchy / airspace \\
\texttt{cardiac\_assessment} & cardiomegaly, pericardial effusion, contour \\
\texttt{mediastinal\_assessment} & widening, mass, hilar enlargement, lymphadenopathy \\
\texttt{bone\_assessment} & fractures, scoliosis/kyphosis, osteopenia \\
\texttt{tube\_line\_check} & per device: present, tip relation, malposition \\
\texttt{tb\_assessment} & tuberculosis pattern \\
\texttt{airway\_assessment} & bronchitis, bronchiectasis \\
\texttt{vascular\_assessment} & aorta and pulmonary arteries \\
\texttt{postop\_assessment} & sternotomy, CABG, hardware \\
\texttt{normal\_screen} & is the film normal \\
\texttt{nodule\_profile} & Size bin, border, density, calcification, multiplicity of a nodule. \\
\texttt{lung\_rads} & Lung-RADS category from a nodule profile (approximate: size bins). \\
\texttt{fleischner} & Fleischner follow-up from a nodule profile and risk. \\
\texttt{progression\_class} & improved / stable / worse. \\
\texttt{ct\_recommendation} & CT or follow-up recommendation text for the findings. \\
\texttt{followup\_interval} & Follow-up interval for a finding and severity. \\
\texttt{differential} & Ranked differential for a finding. \\
\texttt{finding\_definition} & Ontology definition of a tag. \\
\texttt{ontology\_category} & Which JSON-classification category a tag belongs to. \\
\texttt{related\_findings} & Frequently co-occurring findings. \\
\texttt{prevalence} & Base rate of a tag. \\
\texttt{threshold} & Youden threshold of a tag. \\
\texttt{guideline\_snippet} & Guideline text for a condition. \\
\texttt{record} & Store an observation. \\
\texttt{recall} & Recall a stored observation. \\
\texttt{list\_observations} & All stored observations. \\
\texttt{update} & Update a stored field. \\
\texttt{mark\_uncertain} & Flag a finding as uncertain. \\
\texttt{resolve\_uncertain} & Resolve an uncertain finding. \\
\texttt{dedupe} & Merge duplicate boxes and labels. \\
\texttt{export\_json} & Build the JSON classification from the store. \\
\texttt{scene\_graph} & RadThought evidence predicates for the film. \\
\texttt{knowledge\_graph} & Hierarchical positive-findings graph and triples. \\
\texttt{reason\_stepwise} & RadThought multi-level diagnostic reasoning steps. \\
\texttt{rank\_prominence} & Prominence score and reasoning per finding. \\
\texttt{findings\_section} & Findings bullets. \\
\texttt{impression\_section} & Impression. \\
\texttt{summary\_section} & Summary. \\
\texttt{recommendations\_section} & Recommendations. \\
\texttt{full\_report} & All report sections. \\
\texttt{structured\_report} & Structured JSON report. \\
\texttt{compare\_report} & Region-by-region comparison with the prior. \\
\texttt{patient\_context} & Age, sex, clinical request. \\
\texttt{verify\_box\_label\_consistency} & Boxes whose label is not present in the JSON classification. \\
\texttt{verify\_presence\_vs\_head} & Disagreements between the JSON classification and the screening head. \\
\texttt{verify\_laterality} & Side in text vs side of box. \\
\texttt{verify\_count} & Box count vs multiplicity wording. \\
\texttt{verify\_report\_vs\_json} & Report mentions not supported by the JSON classification. \\
\texttt{verify\_recommendation} & Recommendation consistent with severity. \\
\texttt{check\_hallucination} & Statements without a stored observation. \\
\texttt{verify\_tube\_position} & ETT tip above carina; NGT below GE junction. \\
\texttt{verify\_format} & Schema check of a JSON answer. \\
\texttt{confidence\_report} & Per-finding certainty. \\
\texttt{self\_consistency} & Agreement between two derivations. \\
\bottomrule\end{longtable}}

\section{Worked Examples of the Output Formats}
\label{sec:examples}
Abridged, illustrative examples of the target formats used in the training conversations
(Appendix~\ref{app:data}), one per format. They show how each format is serialised; they are
not adjudicated clinical content and do not indicate model performance.

\subsection*{JSON classification record (per finding)}
\begin{lstlisting}
{ "general": {
    "cardiomegaly":   {"presence": true,  "size": null, "location": "cardiac silhouette",
                       "characteristics": "mildly enlarged"},
    "pleural_effusion":{"presence": true, "size": "small",
                       "location": "left costophrenic angle",
                       "characteristics": "blunting"},
    "consolidation":  {"presence": false, "size": null, "location": null,
                       "characteristics": null} },
  "copd": { "emphysema": {"presence": false, "size": null, "location": null,
                          "characteristics": null} },
  "other_findings": { "sternotomy_wires": {"presence": true, "size": null,
                       "location": "midline", "characteristics": "intact"} } }
\end{lstlisting}

\subsection*{RadThought reasoning record (abridged)}
This example illustrates the RadThought supervision described in
Section~\ref{detail:sec:kbdata}: evidence predicates and explicit absences are followed by
section-wise explanations, multi-level reasoning, ranked diagnostic hypotheses, and a final
synthesis. Boundary tokens are omitted, and the later stages are abbreviated to show the structure
without presenting a complete generated diagnostic narrative.
\begin{lstlisting}
STEP 1: STRUCTURED EVIDENCE PREDICATES
% ---- Findings ----
finding(cardiomegaly).          location(cardiomegaly, mediastinum).
severity(cardiomegaly, mild).   characteristic(cardiomegaly, enlarged_cardiac_silhouette).
finding(pleural_effusion).      location(pleural_effusion, left_base).
severity(pleural_effusion, small).
% ---- Absence of Findings ----
absent(pneumothorax).  location(pneumothorax, bilateral).  severity(pneumothorax, none).
STEP 2: SECTION-WISE EXPLANATIONS ...
STEP 3: MULTI-LEVEL CLINICAL REASONING ...
STEP 4: RANKED DIAGNOSTIC HYPOTHESES -> FINAL SYNTHESIS + RECOMMENDATIONS ...
\end{lstlisting}

\subsection*{Hierarchical knowledge graph + triples}
\begin{lstlisting}
A. Hierarchical Positive Findings Graph
- Finding 1: Cardiomegaly (Cardiovascular)
    Anatomy: site=cardiac silhouette; region=mediastinum
    Morphology: enlarged; Diagnostic Hypothesis: cardiac enlargement (present)
    Associations: associated_with Finding 2 (pleural effusion)
B. Positive Findings Triples
1. (Cardiomegaly) --[has_anatomy_site]--> (cardiac silhouette)
2. (Cardiomegaly) --[has_morphology]--> (enlargement)
3. (Cardiomegaly) --[associated_with]--> (Pleural effusion)
\end{lstlisting}

\subsection*{Structured JSON report (20 headings, abridged)}
\begin{lstlisting}
{ "Technical Quality Assessment": {"Rotation":"No significant rotation.",
     "Adequate Inspiration":"Adequate.","Exposure":"Appropriate.","Image Quality":"Good."},
  "Cardiac and Mediastinal Structures": {"Cardiac Silhouette":"Mildly enlarged.",
     "Mediastinum":"Unremarkable."},
  "Pleural Spaces": {"Effusion":"Small left pleural effusion.","Pneumothorax":"None."},
  "Impression":"Mild cardiomegaly with small left pleural effusion.",
  "Recommendations":"Clinical correlation; consider follow-up if symptomatic.",
  "Prominence_Score": {"cardiomegaly":{"prominence_score":3,"reasoning":"mild enlargement"}} }
\end{lstlisting}

\subsection*{FIR report (Findings / Impression / Recommendations)}
\begin{lstlisting}
{ "Findings": "The cardiac silhouette is mildly enlarged. There is a small left pleural
     effusion with blunting of the left costophrenic angle. The lungs are otherwise clear
     without focal consolidation, nodule, or pneumothorax. Sternotomy wires are intact.",
  "Impression": "1. Mild cardiomegaly. 2. Small left pleural effusion.",
  "Recommendations": "Clinical correlation recommended; follow-up radiograph if
     symptoms persist." }
\end{lstlisting}

\subsection*{Bounding boxes (0--1000 normalised frame)}
\begin{lstlisting}
[ {"bbox_2d": [282, 383, 720, 740], "label": "cardiomegaly"},
  {"bbox_2d": [120, 640, 360, 880], "label": "pleural_effusion"},
  {"bbox_2d": [470, 120, 545, 180], "label": "sternotomy_wires"} ]
\end{lstlisting}

\subsection*{Head-guided screening prior (injected context)}
\begin{lstlisting}
Automated screening prior (verify each against the image):
Confident: cardiomegaly (0.81), pleural_effusion (0.71)
Uncertain (near threshold - confirm or reject): atelectasis (0.55 vs thr 0.60)
\end{lstlisting}

\section{Evaluation Scope and Planned Release}
\label{app:outstanding}
This appendix sets out what the present retrospective evaluation does not establish and
the analyses we plan to address it, followed by the intended release of the test benchmark.

\subsection{Full-ontology and attribute-level evaluation}
The generative ontology contains more than 100 reporting concepts, whereas CheXbert projects
each report onto 14 labels and report-level language-model judges score a report as a
whole. None of these establishes accuracy for each concept of the ontology. A
full-ontology evaluation requires a fixed mapping of concepts and aliases, including
synonyms, parent--child findings, and uncertain assertions (Appendix~\ref{app:data}). With
that mapping, future work should report class support, per-class precision, recall, and F1,
micro and macro aggregates, coverage, and confidence intervals, together with errors of
laterality, location, severity, uncertainty, and negation. The worked example in
Appendix~\ref{app:walk}, whose laterality error is invisible to CheXbert, shows why
attribute-level errors need to be measured directly. The same mapping would also show whether
the additional findings and attributes of the ontology report are correct, which the 14-label
projection of Section~\ref{sec:res-structure} cannot assess.

\subsection{Matched comparisons and training ablations}
All twelve systems in Sections~\ref{sec:res-open} and~\ref{sec:res-closed} are scored on the same films with
one normaliser and the same CheXbert labeller. Their inputs are not fully matched: the open
models received a different prompt from the closed-source models, the closed-source models
were accessed through provider aliases rather than fixed version identifiers, and open-model
reports are available for 30,607 of the 31,000 films. A fully matched comparison would use
identical prompts and image preprocessing and obtain reports for every film from every
model. Separately, the composition study varies inference only and therefore cannot
attribute performance to training components. Matched training ablations would compare the
Stage-1, Stage-2, and Stage-3 endpoints under identical inference and retrain
supervision-mixture controls without the knowledge-graph, RadThought, head, or
context-dropout components at comparable training budgets.

\subsection{Patient-level and external validation, thresholds, and calibration}
The benchmark is an internal test set: its films come from purchased collections
that also contribute training data. Separation from training is audited at the image and study levels
(Appendix~\ref{app:separation}); patient-level and near-duplicate audits remain future work.
External validation on independent data, for example ReXGradient \citep{supp:rexgradient},
would test generalisation beyond the purchased collections used here. The fixed operating thresholds were fitted on 1,000 films, 250 of which belong
to the benchmark; excluding them changes the head's point estimates by less than 0.001, but independent operating points require disjoint fitting data. Calibration maps
are cross-fitted within the enriched benchmark, so the reported ECE and Brier scores are
within-distribution estimates. Future evaluations should report class-specific
discrimination, operating points, reliability diagrams, Brier score, and ECE on
patient-grouped folds and under source shift.

\subsection{Expert reader study and judge validation}
No radiologist reviewed the generated reports in this study. A blinded reader study on
representative and error-enriched cases should distinguish reference omissions from
incorrect image findings, quantify critical errors, and measure agreement between readers.
Automated judges do not substitute for such a study: the CLARE perturbation checks (Section~\ref{sec:clareval}) show limited detection of critical
omissions.

\subsection{End-to-end latency}
We report amortised generation costs on batched inference, not end-to-end latency. A
matched benchmark should time every visual, head, and decoder pass together with parsing
and recovery, and report batch-one latency, batched throughput, token counts, memory, and
failures. Report-generation time should be separated from the time taken by automated
judges, and contradictions between head verdicts and generated reports should be recorded
as an outcome.

\subsection{Planned release of the test benchmark}
\label{sec:release}
We intend to release the 31,000-film benchmark as a test set for chest radiograph report
generation and finding classification. The planned release comprises the de-identified
images and their original radiologist reference reports; the film list with its source and
exclusion information; the reporting and head vocabularies with their mappings; the
prompts, decoding and recovery settings, operating thresholds, and calibration settings
used in this paper; and per-film outputs of our model with the report normaliser and
scoring code, so that new systems can be evaluated under the protocol of
Section~\ref{sec:evaluation}. The exact scope of the release is subject to the access terms
of the source collection and to institutional approval. The wider 135,351-image evaluation
pool is not part of the planned release; public training datasets remain available under their original access terms.

\FloatBarrier
\small
{\sloppy\emergencystretch=2em
}

\end{document}